# Inferring Purpose from Visual Gaze

*John K. Tsotsos, Markus D. Solbach, Tiffany Wu, Paria Mehrani*
Dept. of Electrical Engineering and Computer Science, and
Centre for Vision Research, York University, Toronto, Canada

*Mohit Goyal, Sakar Khattar, and Konstantine Tsotsos*
Google, Inc.

## Abstract

What do you actually look at when admiring artwork, locating a misplaced pen, or finding the correct matching repair part? In 1967 Yarbus detailed eye movements that humans make when viewing paintings to answer different questions about them and concluded that eye movements reflect human thought processes. He did not go so far as to characterizing their nature. We took up the challenge of exploring this assertion further. Why do we look at the world with particular sequences of eye movements? Here, we begin by summarizing our three previous experiments that inform our response to the challenge. These experiments were designed to be physical, three-dimensional, active observer, extensions of seminal studies: the Mental Rotation experiment of Sheppard & Metzler; Visual Search of Treisman & Gelade; and the Block Copying task of the Hayhoe-Ballard lab. Our results provide a novel, expanded and often surprising picture of how an active observer solves such foundational 3D physical visuospatial tasks. Moreover, they revealed an unprecedented, detailed record of eye movements which align well with Yarbus' assertion, using 209 subjects performing 2,430 experimental trials. Many specific algorithmic purposes - what Yarbus may have meant by thoughts - such as Resolving Alignment Degeneracy or Computing Structure from Motion, have been inferred from short gaze sequences that appear in thousands of instances in the data. To date, we have found many such gaze behaviors grouped into 4 categories, Gaze-for-Locomotion, Gaze Adjustment, Goal-Directed, and Cumulative Gaze. Although not being complete solutions, these seem important in adapting an overall problem solution plan to the uncertainties of real-world perception. A control network, an amalgam of previous biological, computational and robotic control models, is presented that provides a scaffold for how the many kinds of gaze behaviors seen in our data may be integrated into a single network. Although we cannot prove these algorithmic purposes, we considered ten alternate explanations for our data and found all inadequate. It seems self-evident that the act of seeing extracts information from the target of looking. Are sequences of looking and seeing acts connected, and if so, how? Is anything being computed by a sequence of looking and seeing acts? The gaze behaviors we discovered present a possible route to an answer to these questions. We now know much more about what we actually look at when challenged by a visuospatial problem, as well as how we move our head and hands. Yarbus' original insight seems to hold.

Corresponding Author: John K. Tsotsos E-mail: tsotsos@yorku.ca

# 1 Introduction

The sense of sight and the ability to use it to understand and function in our world has been a wonder for millennia. Philosophical and scientific thinking about sight can be found going back to our ancient ancestors (e.g., Aristotle's *Περὶ Ψυχῆς*, c. 350BC; Hicks 1907). Sight is not only a human sense of course, but for humans, sight is the largest source of input to the brain and the most studied of the senses.

Marr (1982) writes "What does it mean to see? The plain man's answer (and Aristotle's) would be to know what is where by looking. In other words, vision is the process of discovering from images what is present in the world and where it is." This simplified the vision problem to make it amenable to computational modelling, perhaps by a bit too much, by de-emphasizing the process of how and why images are chosen in the first place. For Marr, vision was a fixed, static, modular process. Its input was an image, and its output was what all other aspects of cognition then use to produce intelligent behavior. At the time, this was seemingly consistent with human vision science. In the modern AI extension based on this, training with large volumes of image samples creates that fixed process. However, Marr did not foresee the discoveries in vision science that would occur in the following decades.

The current reality is that human vision is not fixed: it is both plastic (e.g., Gilbert 1996; Espinosa & Stryker 2012) and dynamically modulated (e.g., Moran & Desimone 1985; Fries 2005). It is not modular with a single output layer but highly interconnected with all other functional areas of the brain and at all processing levels (e.g., Felleman & Van Essen 1991; Markov et al. 2014). It is knowledge-guided (e.g., Gregory 2005; Cavanagh 2011), context-specific (e.g., Albright & Stoner 2002; Bar 2004), attention-modulated (e.g., Itti et al. 2005; Carrasco 2011) and action-dependent (perceptual, motor and cognitive acts) (e.g., Ballard 1991, 2015). It should be no surprise that some authors wrote about some of these characteristics before Marr (e.g., Grossberg 1975, von der Malsburg 1981).

To be more specific, these terms mean: *plastic* refers to the fact that visual neurons (or any computing units) and their connections can change their behavior over time including a transient change that exists only for a short time or a more permanent change due to the ability to learn with experience; *dynamically-modulated* means that system behavior can be changed via top-down decisions moment-to-moment by altering neural behavior; *not modular* means that functional components are not compartmentalized, that is, all vision-related computations are not only in a vision module with a single output but may be distributed and interact across the overall system; *knowledge-guided* means that what the system has in memory may change how it perceives its visual world; *context-specific* means that the system's current specific situation or purpose might impact its perceptions; *attention-modulated* means that the vision system is selective in terms of what and how it senses, and is selective in how it focuses, ignores and perceives its world; and, *action-dependent* means that the behavior of the vision system depends on how its embodiment acts in the world.

Finally, all sighted creatures exist in a dynamic three-dimensional physical world. This was true during the times of both Aristotle and Marr, and it is surprising this fact had not played a greater role in their writings. In addition, no retina provides a complete and faithful representation of what lies in its line of sight. Not only is there the retinal blind spot but there is inhomogeneity of representation spatially and spectrally, well understood for centuries. In other words, human vision is not at all what the writings of Aristotle, Marr and modern AI practitioners portray.

To know what is where by looking, each of us look at many thousands of images and scenes in our world every day, one after another (we move our eyes about 2-3 times per second). The verb "look" is defined by *to direct your eyes in order to see; to try to find something or someone; and, to face a particular direction* (Cambridge Dictionary). The verb "see" is defined by *to be conscious of what is around you by using your eyes*. Colloquially, our everyday language seems to not make strict distinction between seeing and looking.

Marr defined one in terms of the other, but the act of Seeing differs from the act of Looking. Definitions are in order.

**Definition: Looking** is the act of selecting where and how to next place a vision sensor (i.e., biological eye or visible light camera) within its current three-dimensional environment and executing that movement. When a looking act is complete, the eyes are fixated on the selected three-dimensional point in its environment. *Gaze* will be used to refer to the full geometric configuration of eyes, head and body that accompanies each *Fixation*. The selection accounts for illumination sources and their direction, geometric and dynamic characteristics of the environment, accessibility of locations in the environment, and purpose of the selection. The process of looking takes time (from about 100 - 1000ms or more).

**Definition: Seeing** is perceiving what is being looked at. Perceiving is used in the sense of understanding, i.e., constructing some internal representation of the scene, its composition, structure, and semantics, that is sufficient to enable rational action upon what is seen. Perceiving takes time and the time is context dependent (from about 150 to several hundred milliseconds). This means that the eye (or vision sensor) must be fixated for that period of time, otherwise perception may be degraded. For human vision, if the eyes are fixated it means that their optical axes intersect at a single point in 3D space.

Our experience of the visual world is made possible by a sequence of Looking and Seeing acts, fixating on points in that world. However, even if the world is unchanging, we do not repeat a sequence of fixation points exactly (Yarbus 1967, p.174). My sequence will always differ from your sequence at many points if not at all points (Yarbus 1967, p.173). My own eyes, if open only one at a time, may not independently look at exactly the same sequence of points in a scene (Yarbus 1967, p.104). If my reason for viewing the world changes, my sequence of fixations changes, even if the world does not (Yarbus 1967, p.172-174; 193). Yarbus asked his subjects questions about the pictures he showed them and revealed that the same subject has very different scan paths for different questions. Your sequence for the same goal will mostly differ from mine (Yarbus 1967, p.172-174). The perception of surrounding objects, the evaluation of distances, and the determination of the relative arrangement of objects are accompanied not only by eye movements, but also by vestibular responses to head rotation (Yarbus 1967, p.209). Rotation of my head plays the same role as eye movements and allows verification of object and scene constancy (Yarbus 1967, p.209). In settings where the world includes motion, and both my eyes and head move to track the motion, there is a complex interplay between my eye and head movements to maintain fixation (Yarbus 1967, p.118-119). If I try to answer simple questions about spatial relationships among objects, I use eye, head and torso movement to seemingly evaluate distances and angles to answer the questions, while if I remain constantly fixated, the task becomes much more difficult (Yarbus 1967, p.200-202). We are unable to keep our eyes exactly fixated. Fixation may be accompanied by three types of movements: drifts, tremor, and involuntary saccades, which are mostly outside our ability to detect yet we compensate well. Some displacement of the retinal image and change in the image itself may be caused by movement of the head, which is never absolutely still, by pulsation of the blood, and by constant changes in the state of the lens and the size of the pupil. Our eyes drift from a target even if we do not wish it (Yarbus 1967, p.106-118). The small involuntary (without conscious awareness) saccades arise when correction is necessary, i.e., when the image of the point of fixation begins to move outside or has moved outside the central region of the fovea (Yarbus 1967, p.115). Yarbus, in his classic volume, thus paints a very complex picture of human fixation behavior, one that establishes a target for its potential explanations. Importantly, even though research on human, animal and machine vision has been strong for decades with many successes, a theory that covers the breadth of what Yarbus describes remains beyond our reach.

Given all of these observations, well replicated in large part over the decades since Marr (e.g., Hallett 1986; Henderson & Hollingworth 1998; Schall & Thompson 1999; Findlay & Gilchrist 2003; Hayhoe & Ballard 2005; Itti et al, 2005; Land 2006; Kowler 2011; Liversedge et al. 2011; Schütz et al. 2005; Nobre & Kastner 2014; Foulsham 2015; Leigh & Zee 2015; Rucci & Poletti 2015; Intoy & Rucci 2020), is there any rhyme or reason underlying the choices of where to look and the looking process itself? How is it that you and I exhibit sufficiently similar visual intelligence and function successfully in the real world while not fixating on exactly the same visual input? There is no clear correlation among eye movements given the reality of these observations. Here also, Yarbus had already given this some thought:

> "Eye movements reflect the human thought processes so the observer's thought may be followed to some extent from records of eye movements (the thought accompanying the examination of the particular object)." p.190
>
> "It may be concluded that individual observers differ in the way they think and, therefore, differ also to some extent in the way they look at things." p.192

In other words, one can infer from these statements that using a single strategy such as visual saliency, simple correlation or even similarity among fixation patterns to predict the next fixation does not cover the whole story of where we look and how we perceive that which we see. But what is that story? How can we probe the human visual system to uncover the connection between eye movements and the concurrent thought processes? Are all eye movements due to conscious thought or are some automatic? As Yarbus, observed, all subjects seem to create unique sequences, so perhaps the overarching viewing strategy is consciously set but includes some automatic components? In this paper, we detail our attempt to answer these questions but first provide a summary of previous experiments that provided the data that we used.

# 2 Summary of Experiments

We completed three extensive visuospatial problem-solving experiments. Subjects were asked to: 1) decide if two unknown 3D objects were exactly the same or different; 2) find a common and known 3D object in a novel 3D space; and, 3) assemble a copy of a given 3D block configuration selecting components from a resource pile of blocks. These are fully described in Solbach & Tsotsos (2023), Wu & Tsotsos (2025) and Solbach et al. (2026). They represent a wide swath of human visual problem-solving and fixation behaviors, and each represents a task that is common in everyday life. Necessarily, the description here is abbreviated, and the reader is encouraged to see those papers for detail. We note that all data collected for those experiments is the same data used in the current paper and is publicly available via the links in the papers.

These three experiments are designed to be modern, physical, three-dimensional, active observer, extensions of seminal works: 1) the determination of whether two 3D physical objects are the same or different (SD) extends the Mental Rotation experiment of Sheppard & Metzler (1971); 2) visual search for a given object in a 3D environment (VS) extends the Treisman & Gelade (1980) (and many others) visual search experiments; and, 3) the 3D block copying task (BC) extends experiments by the Hayhoe-Ballard lab (Ballard et al. 1995; Pelz et al. 2001; Hayhoe & Ballard 2005) which combine elements of same-different and of visual search as well as assembly by hand. In each case, our experiments take place in a real physical 3D environment, and all subjects are active, instrumented but untethered, and free to move as they wish. The basic ideas and setups are illustrated in Figure 1.

## 2.1 Data from the Three Experiments

We precisely recorded eye fixation, head and hand movements, response time, and 1st and 3rd person videos of each trial, with a custom integrated tracking (eye, head and hand mounted instrument), recording and analysis system (see Solbach & Tsotsos 2021). Extensive questionnaires captured subjects' subjective impressions upon completion of their experimental session. Subjects were instrumented as illustrated in Figure 1 and were untethered and free to move about in a 4.3m x 3.4m enclosed and light-controlled space outfitted with a 6-camera 120 hz OptiTrack motion tracking system. No limits or constraints were placed on subjects' time for completion.

It is important to specify how a 'fixation' is determined. Eye trackers measure fixations as a sequence of raw gaze points and we used two different trackers. For SD and VS, we used the Tobii Pro Glasses 2 tracker that defines a fixation as a set of raw gaze points with an estimated velocity < 30°/s sampled at 50hz. The estimate of fixation using these glasses has an error of up to 1.1° visual angle (our calibrated tests). The little red circles that show fixation in the figures below represent this. Suppose that a fixation begins at time $t_1$, ends at time $t_2$ and the subsequent fixation begins at time $t_3$. Thus, temporal duration of the first fixation is given by $\Delta_1 = t_2 - t_1$, and all raw gaze points in that time interval have velocity < 30°/sec. We term this *fixation duration* in our analysis. During $\Delta_2 = t_3 - t_2$, all these raw gaze points have velocity > 30°/sec between $t_2$ and $t_3$. We term this the *fixation latency*. For BC, we used the Pupil Neon tracker where the definition differs. Fixation is defined as the set of gaze samples that remain within a spatial region with diameter 1° of visual angle for a minimum of 100ms while duration is the contiguous time interval during which this is true. Sampling rate is 200hz. Latency is the time between such successive time intervals. The error for the Pupil fixation circles in the figures is about 1.45° (our calibrated tests). This difference in recording instruments does not impact our conclusions. First, we do not quantitatively compare exact numbers of fixation, durations or latencies; we only compare aggregate counts qualitatively. Further, we do not contrast exact positions or timings of fixations across the three experiments, only within experiments. The period of fixation duration corresponds to our definition of *Seeing* while the period of fixation latency corresponds to *Looking*.

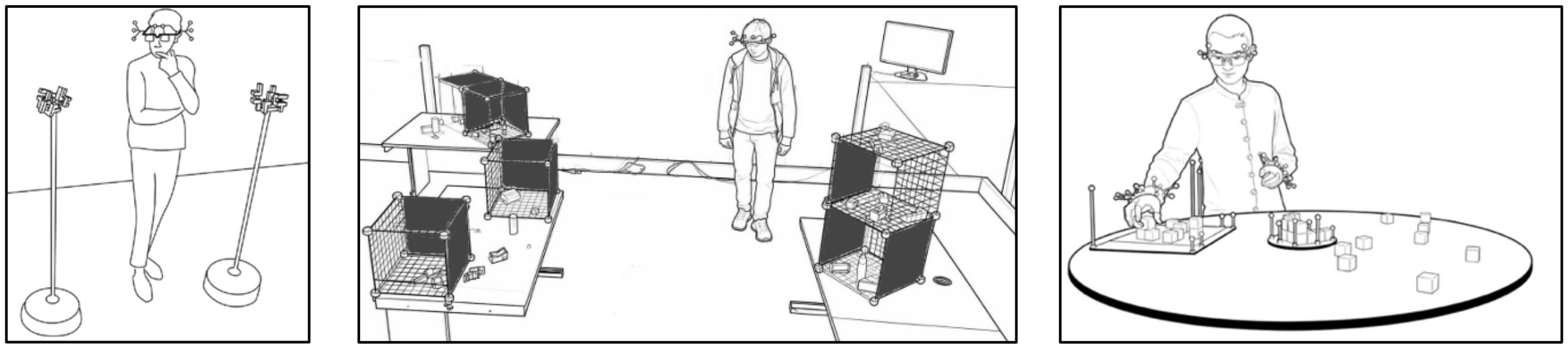

**A - Same-Different (SD)** **B - Visual Search (VS)** **C - Block Copying (BC)**

**Figure 1. Illustrations of the three experimental tasks.** For all experiments, target objects are novel and randomly selected and posed. There is no time constraint for any task. Subjects wear custom recording apparatus in an illumination controlled restricted space. Illumination was constant across all trials for all experiments. There is no training nor is there feedback between trials. **A.** This is the setup for the Same-Different (SD) experiment. Two objects are presented to a subject. The objects are composed of cuboids, have random geometric complexity based on their number of components (7, 10, 18), appear at random 3D poses mounted on fixed posts, and the subject is instructed to view but not touch and determine if the objects are the same or different. **B.** This is the setup for the Visual Search (VS) experiment. The search objects are common dollhouse toys presented for 5 sec. on a monitor in canonical pose at the beginning of each trial (top right of panel B). Objects (set sizes are 30, 40, 50, 60) are placed at random 3D poses mounted on wire cages or on tables, some cages with black occlusion panels, and the subject is instructed to view the target on the monitor, turn around and determine if the target object is present or absent in the room without touching anything. Each subject sees a different table and cage configuration; in total 4 layouts were used. **C.** This is the setup for the Block Copying (BC) experiment. The subject is instrumented with a recording headset and recording gloves on both hands and is completely untethered. The model block assembly, of 3 varying difficulties (4, 8, 12 cubes) is in the centre of the round table and the set of blocks to be used for the copy are randomly placed around the table. The set of available blocks is larger than the set of required blocks, but all the required blocks are present. The subject, without prior training, is instructed to construct a copy of the central assembly at a marked rectangle on the table. In some trials, the table rotates at one of three speeds. Subjects are also randomly asked to either be stationary (only if the table rotates) or are allowed to move (irrespective of table rotation).

The goal was to explore what human, active 3D visuospatial problem-solving really looks like, as if we were considering the visuospatial analogue to the classic language-based typed Turing Test. In other words, we have documented what an external observer sees when a human subject solves a visuospatial problem in a physical 3D space, and specifically, what the subject actually looks at during their physical behaviors. This truly is the three-dimensional analogue to the Yarbus experiments, particularly those of his trials where subjects were recorded while determining the answer to specific questions about what they were viewing.

Figure 2 gives one example trial for each experiment (enlarged figures for each are in the Appendix). The complexity of gaze paths and head movement is surprising. In other words, here is what human gaze behavior really looks like. Contrast these with the two-dimensional scanpaths reported in most past work (e.g., Yarbus 1967, Ballard et al. 1995; Hayhoe & Ballard 2005). To complete the Turing Test analogy, if a humanoid robot were to solve these same tasks, a human judge could visually compare its observed behavior and what the robot looks at to our data to assess its behavioral human equivalence. Table 1 provides a summary of the experimentation and data collection and emphasizes the unprecedented scale of experimental data and the resulting potential for a more extensive, detailed and nuanced picture of the distributions of eye, head and hand behavior for 3D visuospatial problem-solving.

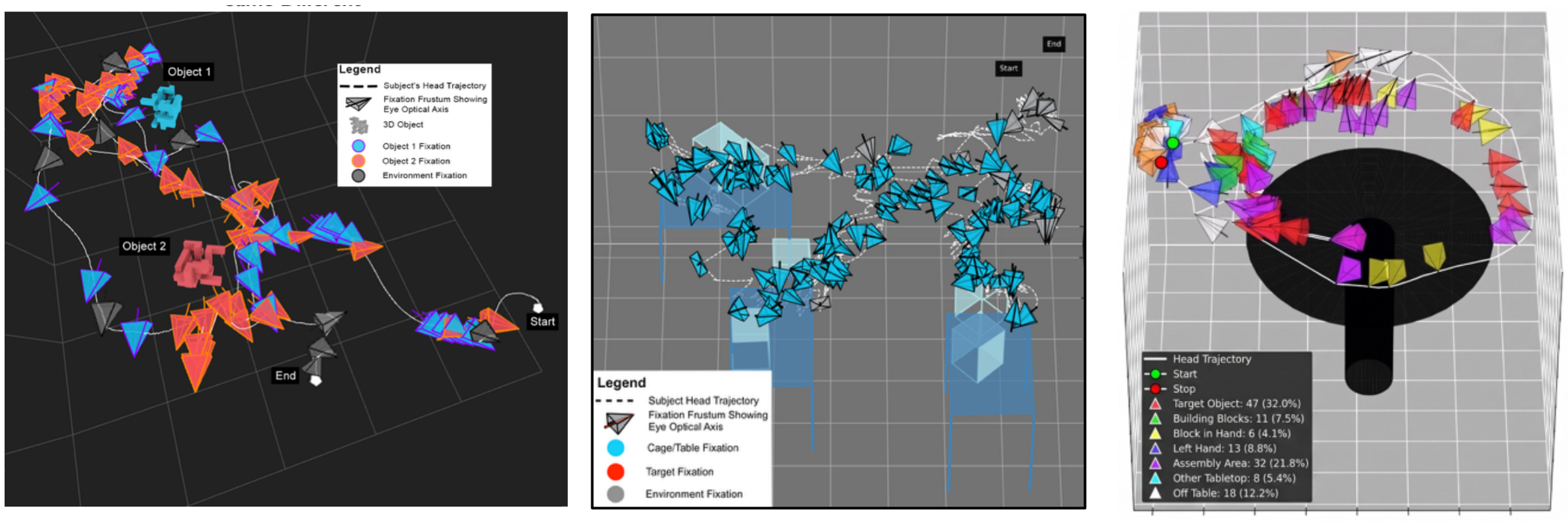

**A - Same-Different (SD)**

**B - Visual Search (VS)**

**C - Block Copying (BC)**

**Figure 2. Example Gaze Paths from the Three Experiments.** A sample gaze path for a single trial is shown for each experiment. Enlarged versions are provided in the Appendix. The white line gives the head centroid path marked by a start and end label. The fixations recorded are each marked by a viewing frustum, where the pyramidal shape opens in the direction of viewing with a central line from the pyramid apex pointing to the fixated location. The legends provide additional detail. Subject and trial IDs are given to facilitate matching with the dataset. **A.** The objects for the Same-Different task are shown in cyan and magenta. Viewing frusta are color coded as in the legend. This was classified as a hard trial and the objects were different. Subject made 73 fixations, travelled 28.6m., and responded correctly in 41.8sec. Subject 11, trial 14. **B.** This is a target-absent Visual Search trial. The tables and cages are colored in shades of blue and viewing frusta coded as in the legend. Subject made 172 fixations, travelled 34.5m., and responded correctly in 73.55 sec. Subject 34, trial 7. **C.** Only gaze is shown, not hand motion in this figure. This is a medium difficulty trial and the subject made 147 fixations and travelled 13.92m to correctly complete the trial in 61.13s. The kinds of fixations, i.e., to what sort of location they point, are coded as in the legend. Subject 52, trial 6.

| Record \ Experiment | Same-Different (SD) | Visual Search (VS) | Block Copying (BC) |
|---|---|---|---|
| # Subjects | 47 | 72 | 90 |
| # Trials | 846 (18/subject) | 864 (12/subject) | 720 (8/subject) |
| # Total Fixations | 86,271 | 65,373 | 167,336 |
| # Fixations /Trial | range: 6 - 800<br>average: 103 | range: 4 - 411<br>average: 77.3<br>TP: ave. 50.5 TA: ave. 102.8 | range: 8 – 650<br>average: 231 |
| Response Time (sec.) /Trial | range: 4 – 298<br>average: 48 | range: 3.6 – 181.4<br>average: 36.6<br>TP: ave. 24.6 TA: ave. 47.5 | range: 6 – 250<br>average: 87 |
| Head Movement (m.) | 14,060.52 total<br>range: 0.58 - 96 /Trial<br>average: 16.62 /Trial | 12.373 total<br>range: 0.91 - 69.86 /Trial<br>average: 14.35 /Trial<br>TP: ave. 9.3 TA: ave. 19.4 | 12,241 total<br>range: 3.3 – 246.4 /Trial<br>average: 16.9 /Trial |
| Hand Movement (m.)<br>(not due to body movement; sum of both hands) | N/A | N/A | 18,934 total<br>range: 5.2 – 238.4 /Trial<br>average: 26.2 /Trial |
| 1st and 3rd person video (sec) | 40,271 | 63,218 | 62,541 |

**Table 1. Summary Global Statistics of the Three Experiments.** Experimental details, methods, data and analysis on SD can be found in Solbach & Tsotsos (2023), on VS in Wu & Tsotsos (2025) and on BC in Solbach et al. (2026). Note that experiments each differ also with respect to difficulty, so these cumulative results give only an abstract picture of the data collected (objects are easy, medium, and hard for SD and BC, 4 different set sizes for VS, 4 levels of table rotation for BC). TP - Target Present trial. TA - Target-Absent trial. All experiments and protocols approved by the Office of Research Ethics at York University (Certificates: 2020-137, 2020-217, STU 2023-004, e2024-248). Subjects are paid for their participation, not for their performance, and all provided signed permission to use images from 1st and 3rd person recordings.

## 2.2 Surprising Characteristics Across the Three Experiments

The major surprise concerns the role of learning, which is mentioned separately in each of the papers, but we present it here in the wider and unified context. In each task, subjects' performance accuracy was high from the first trial and remained high throughout the course of the experiment. We observed that subjects knew from the start how to correctly do what was asked. There was no training, task information or familiarization before any trial. A further surprise was that subjects became more efficient in some ways as the trials progressed while maintaining high accuracy. Table 2 summarizes the observed trends (the previously published papers provide the data).

| Experiment | Same-Different Across 18 Trials | Visual Search Across 12 Trials | | Block-Copying Across 8 Trials |
|---|---|---|---|---|
| **Variable (ave.)** | | **Target Present** | **Target Absent** | |
| accuracy | = | = | = | = |
| response time | ↓ | = | = | = |
| # fixations | at the two objects<br>↓ | at table/cage/object<br>↓ | at table/cage/object<br>↓ | at objects<br>↓ |
| meters of head motion | ↓ | ↓ | = | = |

**Table 2. Trends Observed in Basic Experimental Variables.** Table cells filled with one of these symbols: = no change; ↑ increases; ↓ decreases. In each case, we mean statistically significant change. For SD and BC, repeated measures ANOVA was used while for VS, since it violates conditions of ANOVA because present and absent trials are a different subset of trial orders depending on trial version, a GLMM was used for the accuracy measure and the random intercept linear mixed effects model for all the other measures.

Although response times did not change appreciably except for SD, the number of fixations decreased for all. We examined fixations across trials for VS and BC, to better understand this difference, and noted that indeed, fixation durations increased thus accounting for the lack of change in response time. Interestingly, in the VS experiment, which had the most complex physical setting, the number of environment fixations was relatively constant across all the trials, showing no learning effect regarding the physical world of the experiment which was also surprising (see Figure 5C).

The key conclusion apparent from this table is that human visuospatial problem solvers, when faced with a novel, unusual and previously unseen physical setting and task, do not rely on learning that new setting and task to achieve good accuracy. They rely on a deployment of what they already know and dynamically determine how to achieve good accuracy from the first attempt. This is not accomplished because they know the specific outcome for each trial in advance (i.e., whether objects are same or different, object is present or absent). Rather, the solution strategy has sufficient flexibility and robustness to enable either outcome as its goal state, to steer the strategy to the correct conclusion as it unfolds.

This should not be considered unusual because even 3-yr-old children can be asked to find a toy in an unfamiliar setting and succeed. As our subjects gain experience across trials, their accuracy stays high, but they improve other measures of behavior seemingly pruning away actions that may have been unfruitful when tried in their first deployment. This leads to a first comment on Yarbus' link between eye movements and thought processes: Subjects seem to search through their warehouse of known visuospatial behaviors, piecing together a plan to find successful solutions. Then they improve them by pruning away unnecessary actions, reducing effort during actions as appropriate or combining complementary actions so their solutions contain fewer non-goal pathways and shorter goal pathways. This is accomplished in a dynamic manner and is observed successively as trials progress.

## 2.3 Gaze Sequences

The next surprise we report here is that it was very clear that patterns of gaze sequences were seen many times across the experiments, even multiple times within a trial. This was first observed in the SD data (Solbach 2022). For the Same-Different task, we examined the number of fixations on a single object in a sequence before moving to the other object. Subjects often looked at one of the objects with several fixations on different points before turning to the other object. We were surprised to find the wide range of these fixation sequences, shown in Figure 3. These counts include both fixations with and without head movements, but they do not include the additional fixations made towards non-test-object parts of the environment (i.e., seemingly for navigation purposes). Table 3 gives the heat map of fixations by group as in Figure 3 as trials progress. As is clear from Table 1, for the SD task there is quite a lot of head movement. Interestingly, as the fixation sequence length increases, the number of fixation sequences without head movement decreases and this is reasonably consistent across trials, shown in Table 3. For the VS experiment, out of a total of 65,507 saccades, 4,387 (<7%) of the saccades have no head movement. Although most fixations would naturally include most of the VS experimental setup as captured by the retina, this shows that foveation via head orientation may be the dominant method for checking potential targets.

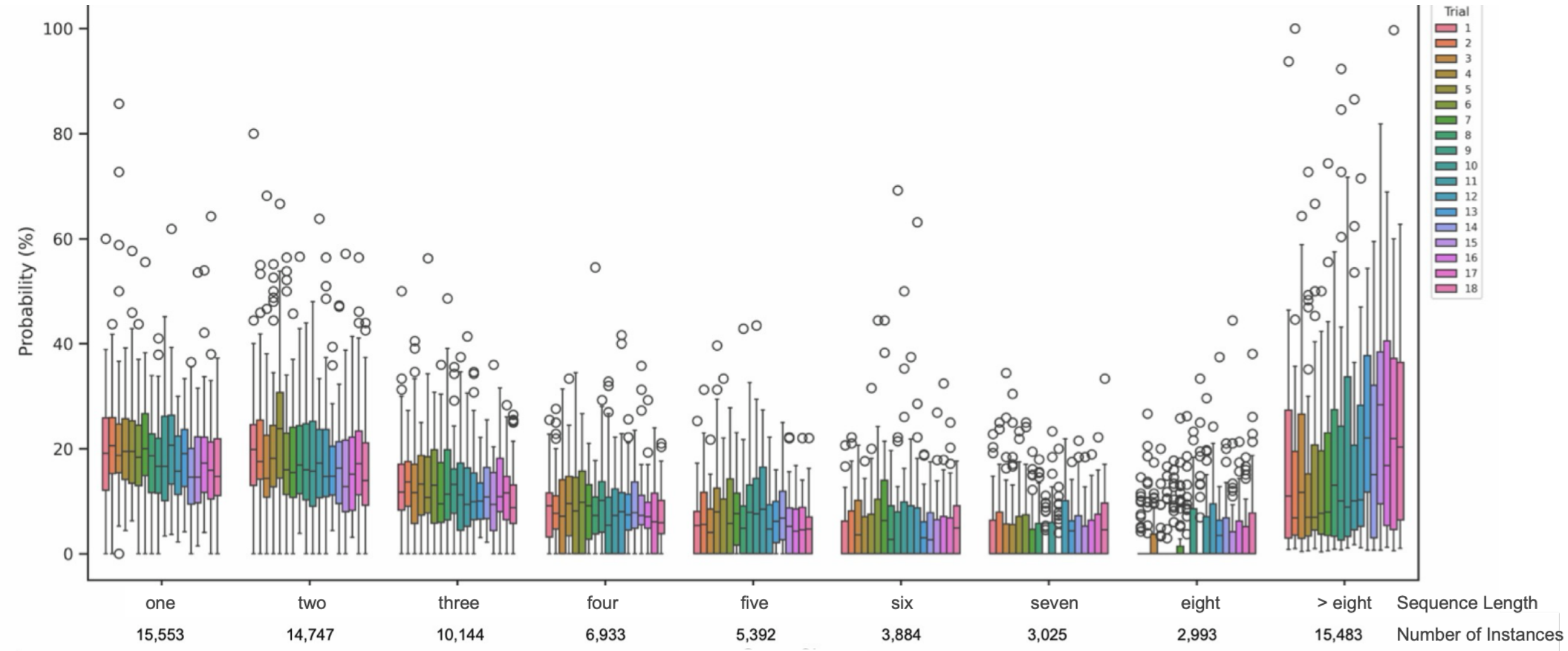

**Figure 3. Same-Different Task Fixation Counts.** This is a standard box and whisker (or quartile) plot, for each trial showing the minimum, first quartile, median, third quartile, and maximum with outliers as small circles. Each box is color-coded for trial number (coding at the top right). The horizontal axis gives the number of fixations on one object before turning to the other, and range from a single fixation, through group sizes of 2, 3, 4, 5, 6, 7, 8, or more. The probability by sequence length is given by the box plot, one for each trial number. Below the group size name, is the actual count (data points) for each group, i.e., One (n=15,553), means there are 15,553 single fixations on an object in the entire dataset. One fixation means 'on an object, and the previous and next fixation not on that same object'. The remaining groups are defined analogously. These group sizes do not include the fixations on the environment (off of either of the test objects) and add up to 78,154 total object fixations. Subjects used an additional 8,117 environment fixations for a total of 86,271 fixations, the value shown in Table 1.

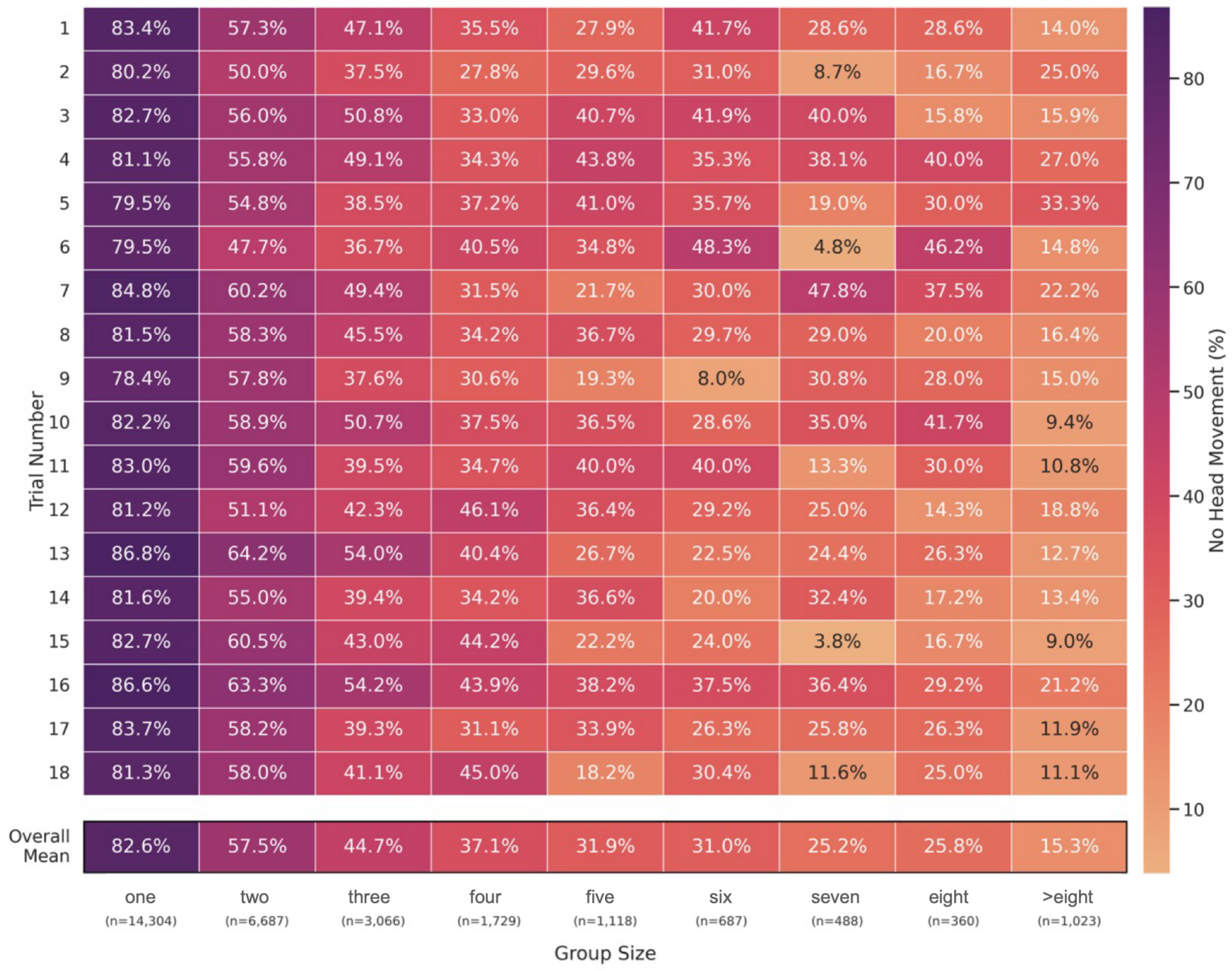

| Trial Number \ Group Size | one (n=14,304) | two (n=6,687) | three (n=3,066) | four (n=1,729) | five (n=1,118) | six (n=687) | seven (n=488) | eight (n=360) | >eight (n=1,023) |
|---|---|---|---|---|---|---|---|---|---|
| 1 | 83.4% | 57.3% | 47.1% | 35.5% | 27.9% | 41.7% | 28.6% | 28.6% | 14.0% |
| 2 | 80.2% | 50.0% | 37.5% | 27.8% | 29.6% | 31.0% | 8.7% | 16.7% | 25.0% |
| 3 | 82.7% | 56.0% | 50.8% | 33.0% | 40.7% | 41.9% | 40.0% | 15.8% | 15.9% |
| 4 | 81.1% | 55.8% | 49.1% | 34.3% | 43.8% | 35.3% | 38.1% | 40.0% | 27.0% |
| 5 | 79.5% | 54.8% | 38.5% | 37.2% | 41.0% | 35.7% | 19.0% | 30.0% | 33.3% |
| 6 | 79.5% | 47.7% | 36.7% | 40.5% | 34.8% | 48.3% | 4.8% | 46.2% | 14.8% |
| 7 | 84.8% | 60.2% | 49.4% | 31.5% | 21.7% | 30.0% | 47.8% | 37.5% | 22.2% |
| 8 | 81.5% | 58.3% | 45.5% | 34.2% | 36.7% | 29.7% | 29.0% | 20.0% | 16.4% |
| 9 | 78.4% | 57.8% | 37.6% | 30.6% | 19.3% | 8.0% | 30.8% | 28.0% | 15.0% |
| 10 | 82.2% | 58.9% | 50.7% | 37.5% | 36.5% | 28.6% | 35.0% | 41.7% | 9.4% |
| 11 | 83.0% | 59.6% | 39.5% | 34.7% | 40.0% | 40.0% | 13.3% | 30.0% | 10.8% |
| 12 | 81.2% | 51.1% | 42.3% | 46.1% | 36.4% | 29.2% | 25.0% | 14.3% | 18.8% |
| 13 | 86.8% | 64.2% | 54.0% | 40.4% | 26.7% | 22.5% | 24.4% | 26.3% | 12.7% |
| 14 | 81.6% | 55.0% | 39.4% | 34.2% | 36.6% | 20.0% | 32.4% | 17.2% | 13.4% |
| 15 | 82.7% | 60.5% | 43.0% | 44.2% | 22.2% | 24.0% | 3.8% | 16.7% | 9.0% |
| 16 | 86.6% | 63.3% | 54.2% | 43.9% | 38.2% | 37.5% | 36.4% | 29.2% | 21.2% |
| 17 | 83.7% | 58.2% | 39.3% | 31.1% | 33.9% | 26.3% | 25.8% | 26.3% | 11.9% |
| 18 | 81.3% | 58.0% | 41.1% | 45.0% | 18.2% | 30.4% | 11.6% | 25.0% | 11.1% |
| Overall Mean | 82.6% | 57.5% | 44.7% | 37.1% | 31.9% | 31.0% | 25.2% | 25.8% | 15.3% |

**Table 3. Heat Map of Head Movement Involvement during Fixation Sequences.** Each element of this plot gives the percent of fixations of a particular grouping and trial that involved no head movement.

Figure 4 shows how fixation durations and latencies, as defined earlier, differed among the three experiments.

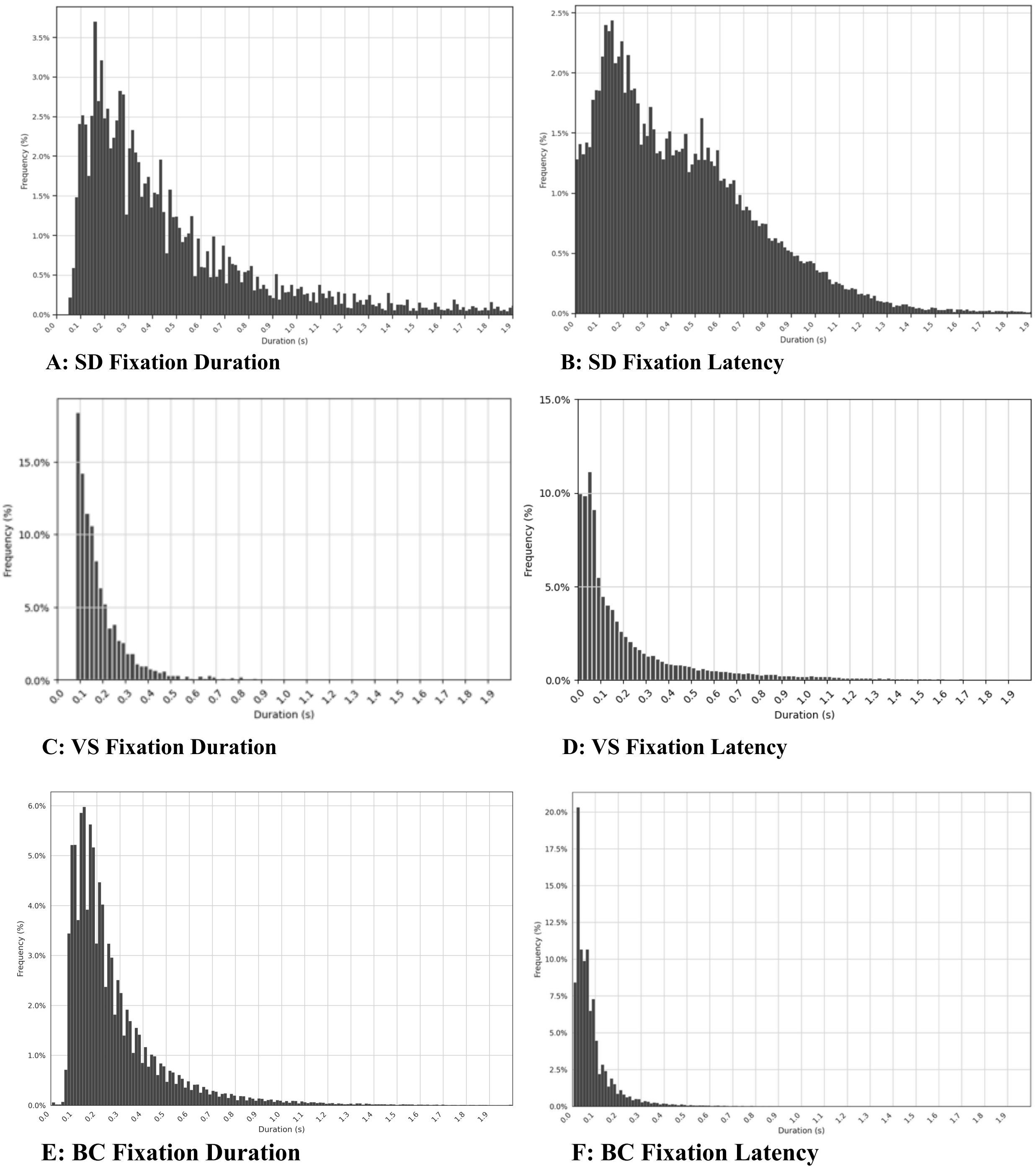

**Figure 4. Fixation Characteristics for SD, VS and BC**. This figure shows the fixation duration and the fixation latency (as defined earlier) aggregated across all trials in each of the three experiments. The number of fixations in each plot corresponds to the values given in the third row of Table 1.

The first thing to pop out from the Figure 4 plots is that the three durations and the three latency distributions differ, rather significantly. This agrees with what Yarbus noted, namely, that patterns of fixations differ greatly depending on the task given the subject. Next, we notice the narrowness of the BC fixation latency and the breadth of the SD latency (comparing area defined by about 1% and 0.2s). This may suggest that the block assembly task did not require much 'thinking' between fixations while the same-different task caused subjects to deliberate quite a bit about where to look next. The SD duration is much broader than the others. Fixation durations longer than 150ms may mean that the additional time is used for further analysis of what is seen. It might be inferred that this extra time also might be used for attentional scrutiny, such as that specified by the Selective Tuning model of visual attention (Tsotsos 2011). It is known that such top-down attentional modulation only takes effect after the first feedforward sweep of the visual signal through the visual cortex, that is, between about 150 and 250ms after the visual signal is fixated (e.g., Reynolds & Desimone 1999; Boehler et al. 2009). A solution of the SD task requires evaluating differences in 3D geometry (e.g., pose, size, surface orientation, component relationships) which demands attention. By contrast, in the block copying task, the blocks are identical in shape and function and easily distinguished by color, a much simpler search. In visual search, the object recognition task differs, and match-to-sample is a more central computation for a successful trial and can be guided by the image of the presented search target which may sometimes require attentional scrutiny but not always. Thus, the portion of the duration histogram greater than 150ms is larger for VS than for BC, and both are much smaller than SD.

Overall, one sees that a large percentage of fixations have a duration greater than 150ms. This point is significant because it is the amount of time shown in Thorpe et al. (1996) for yes-no decisions in their image categorization task. It corresponds well to the time needed for a visual signal to traverse from retina to prefrontal cortex where it is presumed decisions can be made (Thorpe et al. 2001). The visual signal is thus kept stationary (modulo microsaccades and drift) as it is processed during a full feedforward sweep and thus this corresponds to our definition of *Seeing.* Note that this is what DiCarlo et al. (2012) require to define invariant core object recognition. The distribution of fixation durations and latencies constrain potential explanation for gaze behavior to those solutions that include computational elements that can effectively control and use those differences. Attentional scrutiny is one of these.

Our VS experiment allowed us to examine the choices of where subjects fixate and cumulative results from the whole experiment are shown in the plots in Figure 5. We observed 2 main types of fixations in the data. *Look-at* fixations are those where the gaze point lands on a table or cage, potentially on objects. *Environment fixations* are those where the gaze point lands anywhere else in the environment where there are no objects. Environment fixations are most frequent at the start of each trial. After an environment fixation, subjects tend to move towards the direction they just viewed. The number of environment fixations do not change significantly over the course of the 12 trials performed by each subject so there seems little learning of the environment during the trials even though it is fixed across trials. Among the environment fixations, 41% of environment fixations are directed towards the floor (height of 3D projected gaze point < 50cm), and 60% of environment fixation sequences occur between changes of table group, and 90% of look-at fixation sequences are spent looking at the same table group. In these, the viewpoints seem clustered around the un-occluded cage openings (recall Fig. 1B), that is, *visibility affordances*. The cages purposely have one or more sides blacked out to force subjects to move around to a viewpoint that is not blocked. Otherwise, a target object might be visible from the experiment starting position. However, in order to use a visibility affordance, it must first be detected and its location determined. Visibility is not difficult to determine from any viewpoint; a standard ray-tracing algorithm would suffice (e.g., Durand et al. 1997). We detected 755 instances over 406 trials of indirect fixation path from non-visible to visible viewpoints, and of these 167 instances in 127 trials of fixation maintained on same cage/table while traversing to the final viewpoint. To summarize these cumulative behaviors, subjects tend to move in the direction of gaze, develop a spatial gist of the test environment early, do not need to look more or less at the environment as trials progress, and use visibility affordances as a primary guide for their viewing positions.

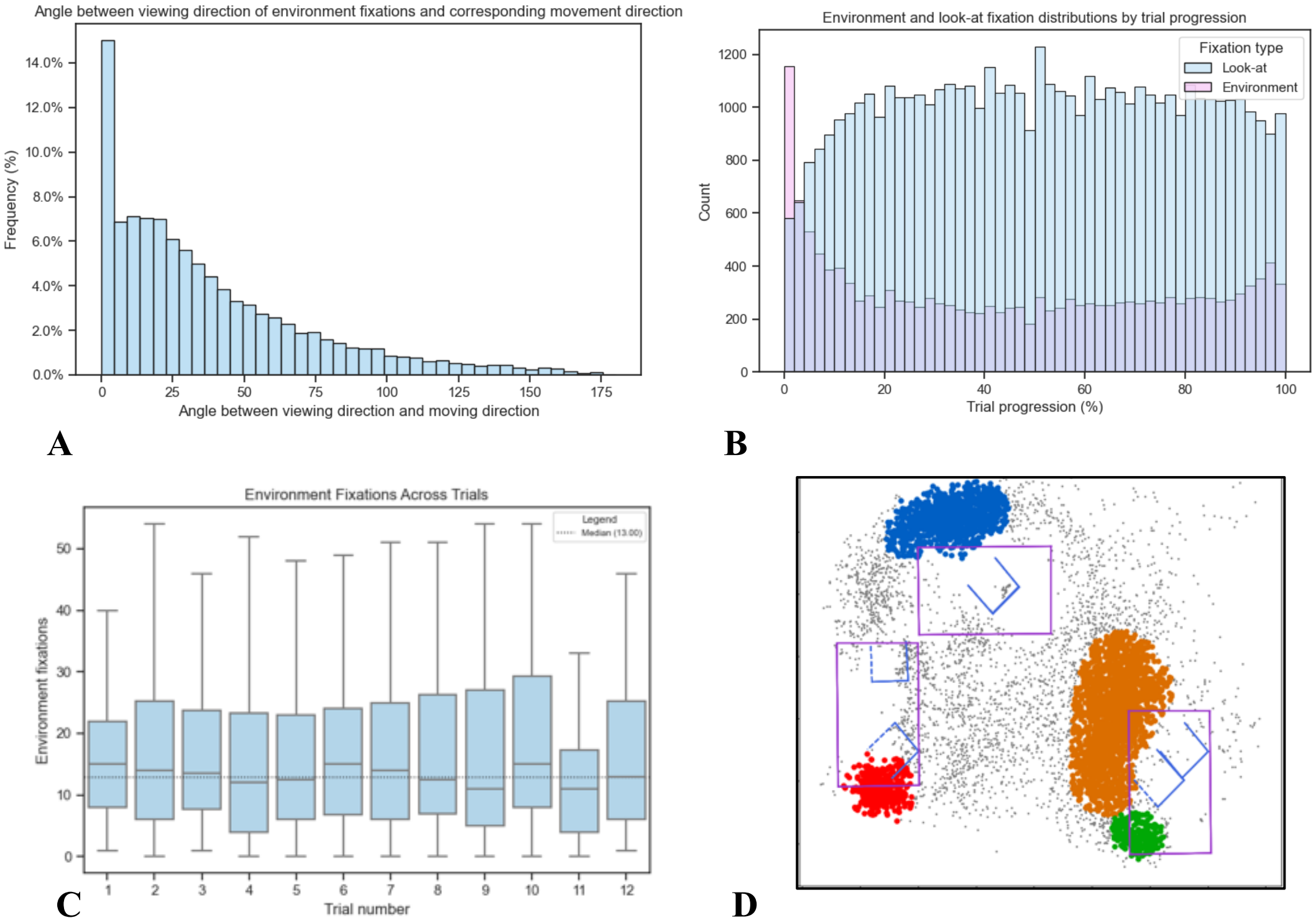

**Figure 5. Cumulative Results on Fixation Target Choices in VS**. The experiment involved 72 subjects. 4 different table/cage layouts were randomly assigned to subjects, and each performed 12 trials on the same layout, half target-present, half target-absent. We observed 2 main types of fixations in the data: Look-at fixations (fixations where the gaze point lands on a table or cage, potentially on objects) and Environment fixations (fixations where the gaze point lands anywhere else in the environment where there are no objects). The shape of the plots remains similar if data separated into target-present and target-absent groups. **A.** Histogram of the angle between the viewing direction of the current fixation and the movement direction to the next fixation. Many viewing directions line up almost exactly with the moving direction. **B**. Histogram of number of environment fixations and look-at fixations during the course of an individual trial. Regardless of actual length, each trial is mapped onto its percentage progress. Environment fixations peak at the start, look-at fixations stay even throughout. **C.** Boxplot of the number of environment fixations across trials. There was no significant difference between any trials, and no apparent trends. **D.** Bird's eye view of the layout of tables and cages with each dot representing one instance of subject position. The colored dots represent groupings of view towards particular cage openings. Viewpoints cluster around the cage openings, that is, *visibility affordances* (see text).

The last surprise arose from the BC task where parallelism in behavior execution and planning was observed. Conventional thought might be that one grasps what is fixated (or perhaps the just-in-time strategy of Land et al. (1999) but more on this later). What we found differs. Among the 167,336 fixations from our 90 subjects performing 720 trials of block-copying, we counted 5,814 block grasp-and-pickup actions. Among these, 2,367 did not include concurrent fixation on the grasped block. In fact, the fixation on the grasped block occurred several fixations previously. These are memory-guided grasps; clearly there are other kinds of grasping behaviors as well. Importantly, every subject displayed this characteristic. In other words, in each trial about 3 or 4 such actions were taken. Memory of what was seen several fixations in the past was sufficient for the grasp action. Further, during these grasps, the eyes were fixating elsewhere presumably for different purposes relevant to the task or to planning the next movements. An example is shown in Figure 6. There, it appears as if the subject is checking the location of the block being grasped on the model perhaps to confirm where to place it next. Such comparative actions would be very similar to the kinds of object matching that must be taking place in the same-different experiment. Subjects can interleave behaviors of the semi-independent motor actions that their body permits (i.e., moving head and eyes independently of hands). This seems a perfect example of being 'able to walk and chew gum at the same time', something humans do without much conscious deliberation.

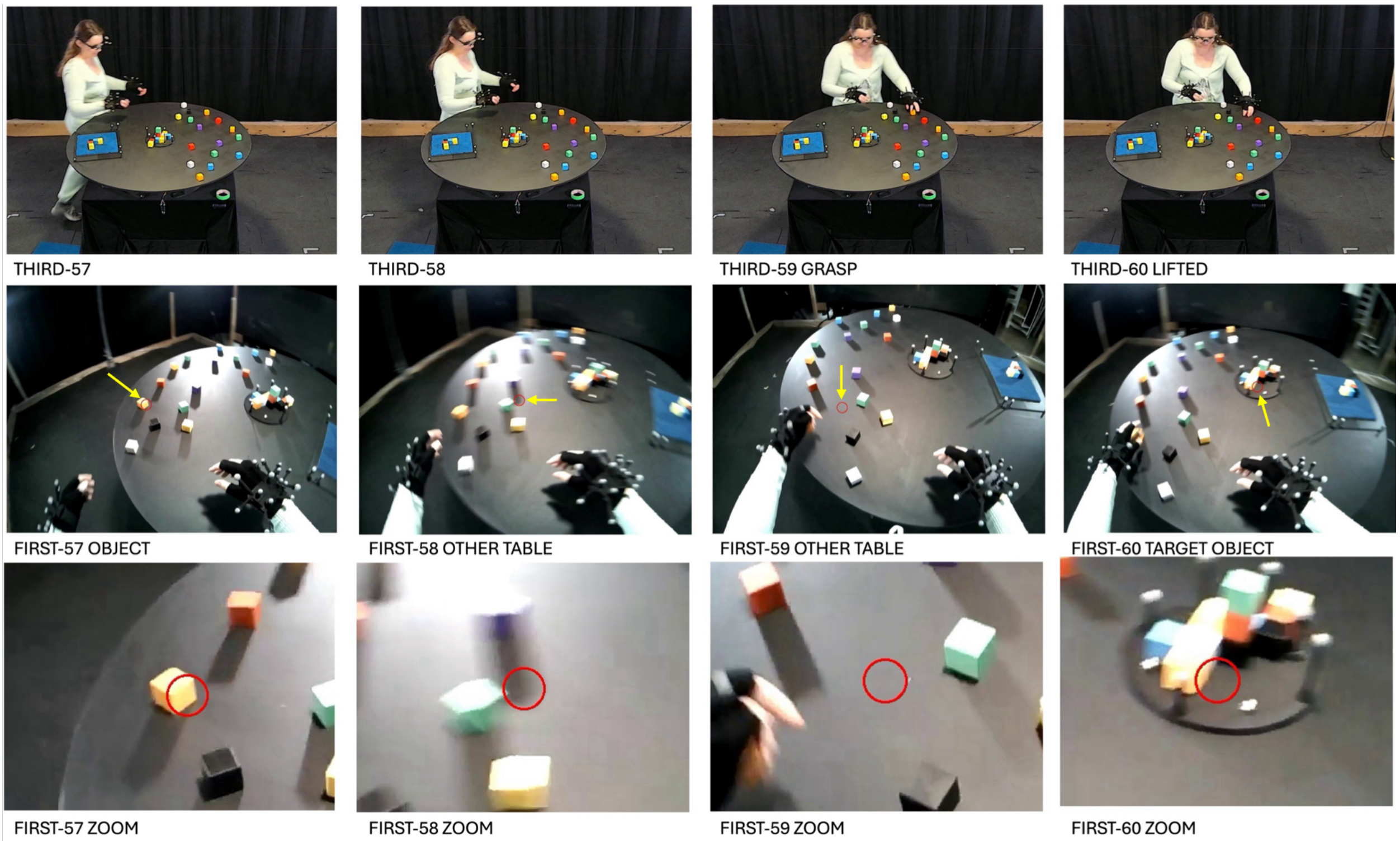

**Figure 6. Behavior Parallelism and Memory-Guided Grasping in Block Copying**. The figure shows consecutive fixations from subject 81 on trial 6 with zero turntable rotation. The bottom row shows enlarged portions of the first-person view of the experiment. The red circles are the fixation points, and these are highlighted by the yellow arrows in the middle row. The top row shows the third person view. In the FIRST-59 panel of the middle row, the yellow block - fixated in FIRST-57 in the bottom row - is being grasped by the left hand while a blank spot on the table is fixated. That block was fixated but grasped only as it moved closer to the left hand due to table rotation. The FIRST-60 fixation in the bottom seems as if the target model is being checked for the location of a yellow block in the copy while it is being reached for. This shows two different kinds of behaviors. First, grasp is guided by memory and is not a just-in-time activity as previous authors have suggested. Second, the model checking is a component seen in the same-different experiment and here that is performed in parallel with the grasp behavior.

Importantly, the data in the previous tables and figures gives no hint of a random or probabilistic process. If the process of eye movement and was in fact random the distributions of fixation durations and latencies would show no regularities. If they were probabilistic following a single strategy (e.g., Bayesian Ideal Observer), the distributions would be much more similar. The data does not show a single solution policy at play across subjects nor even across the trials of a single subject. If a subject does things differently, it means there was a decision rule at play to take them on different path. This raises a natural question: *Is there a relationship among fixations in these sequences?* If there is, can we infer or decode that relationship from the eye and head movement data in the context of the observed scene?

# 3 Relationship Among Elements of a Visual Gaze Sequence

## 3.1 Previous Views on a Purposeful Relationship Among Eye Movements

Several authors from multiple disciplines have argued for purposeful links between eye movements and cognition. The experiments and explanations proposed by Yarbus (1967) have already been described and are consistent with their being a purpose for eye movements. Perhaps the earliest suggestion from the computational community comes from Barrow & Popplestone (1971) suggesting that visual object recognition is improved through active observation since more information may be gathered and ambiguities resolved, clearly, assigning a purpose to the active observation. Bajcsy re-energized this view (Bajcsy 1988) focussing on active sensing as the problem of intelligent control strategies applied to the data acquisition process that depend on the current state of data interpretation including recognition. Aloimonos (1990) made purpose a primary ingredient for active perception. Ballard's Animate Vision proposal (Ballard 1991) asserted that visual calculations are embedded in a sensory-motor behavioral repertoire. Tsotsos showed how there is an advantage in terms of computational complexity for problem solutions when they are addressed with active rather passive perception methods (Tsotsos 1992). Visual processing is not separate from cognitive or motor processing, rather, these are interlinked in terms of integral behaviors. Liversedge & Findlay (2000) write that eye movements reflect many psychological processes underlying various cognitive tasks. They argued that deciding where and when to move the point of fixation are key aspects of eye-movement control and that understanding the relationship between the two is necessary to understand fully the cognitive processes reflected by eye movements. Spivey & Dale (2011) suggest even greater complexity for changes in fixation. They argue that eye movement processes do more than simply reveal the temporal dynamics of cognition during problem solving. Eye movement processes can also influence the cognitive processes that go into an attempt to solve a visual problem. Finally, the link between eye movements and cognition is central to the body of work from the Ballard-Hayhoe team and their collaborators (Ballard et al. 1992; Land & Lee 1994; Ballard et al. 1995; Land et al. 1999; Hayhoe 2000; Land & Hayhoe 2001; Pelz et al. 2001; Shinoda et al. 2001; Treisch et al. 2003; Hayhoe et al. 2003; Hayhoe & Ballard 2005; Rothkopf et al. 2007; Tatler et al. 2011; Bonnen et al. 2021; Matthis et al. 2022; Muller et al. 2023). Our own experiments were inspired by the assertions and questions these previous authors had posed.

## 3.2 The Data Strongly Suggest that Gaze Sequences have a Purpose

Figure 7A shows what an observed pattern of 7 fixations looks like on one of the test objects in the SD task. In Figure 7B, the actual 1st person recorded images for those fixations are shown. The 1st person images do not easily reveal, on their own, any purpose nor would it be possible to even extract object identity since the object's back side is fully occluded. However, when viewing the visualization of 7A, they strongly suggest that there is some reason that underlies them all. The same is true for Figure 7C. These six fixations go back and forth between similarly appearing components of the two blocks of the same-different task. It is as if there is a search for differences or a construction of a piece of geometric model that might be comparable. These fixations seem quite purposeful. These are good examples of the kinds of fixation patterns whose meaning in the context of visuospatial problem-solving we wish to understand. Even though the data appear to suggest purpose, the possibility that there is no connection among fixations must be considered and that is presented next.

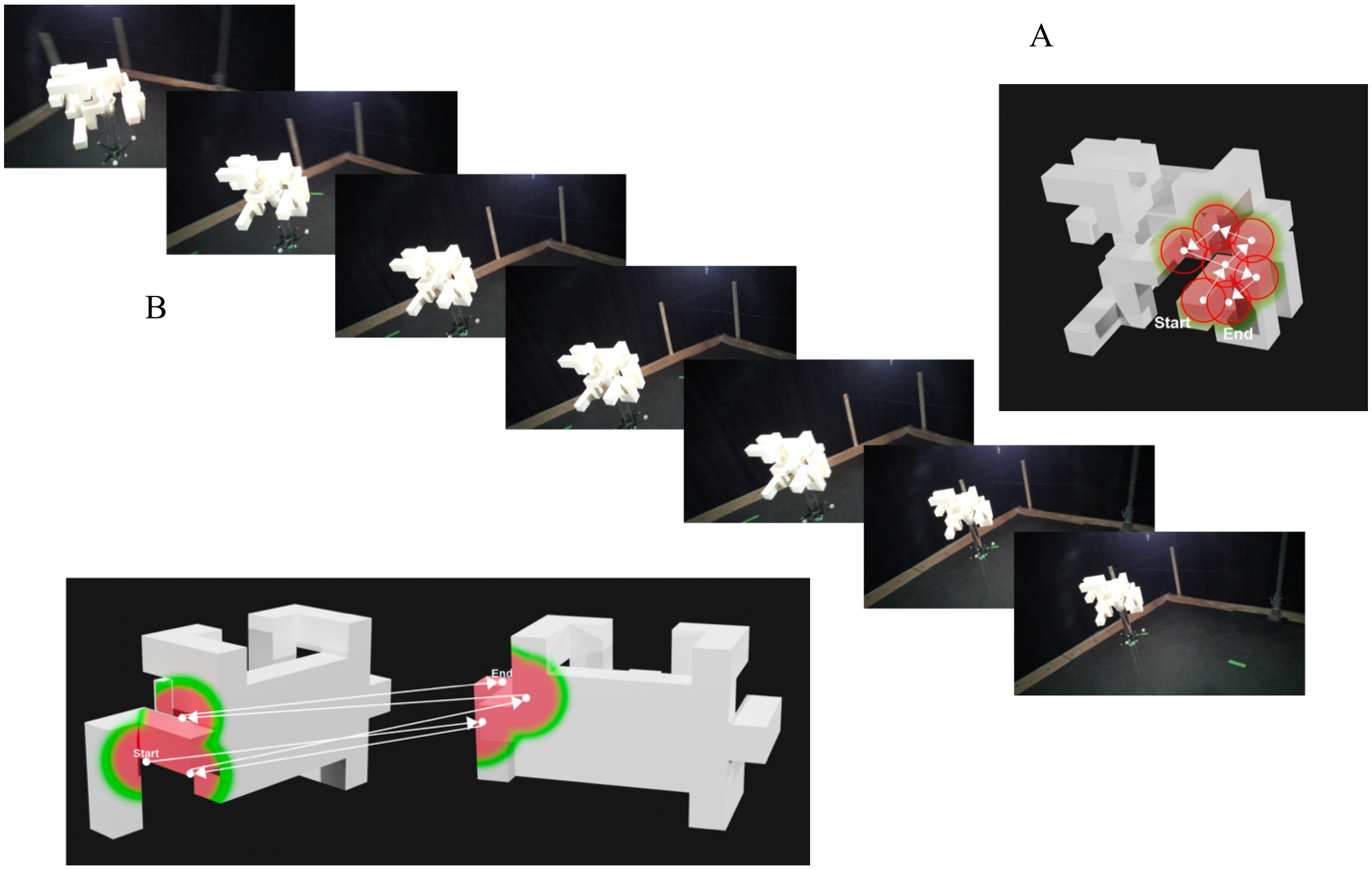

**Figure 7. Two Examples of Multi-Fixation Sequences.** These are visualizations of actual data from Solbach & Tsotsos (2023). **A.** The top right panel shows a visualization of an actual sequence (Subject 21, Trial 7) of 7 consecutive fixations (white dot at head of an arrow) with the start and end points of the sequence labelled. This is not one of the elements of group size seven of Figure 3 because there are two objects involved. The green ring around each fixation gives the error bound of our fixation method (1.1°). White: Center points of the recorded fixations (given in x- and y-coordinates). Red: Is the 90% confidence level. For comparison, a human fovea subtends 1.67° of visual arc in diameter. **B.** The sequence of overlapping images beginning from the top left shows the actual raw images in 1st person view as seen by the subject for the fixations in part A. The change of 3D viewpoint from one to another is obvious by noticing the differences in object pose and size changes. The brown framing elements in the image are part of the room wooden frame with blackout curtains. **C.** A second visualization example from the dataset that involves 6 fixations moving back and forth between the two objects all in nearby visually similar regions (Subject 11, Trial 12).

## 3.3 The Possibility of No Purposeful Relationship Among Eye Movements

We first address the possibility that there is no purposeful relationship among eye movements of any kind. Let us set a hypothetical current 3D point of fixation as $(x_f, y_f, z_f)$. The head and eye positions and poses are defined by:

- head position is $(x_h, y_h, z_h)$ (assuming some external coordinate origin);
- head rotation is denoted by $\phi_h$ (pitch), $\theta_h$ (roll), $\psi_h$ (yaw);
- left and right eye centroids are fixed within the head, $(x_l, y_l, z_l)$ and $(x_r, y_r, z_r)$ and defined by fixed offsets from $(x_h, y_h, z_h)$;
- right and left eye optical axes through the eye centroids to the point of fixation are given by 2 angles each: $(\phi_r, \psi_r)$ and $(\phi_l, \psi_l)$ and intersect at $(x_f, y_f, z_f)$;
- right and left eye torsion about the optical axes is specified by angles $(\theta_r, \theta_l)$;
- neck flexion, extension, and side-bend are given by the angles $(\alpha, \beta, \gamma)$. The head has actual axes of rotation only for yaw and pitch, not roll, and the full range of head motion even in those directions is only accomplished by adding in neck movement.

This description involves many variables, and we note that the variables associated with the two hands are not included (we record wrist position only). The variables we include are not all independent. The optical centres of the eyes are related to the head centroid. Some of the rotations will be limited by how the head is positioned. In other words, the situation is more complex. We can assume that the ranges for each of these degrees of freedom are known. The space of possible configurations forms a high-dimensional space and is enormously large. We will define the current *visual fixation* as the point $(x_f, y_f, z_f)$. and the current *visual gaze* as the vector $\vec{E} = (x_h, y_h, z_h, x_l, y_l, z_l, x_r, y_r, z_r, \phi_h, \theta_h, \psi_h, \phi_r, \psi_r, \phi_l, \psi_l, \theta_r, \theta_l, \alpha, \beta, \gamma)$. Together these define the current *view.*

From the current fixation and gaze any subsequent point of fixation $(x_f', y_f', z_f')$ is selected by choices of values for the variables of gaze $\vec{E}'$. Random choice within such a high dimensional space would mean one would observe human subjects showing wild changes moment-to-moment; this is not observed by any current or past examination. The viewpoint changes that have been observed remain localized and seem spatially related to each other. One way these could remain localized yet randomly chosen is that they are selected from a region of relevance computed by a gist or salience algorithm or even given to a subject in advance.

Still, this would not suffice to explain the orderly pattern of fixation statistics shown in Figures 4 and 5. Nor would it suffice to explain why there was no improvement in accuracy during successive trials in all three of the tasks. Random selection within a region of relevance would not behave this way. Random selection could not explain the post-trial questionnaires completed by subjects where they related their impressions of the strategy they used; no one reported a random looking approach.

Finally, the simple consideration of the combinatorics of this scenario when compared with what is observed makes things clear. Our experimental setup has a floor space dimension of 4.3m x 3.4m. If the head centroid of a subject can be anywhere within say 3.5m x 2.5m in that space (no unusual body poses), with a height from 1m to 1.75m, and if position is quantized to 1cm cubes, then there are 6,562,500 possible locations for a subject's head centroid. From each, if we quantize the 12 angular dimensions to 5° (human eye movements seem accurate to sub-degree ranges), this means the number of viewing configurations becomes 5,184 from each position. The number of possible views a subject can execute is over $3.4 \times 10^{10}$. In our experiments, our subjects required an average of 103 fixations per SD trial, 77 fixations per VS trial and 231 fixations per BC trail. It seems highly unlikely that a random selection out of many trillions of possibilities would lead to such results. We thus push forward on our goal to uncover purpose underlying fixation sequences.

# 4 Inferring What a Gaze Sequence Might Represent

Here we summarize our findings on further mining the SD, VS and BC data to demonstrate that sequences of fixations are purposefully linked by specific algorithmic goals. In each trial, for all three tasks, viewpoints seem neither random nor unstructured. No two trials are the same. Subjects reported purposeful strategies. We hypothesized that the eye, head and body movements that set the viewpoint are dependent on the progress of an underlying algorithm which in turn is dependent on the data those fixations acquire; there is a causal connection. Each view of the world has a spatial, temporal and causal context. In a very real sense, we are decoding the meaning of the fixation sequences observed.

The procedure for this inference is regrettably not a formal one. Consider the scenario where in all cases, there is only a single fixation on an object, and the subsequent fixation moves away. This might mean that the observer was able to extract whatever information was needed from that single view and then moved on. If there is more than one consecutive fixation on the same object, then one might assume that the observer is accumulating additional information before moving on with their task. The questions that remain include: What exactly is that additional information? How is the new 3D fixation and gaze determined to best acquire that additional information? How is that new information integrated with what is already known? How is it determined that the information accumulation process is complete? It is unlikely that these questions can be answered with our data alone, but we here report some progress.

If a subject views some object only once, then it is difficult to pose a different explanation than the one in the previous paragraph. However, when subjects execute more than one fixation, one might imagine examining relationships within fixation groups. It might be the case that the groupings of 2 to 8 and higher fixations shown in Figure 3 have more specific meaning rather than simply acquiring more information. The examination of all these groupings and their constituent subgroups is clearly time intensive (if there are $n$ temporally ordered samples in an experimental trial, then the number of ordered sequences of length 2 to $n$ is given by $\sum_{s=2}^{n}(n-s+1)$; our $n$ values reach into the hundreds and the number of trials totals 2,430; Table 1). Automated mining methods on this data yielded no results (Solbach 2022). Surprisingly, our actual first discovery originated with a manual and somewhat fortuitous search process. On looking at many sets of two, 3 and 4 consecutive fixations, we noticed puzzling coincidences that quicky led to hypotheses about relationships. Those fixation coincidences mostly involved triggers to our memories of specific computer vision algorithms. Once the algorithmic connection between fixations was hypothesized, code could be written to search the set of all fixations for instances. What we found appears in the next sections. It would be inconceivable to think that one might explain all fixation sequences in this manner. Although the number of instances we have detected is significant, it far from covers the extent of our data. In part, this is due to the combinatorial nature of the data as mentioned previously, and in part due to the analysis not yet making the appropriate computational connections. A great many fixations can certainly be attributed to pure exploration yet how to label these and exclude them from further consideration is uncertain.

## 4.1 Gaze Behaviors

There does exist a seminal proposal for how sequences of fixations on a scene may be linked, namely, the Visual Routines concept of Ullman (1984). Ullman described these routines as particular kinds of algorithms for solving visuospatial problems, such as inside-outside relationships or curve-tracing and each involved changes of attentional focus. He was clearly concerned about how shifts in the internal processing focus related to eye movements and how these spatial relationships seemed invariant to eye position. However, experimental detail on eye movements for such visual tasks had not yet been obtained and certainly not in an active 3D setting. Solbach (2022) showed how the gaze sequences observed in SD (recall Table 1, where the length of observed fixation sequences ranged from 6 to 800), could be decomposed into specific strategies for solving sub-tasks of the main same-different problem. For example, if a subject looks back and forth at locations of similar appearance on the two target blocks, perhaps they are building internal models of those regions to test for differences. Solbach termed this 'Alternating Fixation’, and an example is shown in 7C. In all, he defined 6 such strategies: Global Gist, Coarse to Fine, Outlier Detection, Alternating Fixation, Divide and Conquer, and Alternating View. However, these were all quite abstract and need a more fine-grained description and some of what we report below begins to fill this in.

It would be beyond page limits to fully explain each of the possible relationships we have uncovered so far. At present, these relationships seem to naturally group into several clusters. First there are the Gaze-for-Locomotion Behaviors (GLB), behaviors with sequences of gaze that may be short or long but feature all fixations clearly not looking at the task target objects but rather at the physical environment through which observers need to move. A second group we term Gaze Adjustment Behaviors (GAB). These are typically short sequences whose purpose is to better align or improve a perceptual computation. A third group comprises goal-directed gaze behaviors (GGB) which seem to have the purpose of completing a set of data acquisition (Seeing) acts towards a particular perceptual computation. Figure 6 showed two of these, Behavior Parallelism (that we now label GGB-1) and Memory-Guided Grasping (now labelled GGB-2) and are not repeated below (note the table below will begin with GGB-3).

Other gaze relationships might be termed Cumulative Gaze Behaviors (CGB), behaviors or perhaps more correctly characteristics or tendencies, that are revealed by looking across the full set of results with respect to a single variable. These have been shown already (Table 2, Figures 3, 4, 5, for a total of 12 different cumulative gaze characteristics) and are not repeated below.

It is unlikely that these groups cover all gaze actions and we continue to mine for more. We present 14 additional examples in tabular form from the GLB, GAB and GGB categories below. In all, 28 different human visual and motor problem-solving characteristics are reported across the three problem domains. It is not inappropriate to consider that these are the thoughts that Yarbus wrote about. Some are present in more than one problem; however, for most, such crossover has not yet been examined.

A detailed description of GAB-1 and GAB-2 follow these tables in order to fully explain the algorithmic connection. Such descriptions are possible for many of the others as well. Where available, the examples give the experiment type, subject ID and trial number (e.g., an example from the block copying task, trial 5 by subject 13, is identified as BC-S13-T5 so this can be confirmed in the datasets). Examples may be of 1st person view images, or of system generated visualization of gaze frusta sequences. The caption of Figure 2 provided detail on how to read these visualizations. The images included below are very detailed and are necessarily small; enlarged versions of each are provided in the Appendix, using the same labels.

### 4.1.1 Gaze-for-Locomotion Behaviors (GLB)

Each of the following show gaze behaviors that assist the locomotion of the subject required to actively address the visual task.

| | |
| --- | --- |
| **ID** | GLB-1 |
| **Behavior** | Early Spatial Gist<br>(Fig. 5B gives cumulative result) |
| **Explanation** | Subjects start off trials by fixating environment locations. These are shown by the sequence of grey frusta at the start point of this trial. This may provide an initial 'gist' of scene layout in order to decide on first moves of the search. |
| **Instances Found** | • 71% (615/864) of trials start with ≥ 1 environment fixation<br>• 54% (465/864) of trials start with ≥ 2 environment fixations |
| | |
| **Visualization** | VS-S95-T9 |

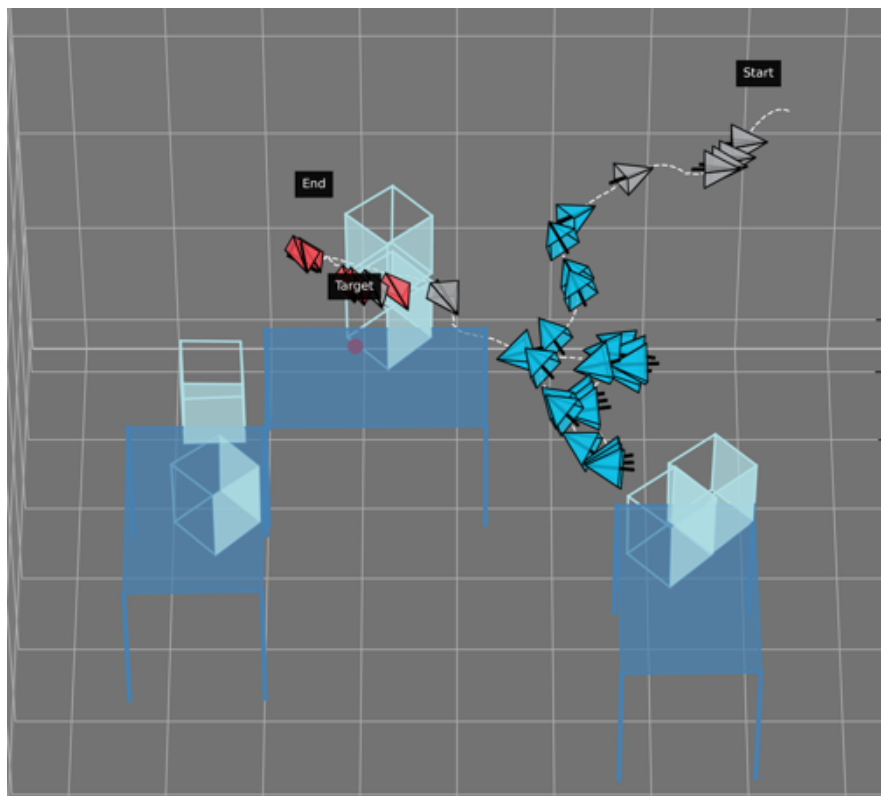

| | |
| --- | --- |
| **ID** | GLB-2 |
| **Behavior** | Free Path Confirmation<br>(short range) |
| **Explanation** | When a subject moves, they often fixate one point, then fixate an environment point (usually floor), then move in the free direction and then fixate a new point, as if they were checking that the space between gaze positions were free before moving. This appears in both SD and VS. |
| **Instances Found** | • in SD: 8,048 (out of 86,271)<br>0-118/trial, mean=9.55<br>• in VS: 19,620 (out of 66,594), 0–172/trial, mean=23.3 |
| **Visualization** | SD-S8-T4 Grey frustum near centre of image may reflect checking for a free path for next head motion. |

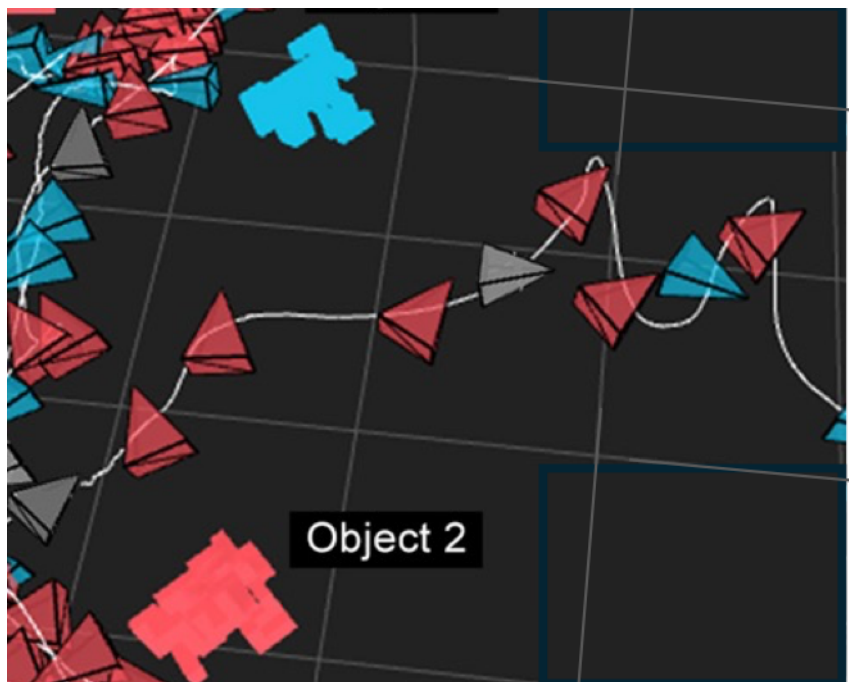

| | |
| --- | --- |
| **ID** | GLB-3 |
| **Behavior** | Search Region Transition (long range) |
| **Explanation** | When subjects seem to have completed their search from one location, they move to another and do so by checking the region around them for free space through which they can move. |
| **Instances Found** | • in VS, 60% of environment fixation sequences occur between changes of table group, highlighted by the green frusta. There are several instances (sets of 1 or more consecutive green frusta) shown in this figure. |
| **Visualization** | VS-S85-T3 |

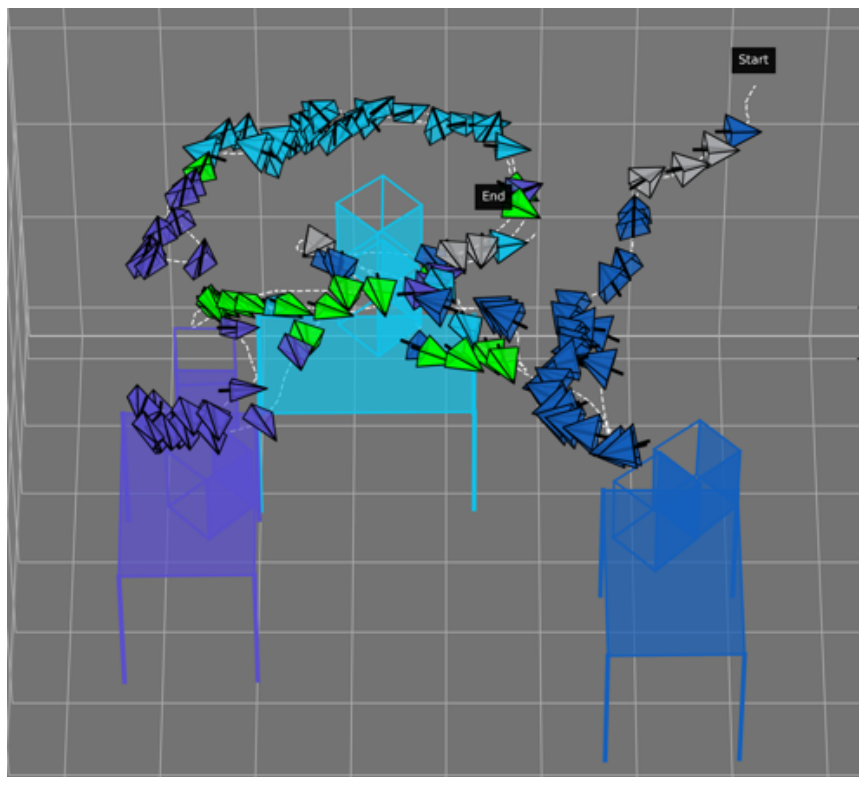

| | |
| --- | --- |
| **ID** | GLB-4 |
| **Behavior** | Fixate-and-Approach |
| **Explanation** | Subjects fixate and maintain fixation while moving closer to an object. Several fixations (red and cyan - recall color coding from Fig. 2B) appear all lined up. Note also the interleaving with environment (grey) fixations that likely assist with locomotion. |
| **Instances Found** | • in VS, 129 of 386 trials (target present trials with > 1 target look-at) had target fixation sequences where the distance to target decreased in the next fixation<br>• sequence length varied from 2-8 |
| **Visualization** | VS-S84-T9 |

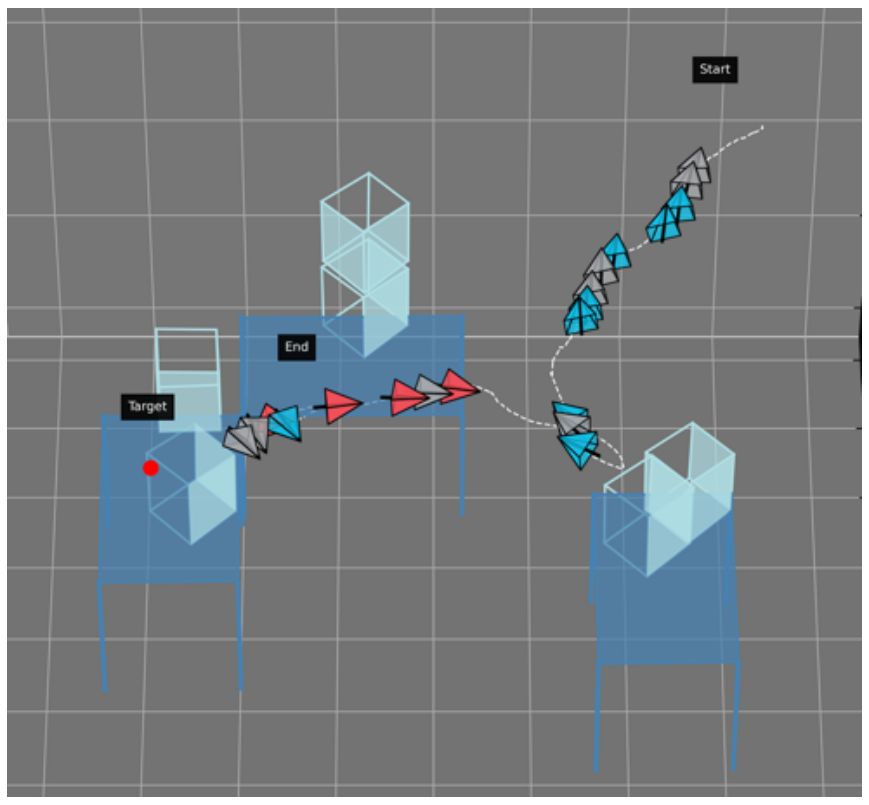

| | |
| --- | --- |
| **ID** | GLB-5 |
| **Behavior** | Floor Space Check |
| **Explanation** | Subjects frequently looked at the floor while moving, likely to assist with planning their next footfall while moving through the space. These are shown by the green frusta.<br><br>Floor view height set as a 3D projected gaze point < 50cm |
| **Instances Found** | • in VS, 41% of environment fixations are directed towards the floor |
| **Visualization** | VS-S84-T1 |

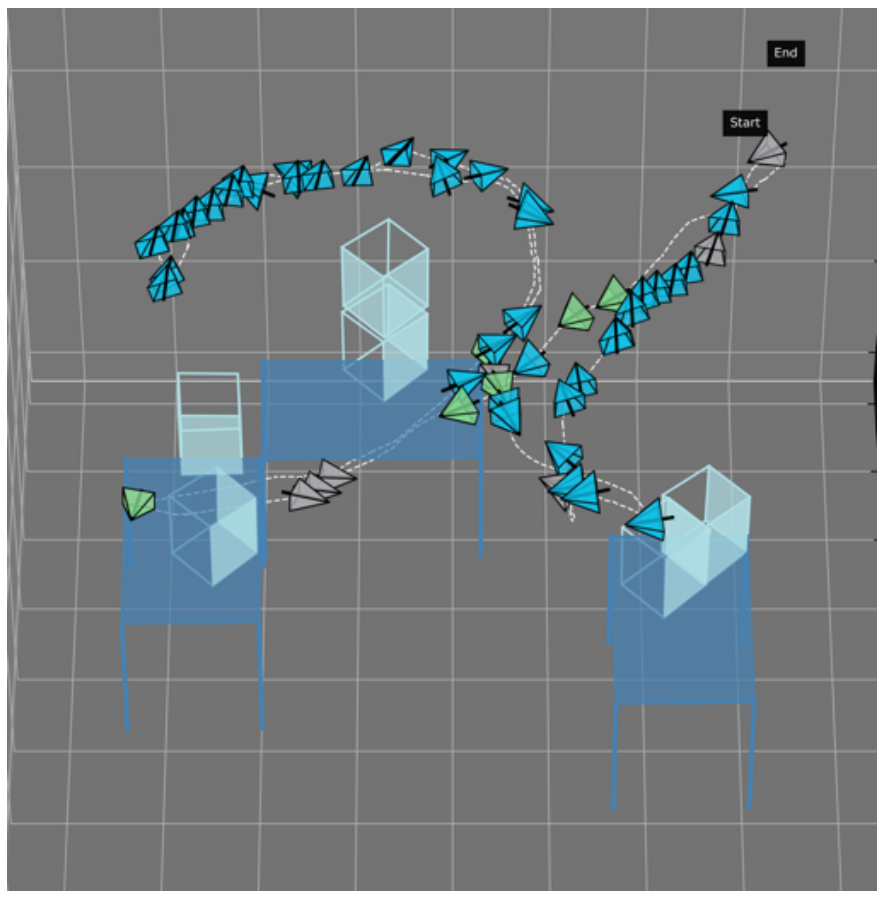

### 4.1.2 Gaze Adjustment Behaviors (GAB)

These are typically sequences of a small number of gazes that seem to adjust viewing positions in order to improve some perceptual processes. Typically, these sequences are short. They are not unlike some of the original demonstrations of the value of active vision seen in Aloimonos et al. (1988) where it was shown that difficult perceptual computations can be simplified with active vs passive viewing.

| | |
| --- | --- |
| **ID** | GAB-1 |
| **Behavior** | Resolving Alignment Degeneracy<br>Fully described in Section 4.2 |
| **Explanation** | View degeneracy can be detected by border ownership failures. It may be of 2 types. Here alignment degeneracy is shown. To correct for it, a shift to alternate gaze with same fixation point breaks the degeneracy and leads to better block segregation. In the example, the border ownership representation below the actual image shows the weakness followed in the next fixation by the improved result. |
| **Instances Found** | • in SD, 86 instances across 846 trials were found |
| **Visualization** | SD-S38-T17 Border ownership result. Size of red arrow gives confidence of a surface 'inside' relationship with respect to the line at the arrow base. Computed using method of Mehrani & Tsotsos (2021). View degeneracy is discussed in Dickinson et al. (1999) |

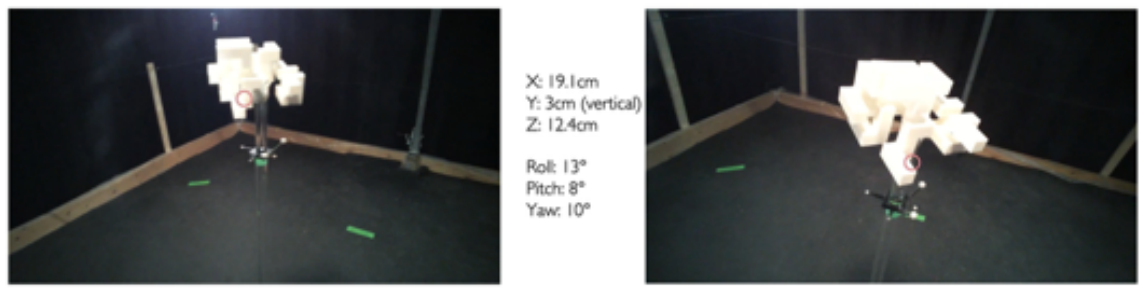

fixation 8

fixation 9

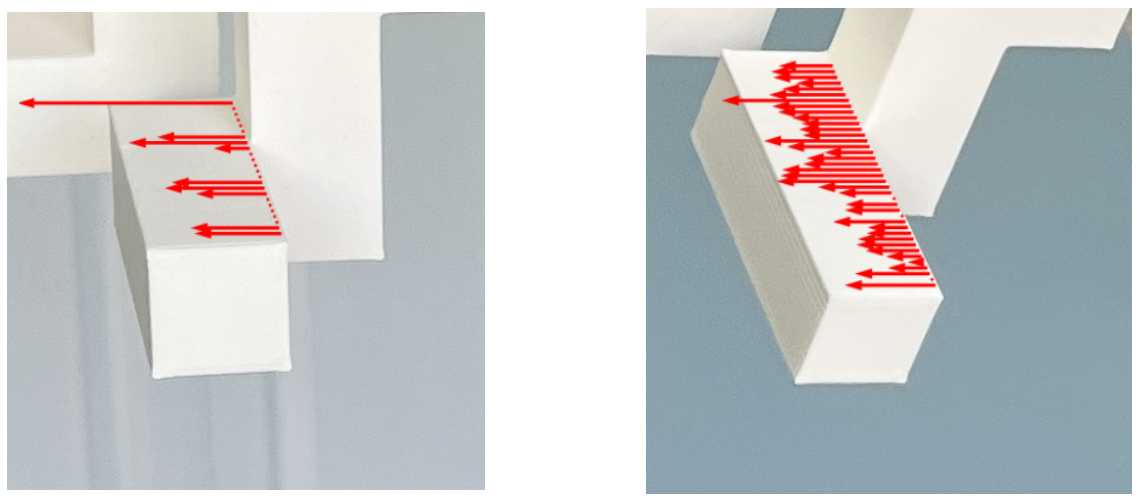

| | |
| --- | --- |
| **ID** | GAB-2 |
| **Behavior** | Resolving Resolution Degeneracy<br>Fully described in Section 4.2 |
| **Explanation** | Resolution degeneracy is detected by weak border ownership within object occluding contours.<br>To correct this, an observer can maintain fixation while decreasing viewing distance. |
| **Instances Found** | • in SD, across 846 trials of SD, 11 instances of changing distance were found<br>• 18 instances were found where both viewpoint and distance change was used to resolve the degeneracy |
| **Visualization** | This example is not from a subject trial; it is staged for demonstration. The top panel shows 2 views of same object at two different poses imaged from 100cm on the left. In the middle is the border ownership response showing poor detail within the occluding contour. The right images show the thresholded response. In the bottom panel, with no change to lighting, camera parameters, etc., the same object is imaged from 50cm. The difference in border ownership detail, especially interior, is clear. |

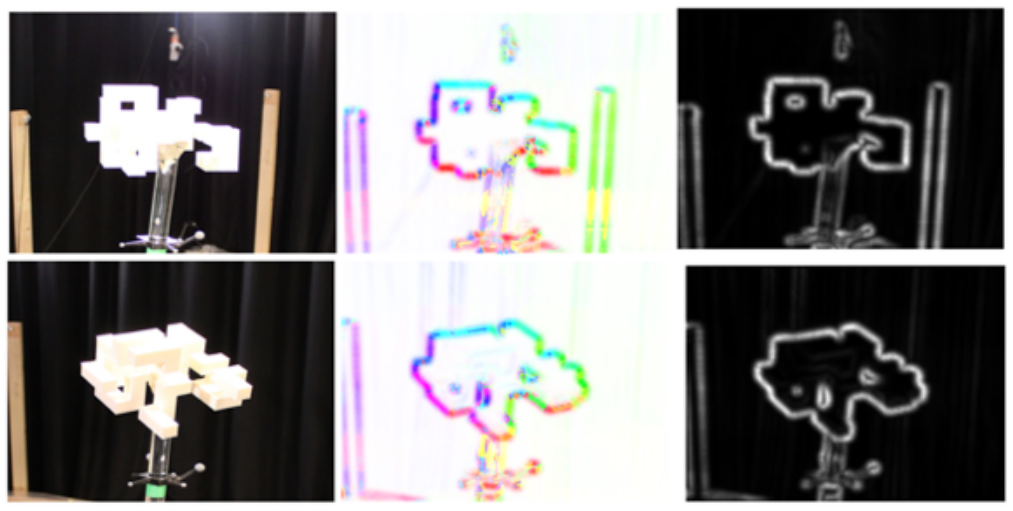

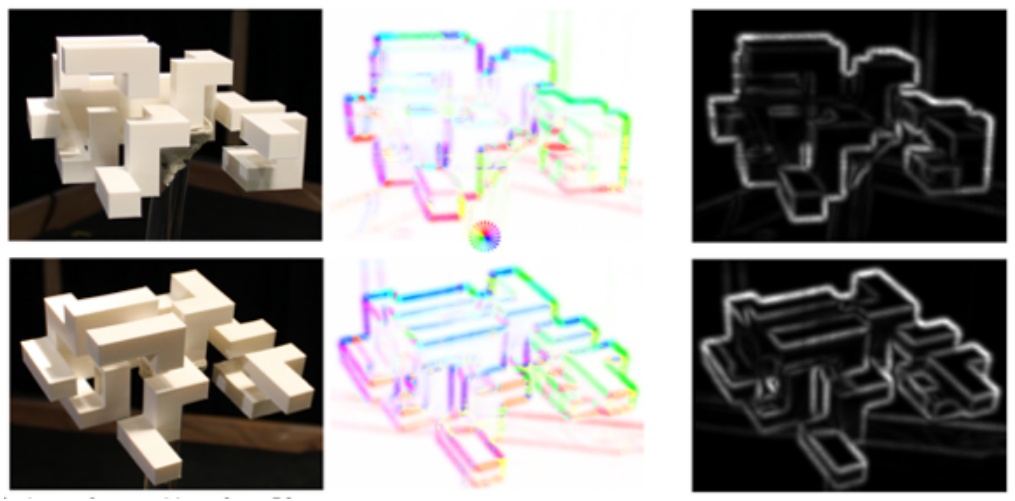

| | |
|---|---|
| **ID** | GAB-3 |
| **Behavior** | Restoring Binocular Fusion Region |
| **Explanation** | If a fixation point lands outside vertical and horizontal binocular fusional areas, eye torsion compensates by aligning retinal images (see Tyler 2007). The eyes prefer symmetric fixation for expanded binocular fusion. Eye torsion aligns gaze on objects establishing binocular fusion but in a narrow range.<br>Detection of torsional muscle action might trigger a gaze shift so that same fixation point is maintained but with a more symmetric alignment of optical axes. |
| **Instances Found** | • in SD, 178 fixation triples without head movement on-off-on horopter same location<br>• 1290 fixation triples with head movement on-off-on horopter same location<br>• 172 fixation triples without head movement on-off-on horopter different location<br>• 965 fixation triples with head movement on-off-on horopter different location<br>• 4392 fixations pairs with head movement from off to on horopter same location<br>• 578 fixation pairs without head movement from off to on horopter but in different location<br>• 2384 fixation pairs with head movement from off to on horopter different location<br>• 379 fixation pairs with head movement from off to on horopter different location ≥ 2 environment fixations |
| **Visualization**<br>(1st person view) | SD-S33-T13 Yellow overlayed bands represent fusional regions for horizontal and vertical binocular horopters.<br>Timestamps for the three successive fixation images are 8.1, 8.2 and 8.5 sec.<br>Head pose values are shown on the right. Note that the transition to the second fixation involved no head movement while the transition from 2nd to 3rd involved both head and eye movement. The eye movement led to a reduced binocular fusion situation which the eye/head movement corrected. |

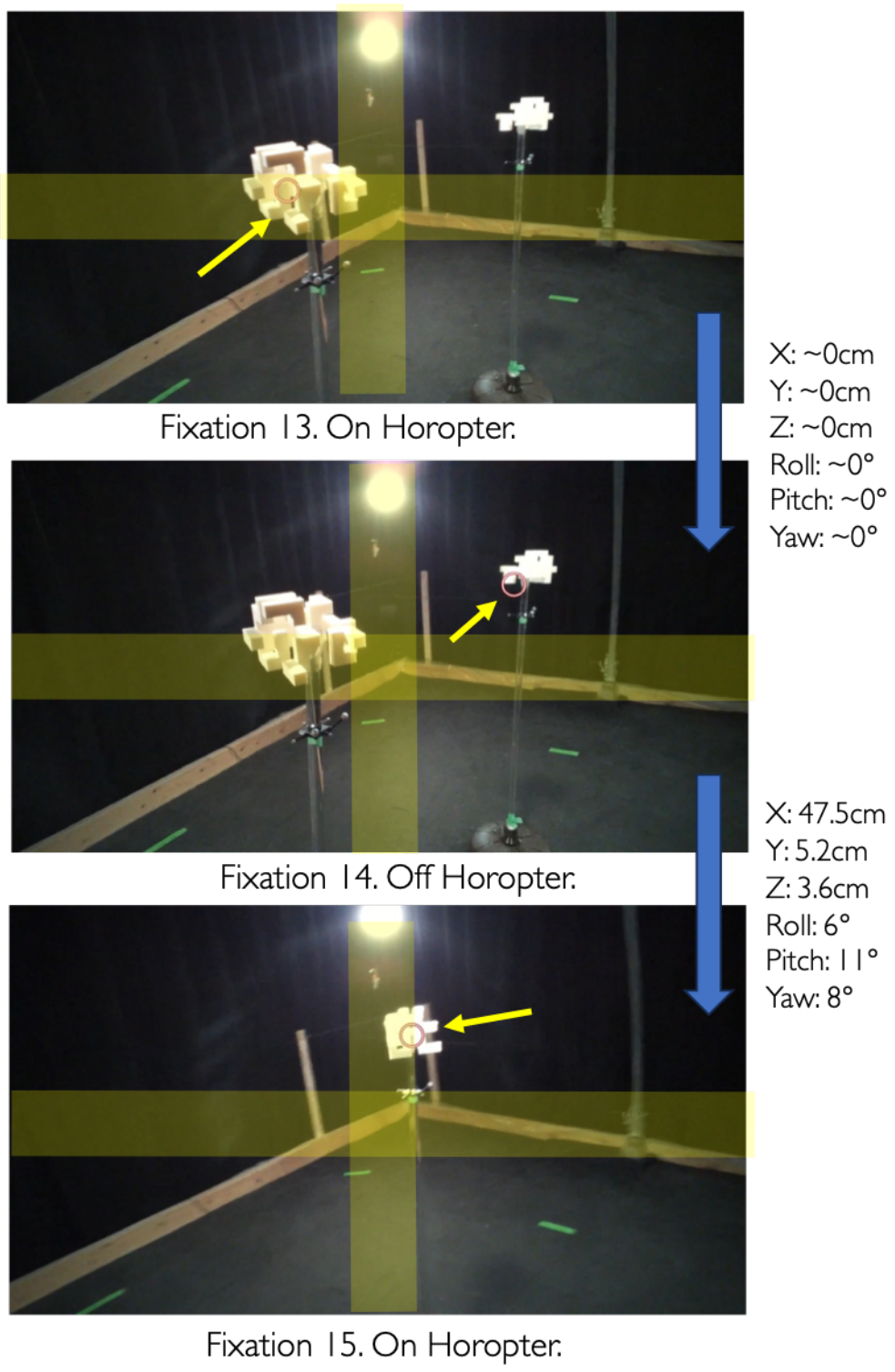

### 4.1.3 Goal-Directed Gaze Behaviors (GGB)

Goal-directed gaze behaviors seem to have the purpose of completing a set of data acquisition (Seeing) acts towards a particular perceptual computation. GGB-1 and GGB-2 were presented earlier.

| | |
| --- | --- |
| **ID** | GGB-3 |
| **Behavior** | Clearing Occlusion |
| **Explanation** | Subject begins viewing a location (table or cage) at an obstructed view, then fixes that by moving to an unobstructed view, without ever looking away from the location. The image insets give the first-person view at each of the gaze positions showing how a particular location (the fixation red circle) is maintained (better viewed in enlarged version in the Appendix). |
| **Instances Found** | • in VS, 167 sequences in 127 trials with such sequences were found |
| **Visualization** | VS-S15-T7 |

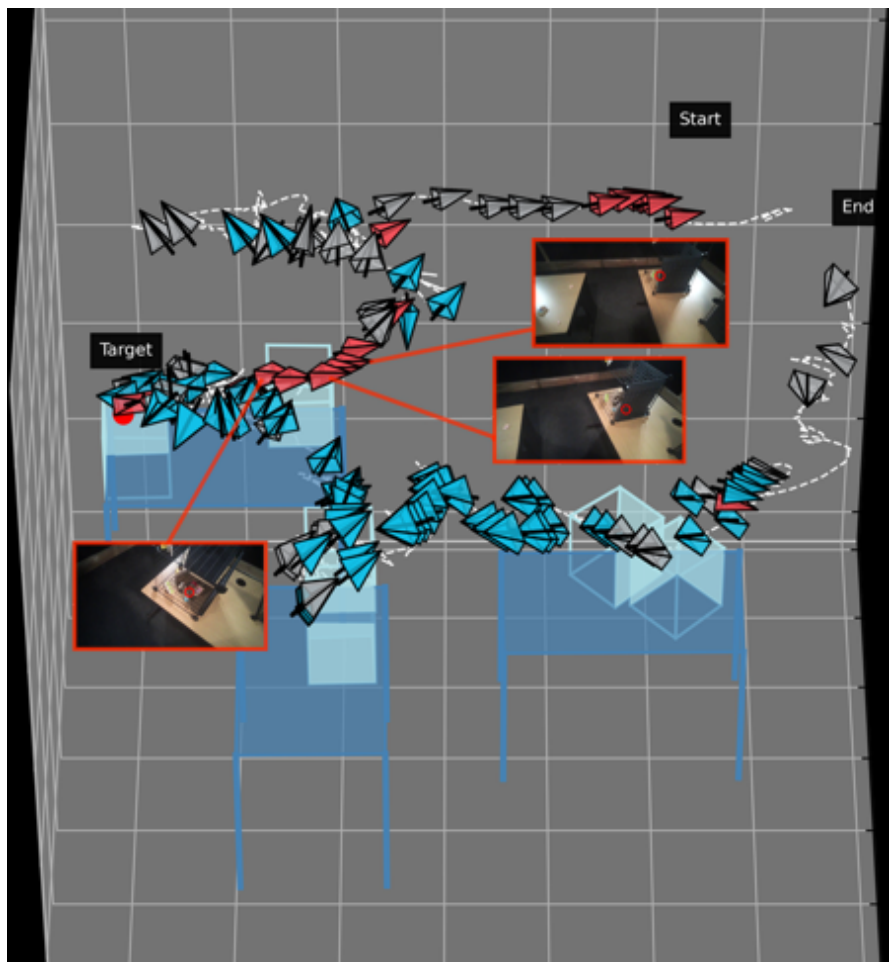

| | |
| --- | --- |
| **ID** | GGB-4 |
| **Behavior** | Computing Structure from Motion |
| **Explanation** | Subjects maintain fixation on an object as they locomote around it. We term this motion *Pinned Fixation Locomotion.*<br>They may be computing structure from motion. |
| **Instances Found** | • in SD, 901 instances of Pinned Fixation Locomotion were found.<br>• sequence lengths between 4 and 15 (mean=6) |
| **Visualization** (1st person view) | SD-S27-T10 The classic algorithm of Koenderink & van Doorn (1991) for the structure-from-motion problem shows how to uniquely infer shape from the sequence of projections of 3 views of 4 corresponded points on an object undergoing affine motion transformation. This example seems to be acquiring such views. |

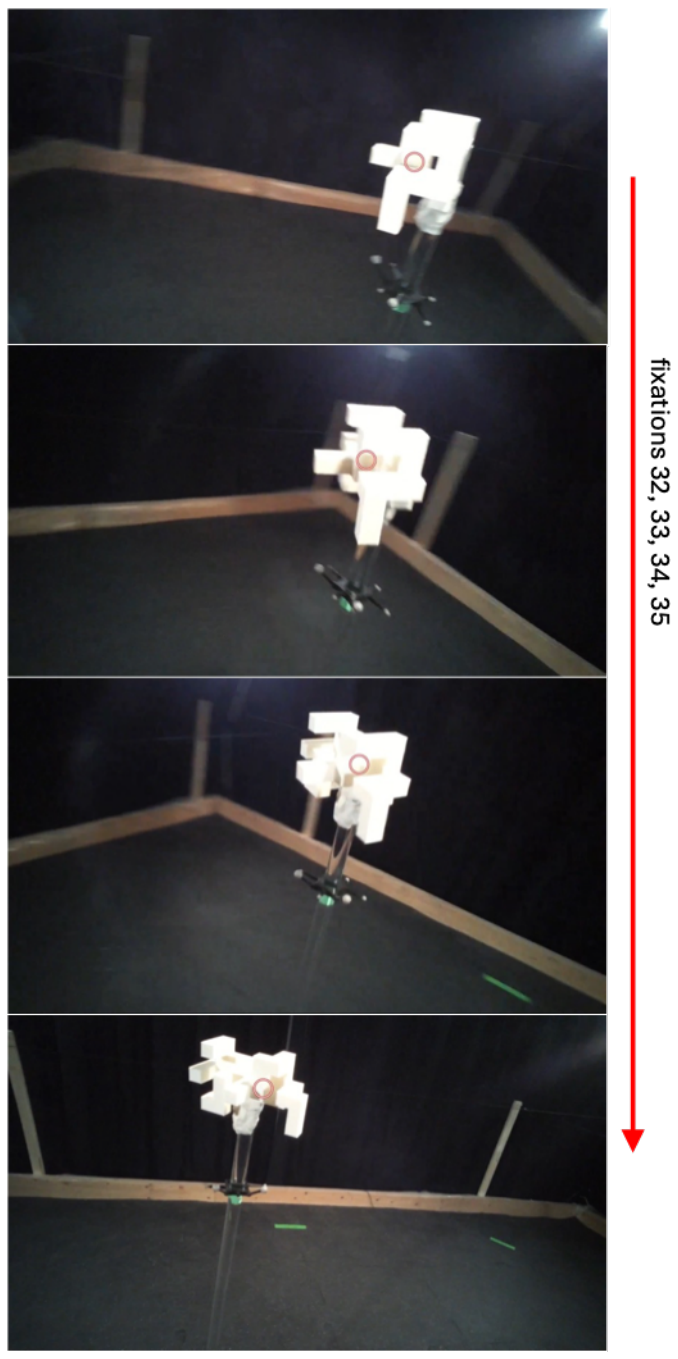

| | |
|---|---|
| **ID** | GGB-5 |
| **Behavior** | Geometric Alignment via Head Rotation |
| **Explanation** | This may be the 3D active observer equivalent of the Mental Rotation observed by Sheppard & Metzler (1971) in their same-different task. Object comparison may require alignment of internal and external models; head roll is a physical counterpart of mental rotation. |
| **Instances Found** | Many instances were found in SD and subjects utilize all three degrees of freedom when moving their head, not solely roll, although the images make roll actions most apparent.<br>The plot below shows head rotation in degrees in each of 3 directions. Amount of rotation increases with object misalignment. |
| **Visualization**<br>(1st person view) | SD-S31-T7 Time-stamped samples from a 12-fixation sequence showing pinned fixation followed by a roll (the last 4 frames of the example). |

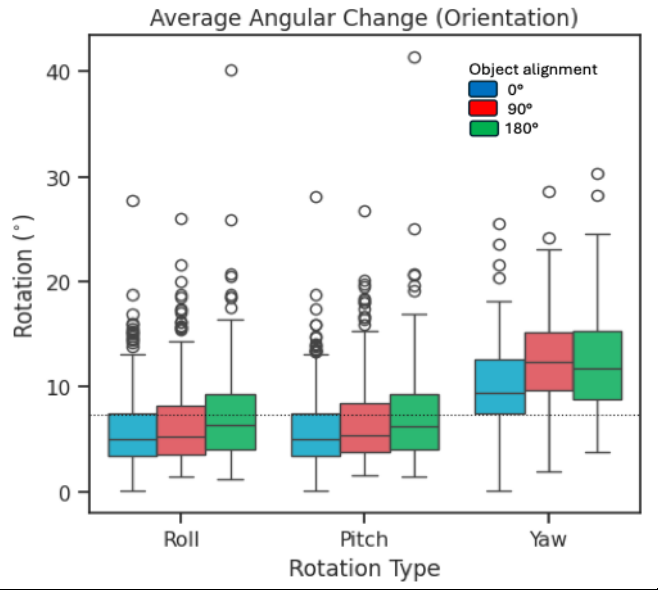

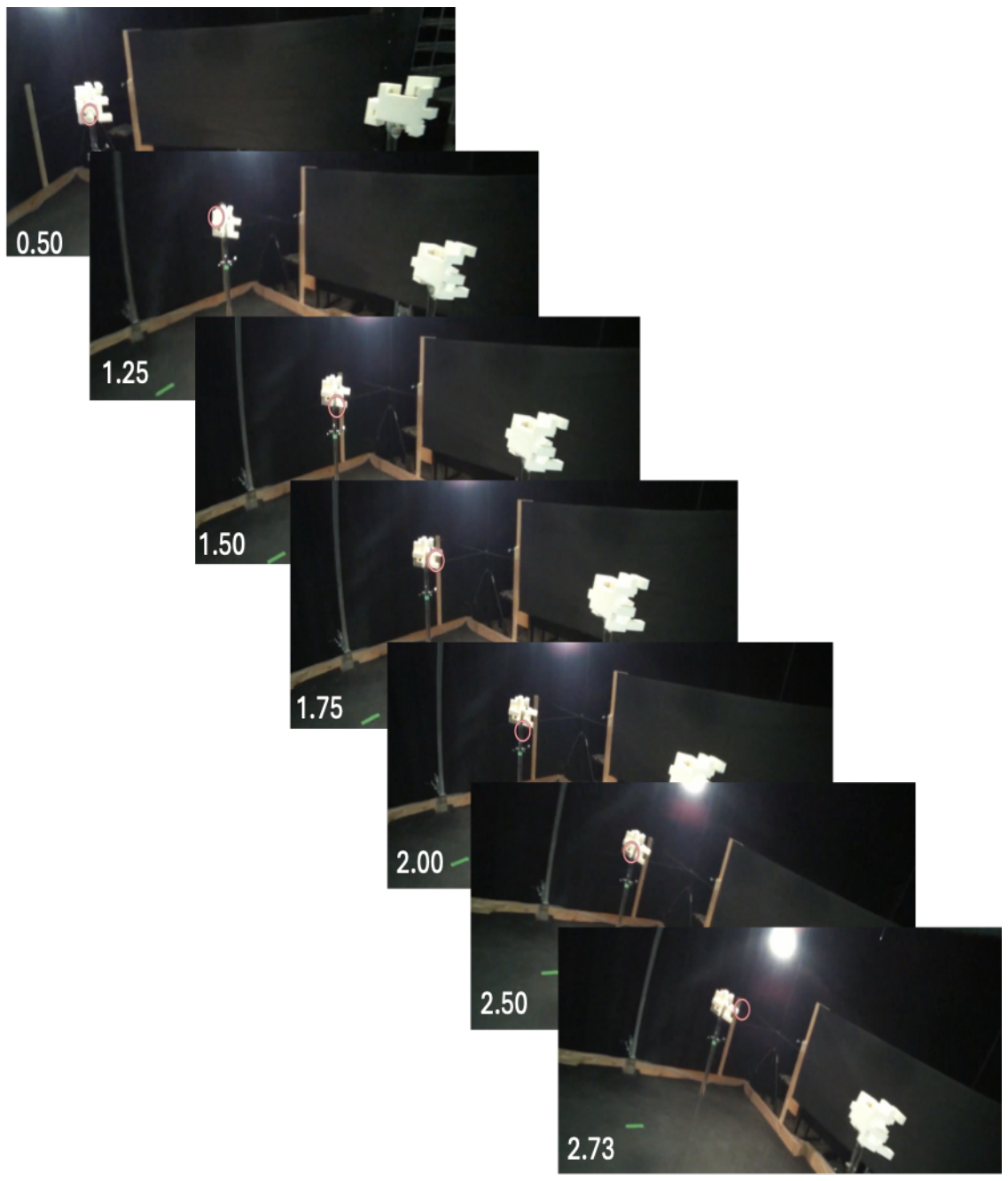

| | |
|---|---|
| **ID** | GGB-6 |
| **Behavior** | Visibility Affordance<br>View Bias - Individual trial<br>(Fig. 5D shows cumulative tendency) |
| **Explanation** | Subject viewpoints seem clustered around un-occluded cage openings (recall Fig. 1B), that is, *visibility affordances* (described earlier). The bias is evident by continuous fixation sequences looking at the same table group. The visualization highlights this by showing table and frusta in matching colours. |
| **Instances Found** | • in VS, 90% of look-at fixation sequences are spent looking at the same table group |
| **Visualization** | VS-S63-T10 |

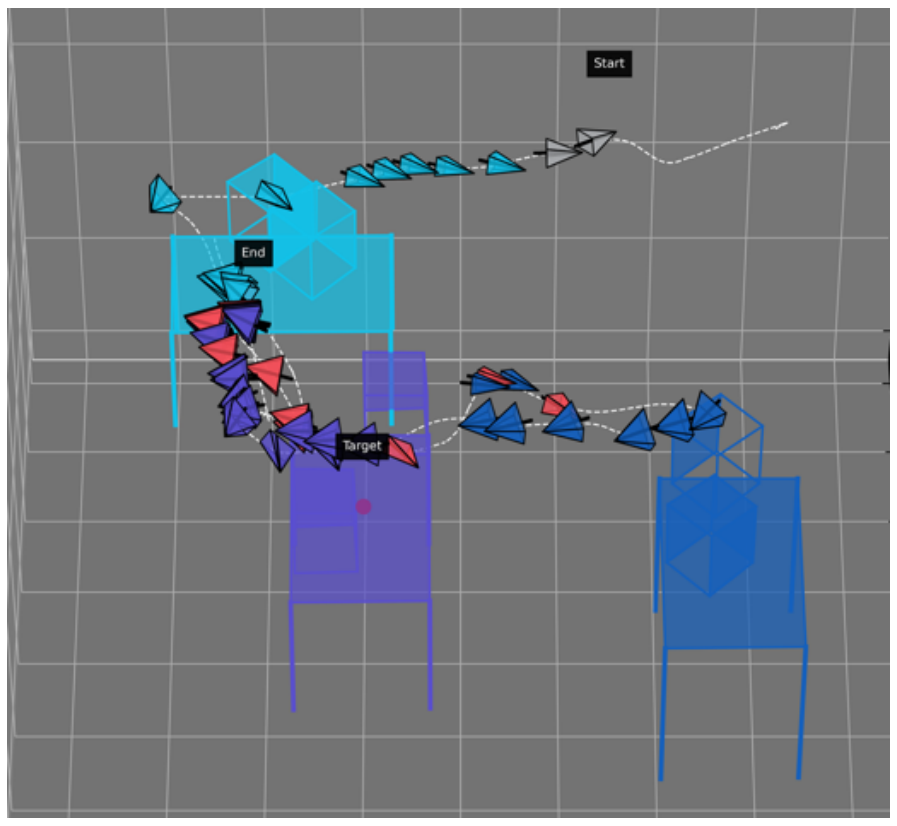

| | |
|---|---|
| **ID** | GGB-7 |
| **Behavior** | Covert Peripheral Monitoring |
| **Explanation** | Participants frequently fixate empty workspace surface rather than discrete blocks, the target model, or their hands, a pattern exhibited by every subject across all conditions. In this example, fixations 6 and 7 land on the open tabletop directly between the rotating target model and the assembly area while the right hand places a block. Rather than shifting foveal gaze back and forth between two task-relevant zones, anchoring gaze on an intermediate surface point likely enables covert peripheral monitoring of both the moving workspace and ongoing hand placement simultaneously, reducing saccadic overhead during dynamic motor execution. This might only be possible due to the simplicity of the blocks - only color is needed to distinguish. |
| **Instances Found** | • in BC, across 150,579 total (labeled) fixations, 42,480 were classified as "Other Tabletop" fixations (median 28.21%, range 18.89%–36.24%), and every participant exhibited this pattern. These seem independent of turntable speed (mean % at 0 RPM - 23.6; 5 RPM 24.04; 10 RPM 27.31; 15 RPM 25.05). |
| **Visualization** (1st person view) | VS-S63-T10 Turntable Speed: 10 RPM clockwise; Note fixations 6 and 7 |

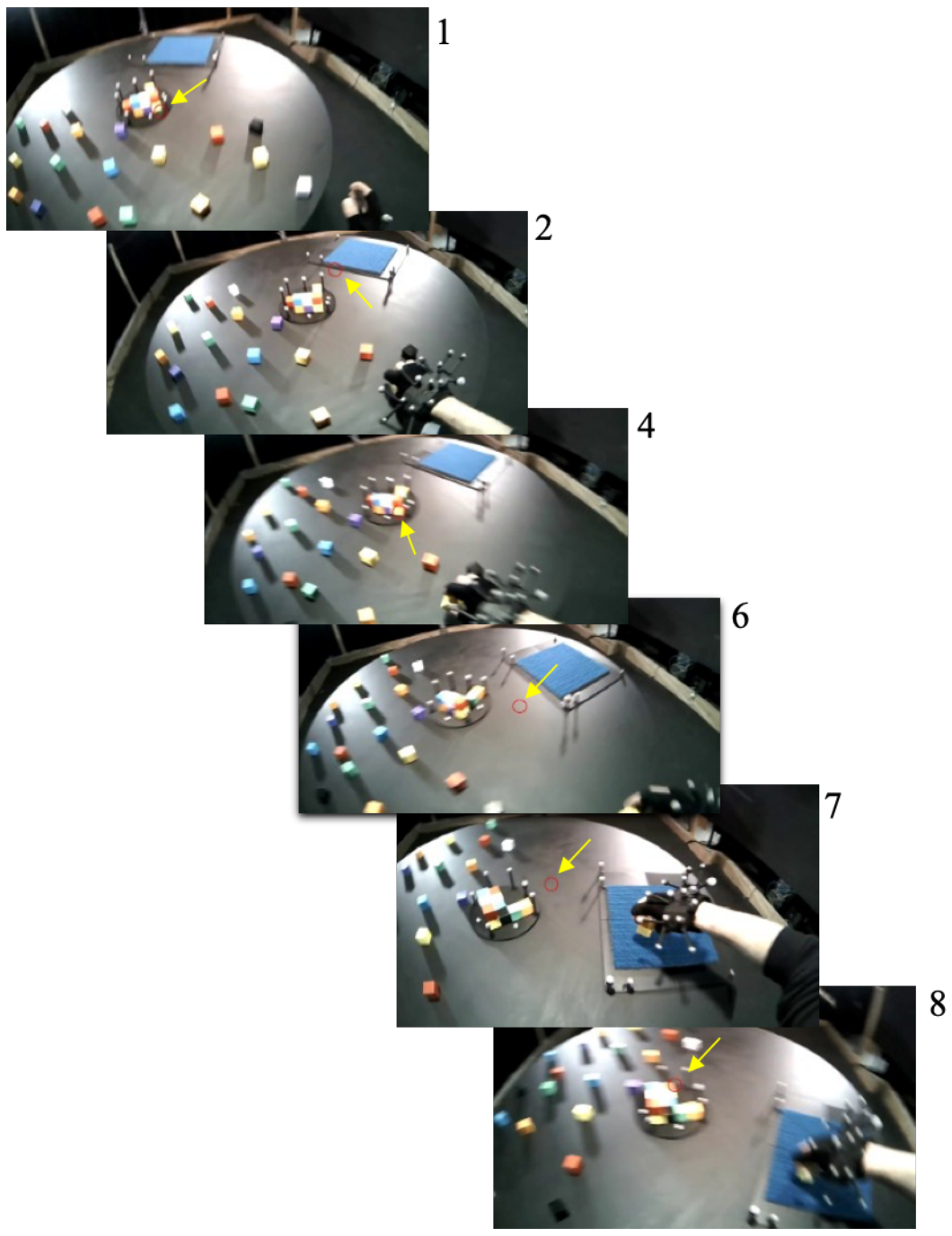

| | |
|---|---|
| **ID** | GGB-8 |
| **Behavior** | Alternating Fixation (Comparative Verification) |
| **Explanation** | Subjects repeatedly alternate gaze directly between the central target model and the assembly area, mirroring the Alternating Fixation strategy in the Same-Different task (Figure 7C). Most alternations (87.5%) begin on the target model before shifting to the assembly area, consistent with feature-by-feature comparison and placement verification. Alternating Fixations account for about nearly a quarter of all labeled fixations (23.38%). |
| **Instances Found** | • in BC, across 150,579 total (labeled) fixations3,537 sequences (23.38% of fixations); 87.5% of trials, range 0–21/trial, median 4.0; all subjects. |
| **Visualization** (1st person view) | BC-S79-T1 Diff: Hard, Stationary, Not Spinning. Fixations 81–86: 1 → 6 → 1 → 6 → 1 → 6 |

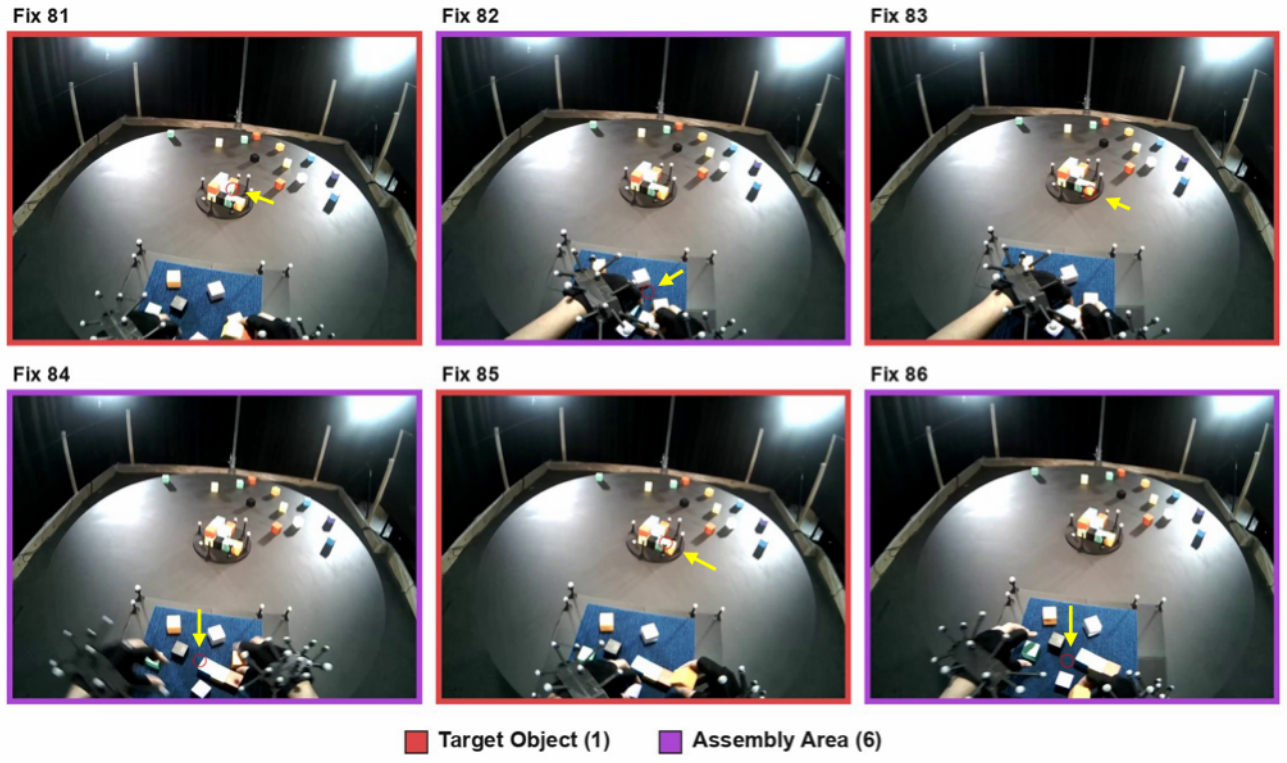

A detailed discussion of two of these behaviors follows.

## 4.2 Resolving View Degeneracy by Changing Viewpoint

This is a detailed description of the GAB-1 and GAB-2 examples of the previous section. While visually examining fixation pairs from the SD task, we noticed that there were many pairs of fixations that landed on approximately the same point on the same object but from different viewpoints. Two examples are shown in Figure 8. That object fixation point seemed, within fixation error, to always lie near the boundary of a planar surface and that the boundary was an occluding boundary, that is, adjacent to a different planar face of the object. What might be the underlying computation be that led to such a fixation change?

Recall Kender and Freudenstein (1987) who observed that degenerate views occupy a significant fraction of the viewing sphere surrounding an object. Degeneracy arises when 2 points, 2 lines or one point and a line, not necessarily from the same object, are projected into the image in accidental alignment because of viewpoint, inseparable to the eye and to machine detection methods. It is a failure of figure-ground segregation. To quantify that observation, Dickinson et al. (1999) developed a model of view degeneracy under perspective projection that is parameterized by the distance to the object to be recognized, the separation of features on the object, the minimum separation of the corresponding image features in order for them to be detectable as distinct features, and camera focal length. The model gives the probability of encountering a degenerate view as a function of the model parameters. The evaluation of the model at realistic parameterizations, including a sensitivity analysis, indicates that degenerate views can have very significant probabilities of occurring in a random view of a polyhedral object. For a typical recognition system parameterization, view degeneracies typically occur with probabilities of 20% and, depending on the parameterization, as high as 50%. To ameliorate the effects, one may change the camera’s extrinsic (viewpoint) or intrinsic parameters (focal length). More importantly, they proved that detection of view degeneracy cannot be accomplished from a single view.

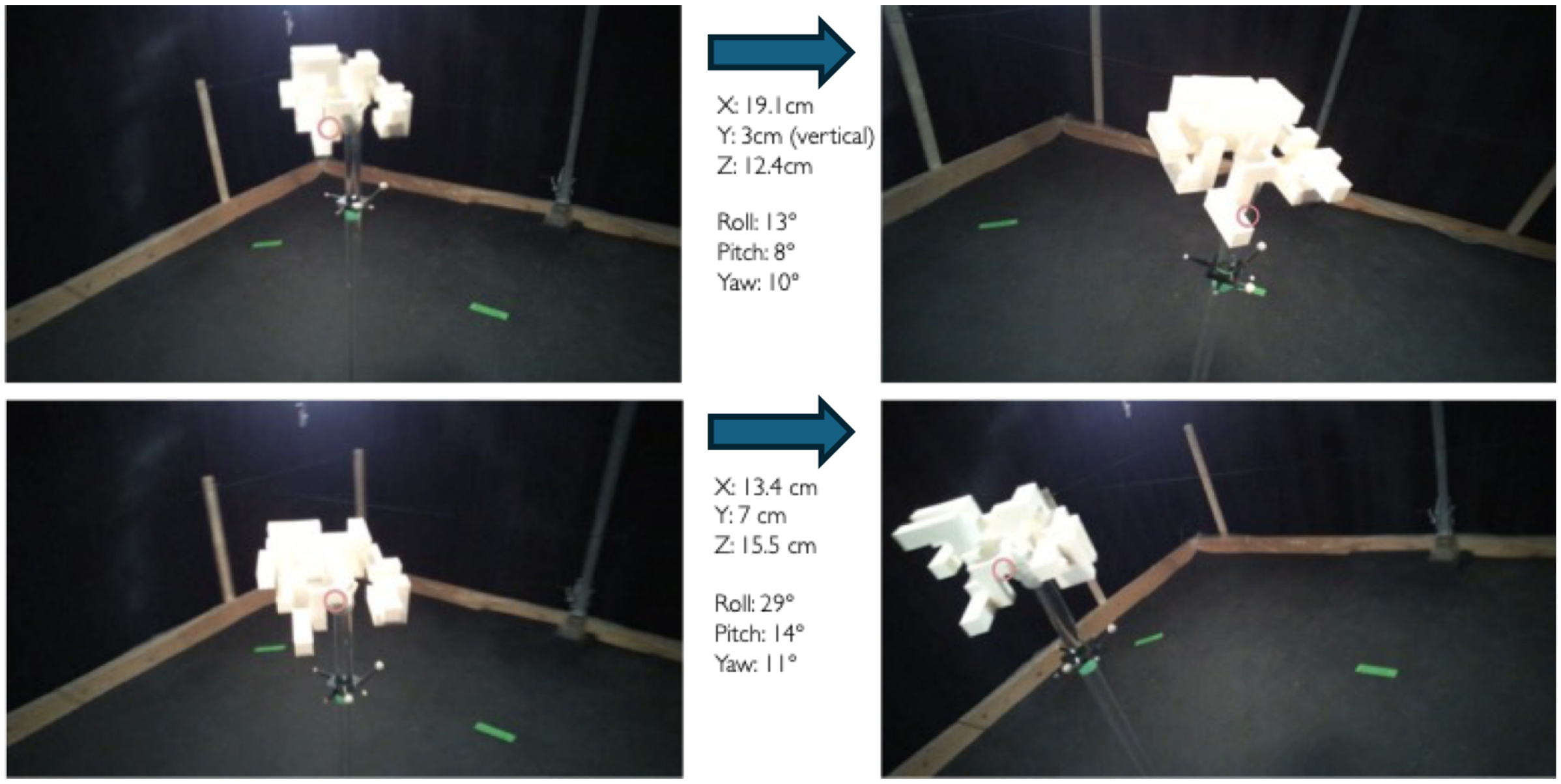

**Figure 8. Two Examples of Successive Same Location Fixations.** The top pair and the bottom pair of images show successive fixations from a 1st person view, while the panel between them gives the changes of pose recorded during the experiment between each pair in terms of head position and orientation. Changes of pose are recorded for the subject's head with 6 degrees of freedom. The fixation point is shown by the red circle. **Upper Panel:** Subject 28, Trial 4, timestamps 43.5s, 44.1s. **Lower Panel:** Subject 4, Trial 14, timestamps 16.1s, 16.9s.

If we consider view degeneracy as a rationale for fixation pairs, this means that a suspicion of degeneracy is needed to drive the second view. If evidence of figure-ground segregation failure is found in one view, then it might suffice as this suspicion for the second. Mehrani & Tsotsos (2021) give an algorithm for computing border ownership, that is, they solve figure-ground segregation so that each point on a border is assigned an image region to which it belongs. Importantly, this model outperforms previous models tested on primate neural data. Poor border ownership signals can be seen by low or zero values at border points. The detection of these weaknesses could be considered a suspicion of view degeneracy and could trigger change of viewing angle and/or viewing distance to resolve degenerate views as Dickinson et al. (1994) suggest.

An example is shown in Figure 9 using the same object (in a different setting) and approximately same poses seen in the top pair of images of Figure 8. For this example, we varied the distance as well to examine how the quality of border ownership results might change. The columns of the figure show the problem of degenerate alignment is solved for each distance, while the rows show the problem of degenerate resolution is solved.

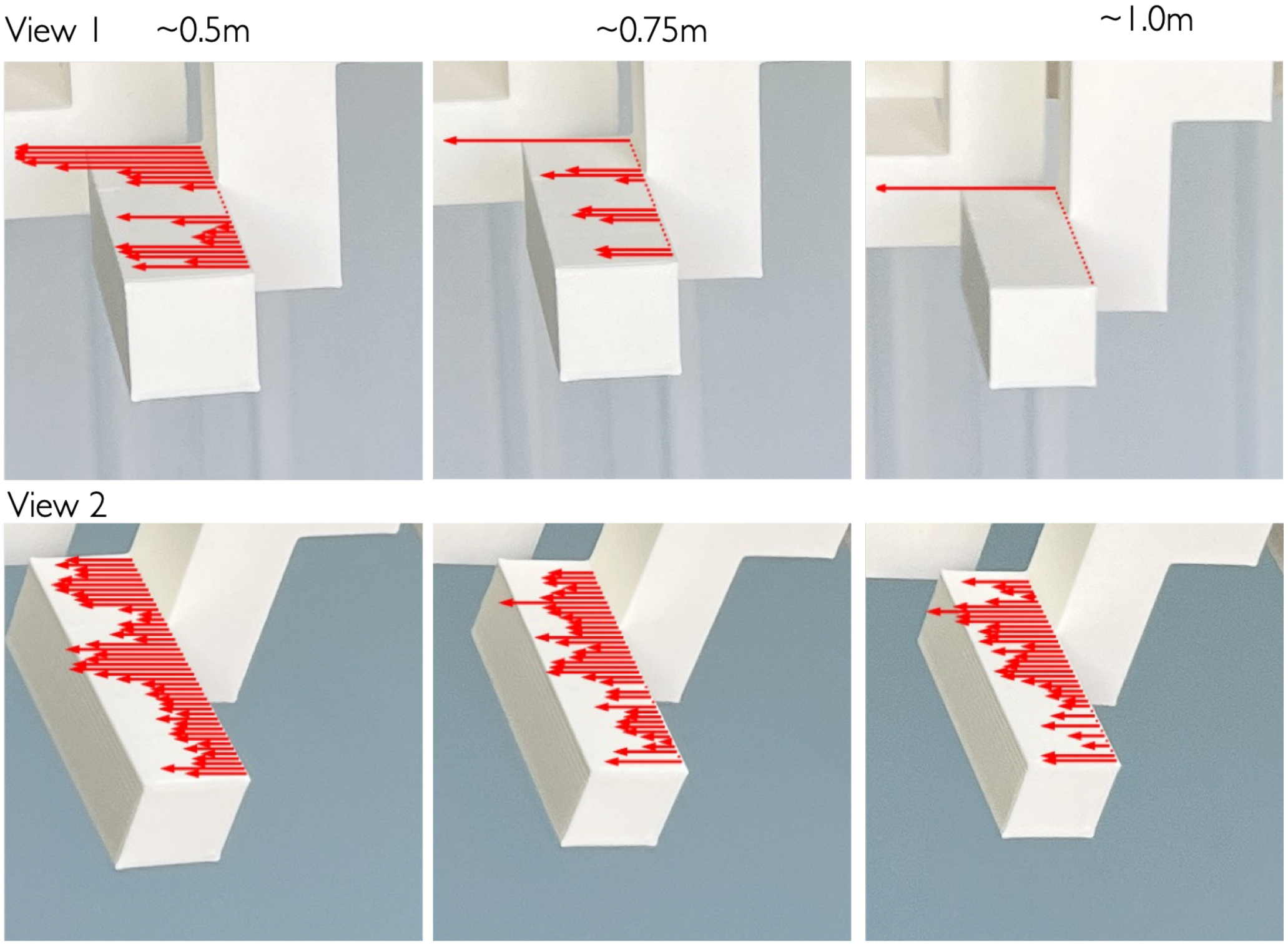

**Figure 9. Border Ownership with Different Viewpoints**. The border ownership output using the poses of the object in the top pair of images of Figure 8. View 1 corresponds to the first fixation while View 2, the second. 3 different viewing distances to object were tested, marked at the top. The image backgrounds differ from Figure 8 due to the images taken in a different room, but this is immaterial. The border ownership result is shown as a red arrow whose base is on an object contour. Both contour and border result are computed by the algorithm. The length of the red arrow gives the strength of ownership and the direction points to the interior of the object surface belonging to the contour point. Viewing distances are given for the three columns of images at the top. It is clear how the second view provides far stronger border ownership signals. Note how in both top and bottom sequences, distance makes a significant difference; closer gives better results.

When we searched for pairs of successive fixations with the same fixation point on the same object but differing head poses, we found 311 sets of two successive fixations out of the full set of 14,747 fixations shown in Figure 3. To be considered for a degeneracy resolution action, they also need to have that fixation point lay on a line or point of possible degeneracy in the first image of the pair. Among those sets satisfying these conditions, we found that the second fixation exhibited changes of viewpoint in 115 instances, 11 changes of distance in 11, and both viewpoint and distance change in 18 cases, all the while with fixation maintained on the same point.

What could be the mechanism for setting new viewpoint? For the resolving alignment degeneracy case, the data samples all show a new viewpoint with same fixation point but from a less oblique viewing angle. In other words, if the current viewing direction is a vector and the surface normal at the point of fixation is a second vector, then the new viewing direction is selected to reduce the angular difference between them. The surface normal at fixation could be computed as one of the visual feature maps (this would be Marr's 2.5D sketch, Marr 1982). A border ownership representation is another feature map (computed via Mehrani & Tsotsos 2021 as shown earlier; we have shown its importance in a shape perception hierarchy previously, Mehrani & Tsotsos 2023 and it is a nice example of a multi-use representation). This gaze shift can be implemented in a purely-data-driven manner and can be accomplished early in the visual system (distance and surface orientation are mid-level features), needs no top-down control or volitional component, and thus can exhibit the immediate and unconscious characteristic observed because subjects certainly did not report any deliberation during such movements. It need not be an optimal gaze shift; it simply needs to break the view degeneracy so that the local geometric structure can be obtained. For the Resolving Resolution Degeneracy case, the observer needs to detect the weakness, seen in the border ownership representation areas inside an object's occluding contour, and then maintain the current viewing vector while decreasing the distance between the observer and object (using a representation of image depth) until the internal detail becomes sufficiently clear.

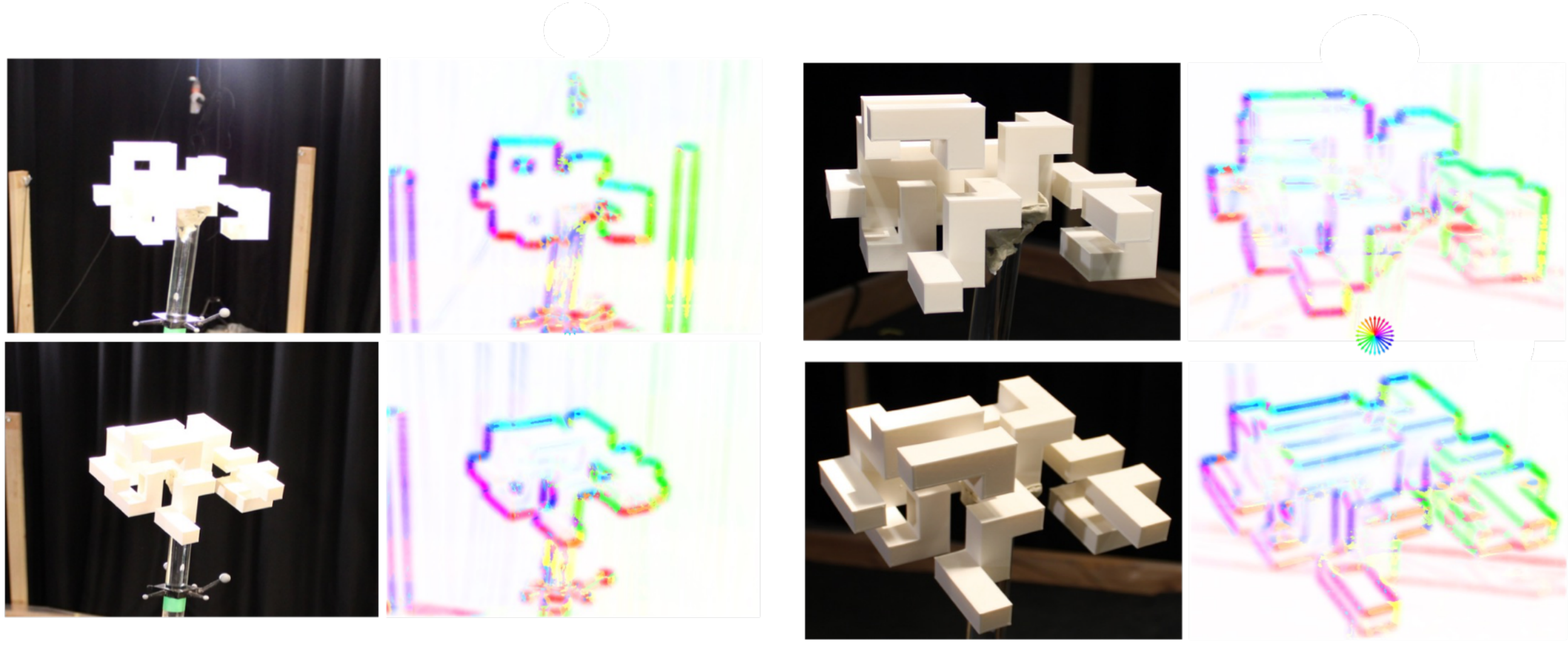

**Figure 10. Whole Object Border Ownership with Different Viewing Distance.** 2 views of same object imaged from 50 cm and 100cm and no change to lighting, camera parameters, etc. At the further distance the object occluding contour has good border ownership responses but not the interior. In order to extract interior details, a closer view is needed.

To summarize, a poor border ownership signal can trigger change of viewing angle and/or viewing distance to resolve degenerate views, and the corrective view uses the current viewing geometry and the surface normal at the point of fixation to set the new viewing geometry for the same fixation point.

## 4.3 Integration of Gaze Behaviors

The previous sections have presented many different examples of gaze sequences from our experimental subjects and proposed possible functions for them. It must be stressed that this is just the beginning of the process, and we expect many more behaviors will be uncovered. The next step is to consider how a single visuomotor system might be responsible for all of them including the ones that may not have yet been discovered. In other words, we require a single visuomotor system that generalizes sufficiently to cover human visuomotor processes. This is a tall order and of course all we do here is make a few small steps in that direction. This work is part of our umbrella STAR cognitive architecture, whose detail can be found (Kotseruba & Tsotsos 2025).

There have been many control and data flow schemes for visuomotor control and processes over the years from the biological, computational and robotics communities. Interestingly, some of most seminal and early efforts seem most relevant to the current discussion, specifically Fischer & Boch's (1991) description of the many interacting cortico-cortical and cortico-subcortical loops in monkey and human for preparation, generation and control of eye movements, the attention-driven robot head control system of Clark & Ferrier (1988), and Brooks' Subsumption architecture, with hierarchical layers of asynchronous modules that can be subsumed by higher levels via suppression (Brooks 1986). Eklundh et al. (1996) showed how important the integration of multiple visual cues was for the development of an active observer. The comprehensive volume by Ballard (2015) discusses how to approach the unification across disciplines and functionalities. These elements form a foundation for our proposal.

Figure 11 illustrates our proposal for a functional network that might serve to embody the many gaze behaviors we have observed. It features many interacting loops among elements that can be considered similar to cortical and sub-cortical visual and oculomotor brain areas, including both data-driven (exogenous) and top-down (endogenous) attentional modulations. Figure 12.3 of (Fischer & Boch 1991) highlights the cortico-subcortical loops implicated in eye movement control as elements within a complex array of brain interconnections. They describe three main pathways that might be involved in saccadic or pursuit eye movements. The tightest loop involves input from the eye, processing in striate cortex, then superior colliculus, then brain stem and back to the eye. The middle loop involves a path from striate cortex, to prestriate cortex, MT, MST, frontal eye field then superior colliculus. The longest path branches out from prestriate cortex to parietal cortex, then frontal eye fields, and on to the brain stem and eye. Several other connections are implicated in their diagrams as well. The tightest loop is hypothesized to be responsible for express saccades, fast eye movements with latencies of only about 80 to 120 milliseconds after a visual target appears, compared to regular saccades with latencies of 150–200+ ms. These exist in both monkey (Fischer & Boch 1983 - 70-100ms) and in humans (Fischer & Ramsperger 1984 - 80-120ms). They note the critical role of striate cortex for all the circuit loops and also suggest a fourth loop that includes inferotemporal cortex and prefrontal cortex. Overall, the key points are that there are many processing pathways each with differing processing abstractions of the visual data, all seeming to interact at least by involving shared data and computed representations, and each suggesting differing latencies for eye or head movement production.

Recall our Figures 4B, D, and F, where fixation latency distributions were shown for our three experiments. In VS for example, out of a total 49,963 non-environment fixations, there were 21,100 with latency < 80ms, 4,980 with latency 80-120ms, and 23,883 with latency > 120ms. Of the15,410 environment fixations, 6,552 had latency < 80ms, 1,544 had latency in the 80-120ms range, and 7,314 had latency > 120ms. In other words, we require a model with a perspective similar to that of Fischer & Boch, that is explicit about processing loops and latencies, to account for our observed distributions.

Corneil & Munoz (2014; Figure 1) show an updated version of the Fischer & Bock eye movement network that paints a similar picture but adds in head and body movement. The intermediate layer of the superior colliculus remains a critical node and the multiple loop structure remains. Express head movements are also described as part of overall eye movements (Corneil et al. 2004). These and other works show a tight coordination between eye and head movements while planning a saccade.

Our experiments recorded eye, head and hand movements and it would be interesting to pursue their relationships with these neural circuits. Much of our past work has considered eye movements and active observers from the computational and robotic perspectives. The first active object recognition system using a robotic eye on a mobile platform was described in Wilkes & Tsotsos (1992). Eye movement during visual search was implemented on a robot head in Tsotsos et al. (1995) as part of the Selective Tuning model of visual attention. Active visual search with a mobile robot head was presented in Ye & Tsotsos (1999), Shubina & Tsotsos (2010) and 5& Tsotsos (2017). The AIM Saliency model has been widely used to model human fixations (Bruce & Tsotsos 2005). An eye movement model to explain some of Yarbus' scanpaths was shown in Tsotsos et al. (2016) and that model was also implemented for real image human data, outperforming all other models on 5-fixation sequence predictions (Wloka et al. 2018). Figure 11 is a natural extension to this body of research while retaining the core of these successful implementations.

The circuit in Figure 11 is not intended as a direct anatomical model or to model cortical or sub-cortical brain areas, although some similarity might be apparent. Rather, the intent is to agree with the conclusion that multiple circuit loops of varying latency are needed, that computations from sensory input may have varying levels of abstraction and that all play interacting roles in a variety of computations, and to extend our previous models. Further, we need to include eye, head and hand movements since these are what our data represents. Although the role of the perceptual system certainly is to classify, recognize, and describe the sensory scene, the system does not have a single output. Each intermediate computational layer may have its own output for other computations (exactly as Fischer & Boch and Corneil & Munoz show) thus making the perceptual system a much more interesting and challenging process to understand.

Sensory input, from the eyes as well as proprioceptive and vestibular systems, feeds a hierarchical progression of feature abstractions, as has been described many times in the literature. In Figure 11 we show 4 levels (the number shown here is only representative), early, intermediate, late and apex on the right side of the figure. The unique element is that each of those layers, can provide direct input to other parts of the system, i.e., there is no single output of the sensory system (the importance of such multi-purpose intermediate representations in active vision was argued in Tsotsos 1992). Although overall behavior is directed top-down by an executive and features attentional modulation of the processes, that direction is subject to competitive influences from all the other processing layers.

The sensory integration box on the left side of the network figure (the extension of the conspicuity map of Tsotsos et al. 2016) represents an integration of inputs from each level of the right-hand side sensory processing hierarchy in retinotopic form. The early to apex processing layers represent all features extracted from sensory processing. For vision these range from edges, binocular disparity, curvature, surfaces, 2.5D sketch, colors, textures, up to object classes and identities (and time-varying counterparts as well; the world is dynamic). Each retinotopic location of the sensory integration map encodes the strength of response of each of the features.

The common cocktail party analogy for attention is relevant here. Think of each intermediate retinotopic representation of the visual processing hierarchy as a subgroup of the party. Within each subgroup, there would be a 'loudest' response, and all subgroups compete for the loudest of the loudest winner. Each seeks to be selected as the next action, whether that be eye, head or hand/body movement. 'Loudness' depends on the semantics of what is being represented. In some cases, it may be strongest response to a stimulus. In other cases, it might be detection of no response, or low response. Our degeneracy examples GAB-1 and GAB-2 are examples of the latter two and GGB-2 shows how a strongly responding region is examined from multiple sides, selected one after the other. Each behavior requires at least one representation that can voice its request with a semantics that can determine a loudness of request for its execution.

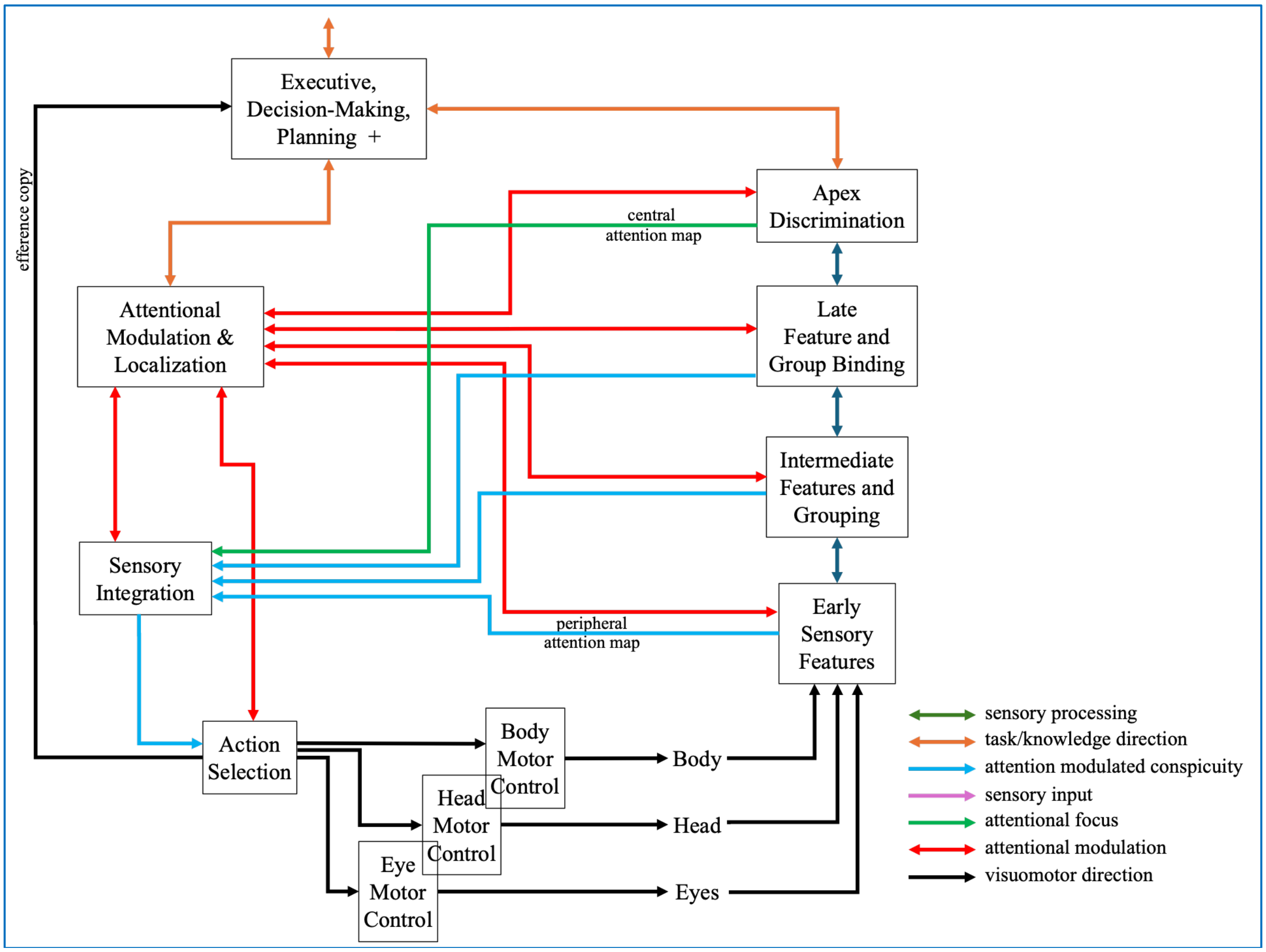

**Figure 11. Functional Description of a Hypothetical Gaze Behavior Network.** Processing nodes are shown with data flow connections (color-coded as in the legend). The goal is to capture and unify the elements of past works but not at an anatomical level, providing an abstract model relevant to both biological and computational systems. This elaborates of a portion of our STAR Cognitive Architecture (Kotseruba & Tsotsos 2025). Notable aspects include: 1) It is easy to see many loops of varying lengths that may correspond to differing gaze latencies. 2) The Attentional Modulation and Localization node corresponds to the attentional functions of the Selective Tuning model (Tsotsos 2011). 3) Comparing to the fixation model of Tsotsos et al. (2016; Figure 10), the Sensory Integration and Action Selection nodes correspond to the Conspicuity Map and the Priority Map. In that paper, representations of saliency are separated into peripheral and central maps, the former included in the Early Sensory Features node in this figure and the latter in the Apex Discrimination node. Action selection, perhaps corresponding to the brain stem in the Fischer & Boch figure, provides motor control for eye, head and body (including hands). Their control elements are constrained of course due to their physical interdependence; we show them as overlapping boxes. We add an efference copy connection to the executive as Corneil & Munoz describe (from inferior superior colliculus, which in our 2016 model is the priority map). In other words, once the next action is selected, that choice is communicated to higher processing levels so its correct completion might be confirmed by observation if needed. These higher levels, the Executive, Decision-Making, Planning+ box is left unspecified here, but would contain those components of our STAR architecture.

The 'volume' of each is modulated by the attentional system that uses the Executive's directives of 'what should I see' and 'what have I seen', as described in Tsotsos et al. (2016) to determine how each element of the representation needs to be tuned to suit the purpose of the moment. These loudest voices, in common retinotopic layout, are passed to the sensory integration box asynchronously and in parallel where they compete with one another. There may be more than one competition at this point. The reason is that some representations may be more relevant for eye movement, others for head and still more for hands. Each physical behavior that is limited by its number - an eye 's optical axis can point to only location at a time - needs such a competition to help decide which behavior comes next. The Action Selection box is intended to capture this.

In both the sensory integration and the action selection components, feature strengths and weaknesses obtained from other parts of the network compete with one another, modulated by attentional biases (both data-driven saliency and task/knowledge-driven selectivity tuning), to determine which is the next set of actions. The length of path traversed by signals in this network before winning a competition determine the latency of the behavior. Acts can occur in parallel as evident in our experimental trials (e.g., Figure 6). The ability to dynamically and continuously choose action parameters for visuospatial behavior seems necessary.

Figure 11 also has more than a passing similarity with the well-known Subsumption Architecture of Brooks (1986). Subsumption was designed as an asynchronous reactive control architecture for robots that couples sensory inputs directly to actions through a hierarchy of functional layers where higher levels can override or modify lower levels. Higher-level layers subsume lower ones by suppressing inputs or inhibiting outputs when needed. Here, we use the reactive and asynchronous nature of subsumption. For example, a reactive eye/head movement in our network would correspond to a signal from the early feature processing node reaching the sensory integration node, where, even after attentional modulation, is deemed the 'loudest' and proceeds directly to view selection and motor control. However, rather than subsuming lower levels directly we introduce competition at each level that decides which of the potentially many possible actions will be carried out. Each layer receives input from multiple representations, each of which can be thought of as a voice in the cocktail party. Each representation has elements within it that are shouting to be noticed. Regarding attentional modulation, top-down or endogenous influences affect the choice of what to look at, primarily by inhibiting what should not be looked at, again, a similarity with subsumption processes. A competition among all these voices decides which is the most important and relevant at each moment since there is only one set of eyes. These representations may be from varying levels of abstraction in sensory processing as our examples in Section 4 show.

Finally, visual saliency certainly is one of those representations used much as in Clark & Ferrier (1988) as part of one of these loops. Saliency was not described in our experimental data above but has certainly been part of our past research in this context (Bruce & Tsotsos 2009, Tsotsos et al. 2016, Wloka et al. 2018, Tsotsos et al. 2019). As mentioned, the conspicuity map of our implemented model integrates saliency from peripheral and central regions of an input scene which then participates in the competitive choice of fixation, as in Clark & Ferrier.

In Section 3.3 we defined a *view* as the union of visual fixation and visual gaze (*visual fixation* is the point $(x_f, y_f, z_f)$ and *visual gaze* is the vector $\vec{E}$). The network of Figure 11 must include a pathway for the determination of each of the view variables in order to execute a new view. Although all these details remain topics of current study, it should be clear that the experimental data we have acquired can inform those studies (except for eye torsional movements which were not recorded). Indeed, we already have successful models for 2D fixation point $(x_f, y_f)$ in Wloka et al. (2018), and for optical axes, head pose and 3D saccades $(\phi_r, \psi_r, \phi_l, \psi_l, \phi_h, \psi_h, x_f, y_f, z_f)$ in Tabrizi et al. (2026).

Although we have described only a small number of possible sensory representations in Section 4, this model generalizes to the full breadth of sensory processes. Any voice can be invited to the cocktail party with the proviso that it is anchored to a location. The goal of the competition is to determine the next location in the scene to fixate or act upon and the viewpoint from which to view it. This means that all representations are expected to be retinotopic and localist (consistent with Arcaro et al. 2009, Amorosino et al. 2026). Although distributed representations of scenes achieve greater economy of representation, they do so at the cost of discarding location and would not match the kinds of interactions and competitions our model requires (see Tsotsos 2017 for discussion on this trade-off).

Finally, in the Introduction, we highlighted that vision processing is plastic, dynamically modulated, not modular, knowledge-guided, context-specific, attention-modulated and action-dependent existing in a dynamic three-dimensional physical world. This proposal for its control is intended to enable each of these basic characteristics. Naturally, there is much further study needed to demonstrate that intent, but hopefully it is clear that this lays an appropriate foundation for the kind of human visual processing and intelligence that comprises our best current understanding.

# 5 Discussion

We first address the elephant in the room: how do all these gaze behaviors described above actually come to together to solve any of our visuospatial tasks? Decomposing full trials of fixation sequences that can be as long as 800 (Table 1) into all their constituent elements is a combinatorially difficult challenge (one would need to check all possible ordered element subsets) but we have shown initial steps towards this goal. What we found is that there are many fixations required to support a solution that adjust gaze or work towards achieving a viewpoint. This points to the possibility that simple overall strategies are deployed at the higher levels of solution planning and that these are subject to lower-level modifications as the plan is executed. In other words, the overall observed sequence of gaze includes instances of behaviors from multiple levels of planning and of perceptual abstraction. It may be that determining geometric congruence or searching every space for an object have straightforward solution strategies at an abstract logic level, but their implementation at more detailed levels show the complexities of their resource-constrained embodiment. Completing this is a long-term goal.

Further, even with all this data, we are unable to present a proof for any of the inferences made in Section 4. Perhaps this is not so much of a surprise due to the scale of the problem space. Further, there is no single correct solution to use as a target for a proof; a multitude of completely satisfactory solutions have been seen throughout or experiments. In Section 3.3 we provided an estimate for the number of possible viewpoints that a subject chooses among during our experiments. The amount of data collected is miniscule in comparison, and we have no way of knowing if our data sufficiently samples this space; it is many, many orders of magnitude too small (see also Goldman & Tsotsos 2022). Moreover, we have not presented an automatic or mechanistic method for the inferences we report; our analysis was accomplished qualitatively by human observation. It may be that further confirming experimental predictions may also be difficult as Yarbus observed, human fixation patterns do not repeat even if the entire scenario is identical. We too noticed that fixation patterns were not repeated either by a subject nor across subjects. Thus, performing a human experiment based on a model prediction and testing in a fully controlled setting may not yield a definitive result. It might be that the best we can do is provide a sufficient (but not necessary) explanation for the observations and present strong arguments that reject alternative explanations. The former was the goal of Section 4. As for the latter, what are the possible alternatives to purposeful gaze decisions? We examine ten alternate (italicized) possibilities.

1. *Fixation decisions are random.* This was rejected in Section 3.3 due to the combinatorics of choice, estimated above, and the mismatch with actual observation.

2. *Fixation decisions are governed by a single policy.* This is rejected because none of the thousands of trials in our experiments had any clear relationship to each other. This also agrees with the Yarbus observations.

3. *Fixation decisions cover the observational space in a fixed pattern* (such as left-to-right, top-to bottom, front-to-back). Although this might guarantee that everything is seen, this does not fit any of our observations. No pattern to the allocation of fixations was observed and the observational space was never fully covered.

4. *Fixation decisions are set to accumulate sensory information.* At first glance, this statement must certainly be true. The immediately previous strategy also may be described in this manner. However, here the question of why accumulation is needed is raised. Is it to simply cover the space as in #3? Is it to increase perceptual precision or reduce perceptual uncertainty? This alternative cannot be rejected, and we have described gaze behaviors that perform in this manner. However, it cannot be the only principle underlying gaze behavior as our examples also show.

5. *Fixation decisions are learned by experience in the task* (the target problem plus physical environment). There was no training in advance, the physical setup was unfamiliar to the subjects, performance accuracy did not improve across trials. However, there were improvements in other measures in all experiments as trials progressed as shown in Table 2. Subjects were able to develop a highly accurate solution strategy *de novo* drawing on abilities they clearly previously acquired. Further, those previously learned abilities also allowed them to improve their strategy. This means that through the course of the trials they acquired new abilities. The improvement was not so they became more accurate since that was never a problem. They became faster and with less energy devoted to physical movements with increasing experience. The role of learning cannot be eliminated; however, it seems secondary to the basic goal of completing the task. Training on the task is thus not a viable alternative explanation.

6. *Fixation decisions are based on a saliency map computed from the image*. Saliency is part of the computation to be sure (Bruce & Tsotsos 2009; Tsotsos et al 2016; Wloka et al. 2018). However, saliency maps on their own and as classically formulated do not account for gaze change. Consider our VS example. A first look by a subject onto the entire setup is well within the subject's field of view (binocular field 114°) but a saliency computation on that image does not suffice to explain the resulting fixation sequences. Recall that from any single viewpoint, there are always some objects not visible in this experiment. It is difficult to see how methods which are almost exclusively based on single images could direct 3D viewpoint change. In addition, Land & Hayhoe (2001), Tatler et al. (2011) and Rothkopf et al. (2007) conclude that salience-based methods do not fit their observations and conclusions.

7. *Fixation decisions are directed by next token prediction* or attentional choices made by visual transformer-based strategies. First, transformers do not function as attentional processes, notwithstanding the paper title and their now widespread use. Standard self-attention computes pairwise token similarity rather than biological, task-modulated active selection across 3D viewpoints. Mehrani & Tsotsos (2023) show that visual transformers perform similarity grouping and this is not the same as attentional modulation. Transformers compute a classic Gestalt grouping principle, specifically, the principle of similarity. The principle states that human observers have a tendency to group together stimuli that appear similar (Köhler 1947). Such a conflation between attention and grouping principles was also apparent from many of the Gestaltists themselves in the early 1900's (see Wagemanns et al. 2012) but has since been universally rejected. If this were to suffice for our set of visuospatial problems, then we should observe many common sequences of fixations from our subjects. In other words, they would use the same sequence of fixations for each problem instance. This was not observed in our SD task. However, in the VS task, there is indeed some of this, but it occurs due to the fixed layout of the search regions. It does not occur regarding the search object fixations. Then there is the matter of transitions. Our observations indicate that fixation sequences exhibit patterns only for short lengths; there then is a transition to a different pattern. The grouping principle of similarity cannot account for this, not in the original Gestaltist's concept nor in transformer methodology.

8. *Fixation decisions are explained by memory encoding not processing demand* (Sulewski et al. 2026). These authors show how an artificial neural network can be trained to match and predict human fixation paths and show data from 5 subjects performing a free viewing task on 4080 images while in an MEG scanner. They conclude that the brain optimizes sampling duration based on information value, not computational complexity (they mean difficulty, not the theoretic complexity), although they point out that theirs is an incomplete explanation. The lack of task and thus lack of purposeful attentional scrutiny and lack of full active viewpoint change (eye movements only) make their conclusions less comparable to ours, but their fixation duration plot looks very much like that of our block copying figure 4E. There is no doubt from our own data that fixation duration does depend on what is being computed (the information value) as well as the difficulty of the task (which is much more clear in our data in our previous papers). However, this is not the same as concluding which computations are being performed with which fixation changes. Inferences at this level of detail seem beyond their proposal.

9. *Gaze shifts are driven by a just-in-time strategy*. This explanation appears in Land et al. (1999) and Hayhoe & Ballard (2005). Their analysis of the spatial and temporal details of fixations suggested that the underlying decision process that moves the eyes leaves key decisions until just before they are required. This 'just-in-time' strategy of gaze shift led the team to the conclusion that gaze is not used to build a comprehensive memory of the world, but rather to acquire specific information at the exact moment it is required for a motor act. This was suggested to minimize the load on Visual Working Memory (VWM) by treating the physical world as an external memory store. Consequently, it was proposed that observers retain little detailed information about a scene once their gaze has shifted. It is difficult to see how the examples of Sections 3 and 4 can be explained by such a strategy (e.g., GLB-1, GLB-4, GGB-1, GGB-2, GGB-3). Further, the only way one might become more efficient with experience, that is, fewer fixations and head movements in faster time as we reported, is if one remembers the impact of past actions and can analyze them to determine which were fruitful and which were not. Memory is clearly needed for this. It might be that subjects do not build a comprehensive memory of the world, to use their terms, in a Marr scene reconstruction sense for everything. However, they do remember enough to enable optimization to occur. A 'just-in-time' strategy seems incompatible at least to some degree.

10. *Fixation is determined by a Bayesian Ideal Observer strategy*. Najemnik and Geisler (2005) propose an ideal Bayesian searcher (IBS), a model that chooses the next fixation based on maximizing information gain, while being able to perfectly integrate information across fixations. The model fixations from this method do not correlate well with our observations in the VS task; they were directly compared in Wu (2025). The model does not deal well with the varying spatial context that each fixation samples. That is, their model fails to account for the fact that the scene observed has different extent and different geometric projection to the eyes with every eye movement partly because they consider only static 2D image perception. That varying context means that the scene element distributions change fixation to fixation rendering any Bayesian aspect or optimal sampling method unviable.

Naturally, the possibility of other explanations exists; however, consideration of these ten alternates seems to cover a great deal of the potential alternate explanation space.

# Conclusions

The primary goal of this paper is to propose a decoding of human gaze sequences that may begin to explain the complexity of Yarbus' observations described in the Introduction. We conducted three very different human experiments in physical 3D environments where subjects were free to move as they wished, as active visuospatial problem-solvers, illustrated in Figure 1. We recorded eye, head and hand movements and these are summarized in Table 1 with details and datasets available in the published papers. Simple observation of the 1st and 3rd person videos of these trials, in addition to subjects' own descriptions of their behavior, makes it certainly appear as if subjects' successive eye fixations are in fact connected, consistent with what Yarbus and other authors have also believed. No subject reported that they just 'looked around' until they found their target; they all reported purpose to their behaviors in the post-trial and post-session questionnaires.

We have stressed that human vision is plastic, dynamically modulated, not modular, knowledge-guided, context-specific, attention-modulated and action-dependent existing in a dynamic three-dimensional physical world. Our data seems to conform with all of these where we had data (we did not record neural signals). Our three experimental tasks all led to different patterns of movements and fixation characteristics. Perhaps the most interesting of these vision system properties is the 'not modular' one. Our proposed model in Figure 11 shows that the different levels of sensory processing do not lead to a single 'output' but rather are interconnected with other sensory processes. Specifically, many of the example behaviors we showed in Section 4 rely on a variety of intermediate visual representations. Moreover, as argued since Tsotsos (1990), the accessibility of particular elements of feature maps in these intermediate layers is a prerequisite to the ability to attentionally modulate their role. That is, the representations at each processing level must be localist and not connectionist or distributed (shown nicely in the attentional priming model of Chow & Tsotsos 2026). This is in stark contrast to how modern computational vision systems have evolved and perhaps may explain why it is so challenging to incorporate fully top-down influences within them. The attentional modulation component of our model is intended to be filled by the Selective Tuning model of visual attention (Tsotsos 2011) that includes these important abilities. Overall, the control proposal of Figure11 seems to account for each of these vision system characteristics while being consistent (at least abstractly) with biological proposals such as those by Corneil & Munoz or Fischer & Bock mentioned earlier.

Interestingly, modern vision-language models (VLM) potentially destroy the patterns our data show during training by using data augmentation methods. For example, Xu et al. (2026) use crop, resize, rotate, flip, denoise (filtering), and edge (edge detection) to augment training. Their use of these not only ignores gaze viewpoint but changes the original geometry tying observer viewpoint, scene surface normals, and illumination sources (primary and ambient) - which together determine image appearance - as if it were immaterial. In fact, it is not uncommon for viewpoint and illumination sources to be ignored altogether during training, even though these cause substantial difficulties downstream (Abosinnee et al. 2025; Kosteruba & Tsotsos 2025). Consider image rotation changes. In an attempt to present object data with a greater variety of image plane pose variation for training, image rotation around the line connecting image center and the observer's eye changes the relationship between observer, object surfaces, their 3D surface normal vectors, and the illumination sources, changing the physics of reflectance from the unrotated image, which was not the intent of the augmentation. The causal chain that a gaze pattern might represent is thus broken and perhaps worse, makes the augmented data inconsistent with the original data with respect to viewpoint and illumination.

It may be possible to test some of our explanations. For example, if view degeneracy can be resolved with a viewpoint change directed by surface normal orientation at fixation as described earlier, then an experiment could be devised to test a range of degeneracies and surface normals and record the next view.

If the hypothesis is valid, there would be a strong correlation between the surface normal, the current viewing vector and the subsequent viewing vector. There is of course a limit as to how close this minimization can be made. Movement would be constrained by the spatial geometry and by what viewpoint is actually physically accessible. But it likely would be enough to simply change the relationship between those two vectors enough in order to break the degeneracy. Perhaps that minimization leads to several satisfactory new gaze points and the one least expensive to achieve is chosen. A great deal of possible experimentation is open, and similar experiments may be developed for the other gaze behaviors.

Can an artificial agent solve the visuospatial problems we have examined? Of course, they already do. They do so by imitation, by rigorous mathematical analysis, and by solid engineering skill. If one concludes that what we have presented is thus uninteresting, then one misses the point. Consider the series of papers beginning with Tsotsos 1987 and extending to Tsotsos 2017 and beyond. The interesting question they pose is how humans solve these visuospatial problems, with often provably exponential computational complexity, given the resource limitations we are all born with, that is, our biological brain, sensing and movements systems. There can be many solutions to these visuospatial problems, but we are interested in the one that is constrained by human resource characteristics. Changing those limitations with enormous amounts of memory and compute power, with methods to sense beyond the human visual spectrum or with more sensors or of non-visible-light modality, etc., has indeed led to very interesting and useful artificial tools but does not answer the key question: how do humans accomplish these tasks? These tools are unconstrained and are not subject to the same resource limitations and performance profiles exhibited by humans. In other words, they do not provide solutions to the puzzle of visual intelligence that has intrigued humans since ancient times. Our past work has addressed some of the impacts of the resource limits on human perception. Here, we have contributed to the understanding of human performance profiles for visuospatial tasks, following the path of seminal authors in several disciplines such as Yarbus, Barrow & Popplestone, Sheppard & Metzler, Treisman, Aloimonos, Ballard, Hayhoe, Liversedge & Findlay, Land, Spivey & Dale and many more.

In the end, we have presented a closed loop active perception network of the kind described by Bajscy (1988) and Bajscy et al. (2018). We have shown many behaviors (and have more) of the kind Aloimonos et al. (1988) first claimed to computationally benefit from active vision approaches. We presented a control network to integrate behaviors in the same spirit as the active observer model of Eklundh et al. (1996) or the cognitive architecture operating system of Ballard (2015). More importantly the behaviors demonstrate purposive vision (Aloimonos 1990). We have shown that efficiency improvements can be had in all three of our visuospatial tasks using an active approach as (due to effective use of strategic hypothesis pruning as described in Tsotsos, 1992). The gaze patterns and the behaviors our subjects exhibit are all instances of the rationale for active perception detailed in Tsotsos (1992).

It seems self-evident that the act of Seeing extracts information from the target of Looking. Are sequences of looking and seeing acts connected, and if so, how? Is anything being computed by a sequence of looking and seeing acts? The gaze behaviors we discovered present a possible route to an answer to this question.

## Acknowledgements

This research was supported by: the Air Force Office of Scientific Research, USA (award numbers FA9550-18-1-0054 and FA9550-22-1-0538); Google Canada Inc. (Project 200054326); the Canada Research Chairs Program (Grant Number 950-231659); and the Natural Sciences and Engineering Research Council of Canada (Grant Numbers RGPIN-2016-05352 and RGPIN-2022-04606).

# Appendix - Figure Enlargements

Figures highlighted in Section 4.2 are not repeated. Please their original appearance in the text for captions and explanations.

## Figure 1A

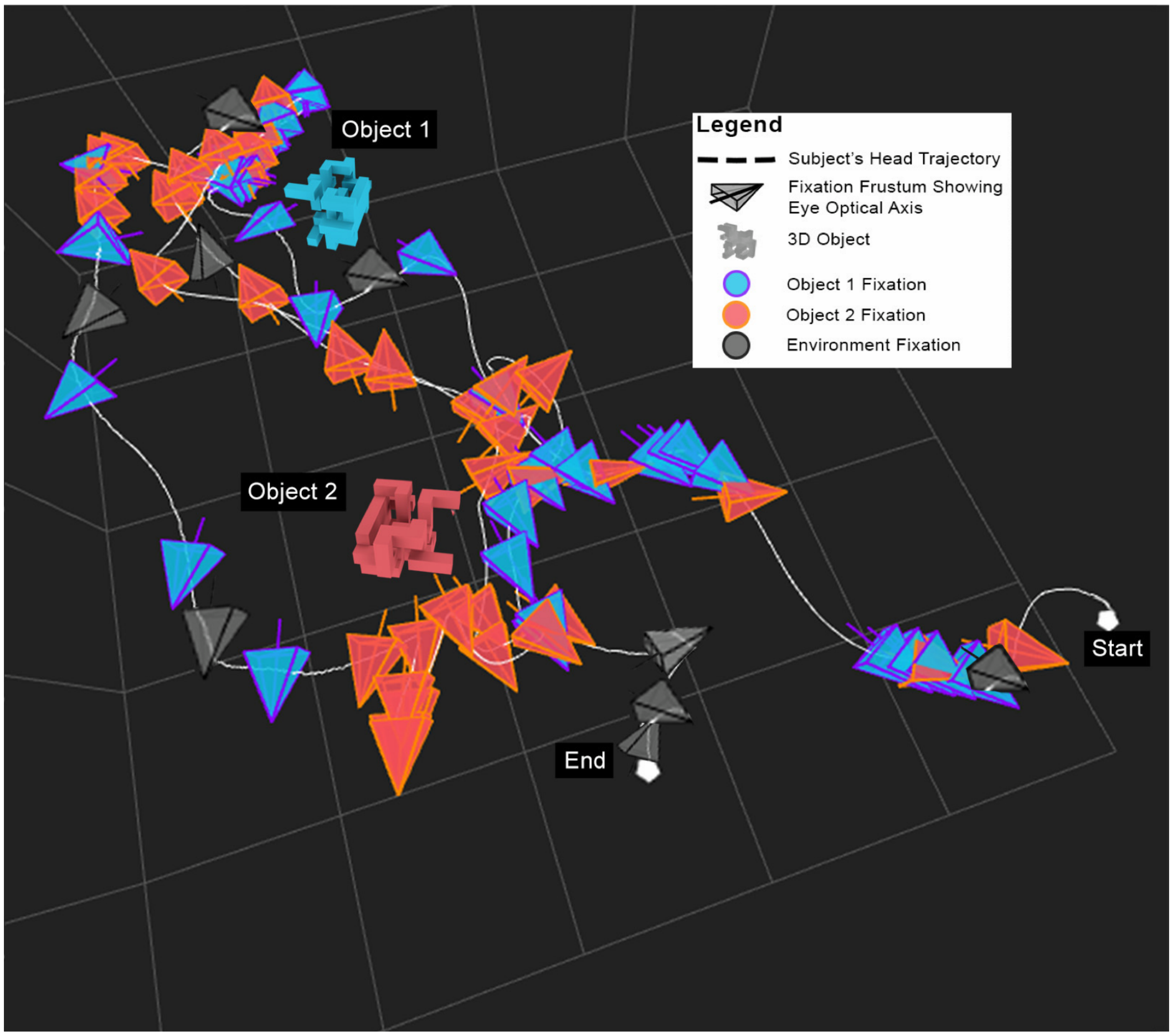

# Figure 1B

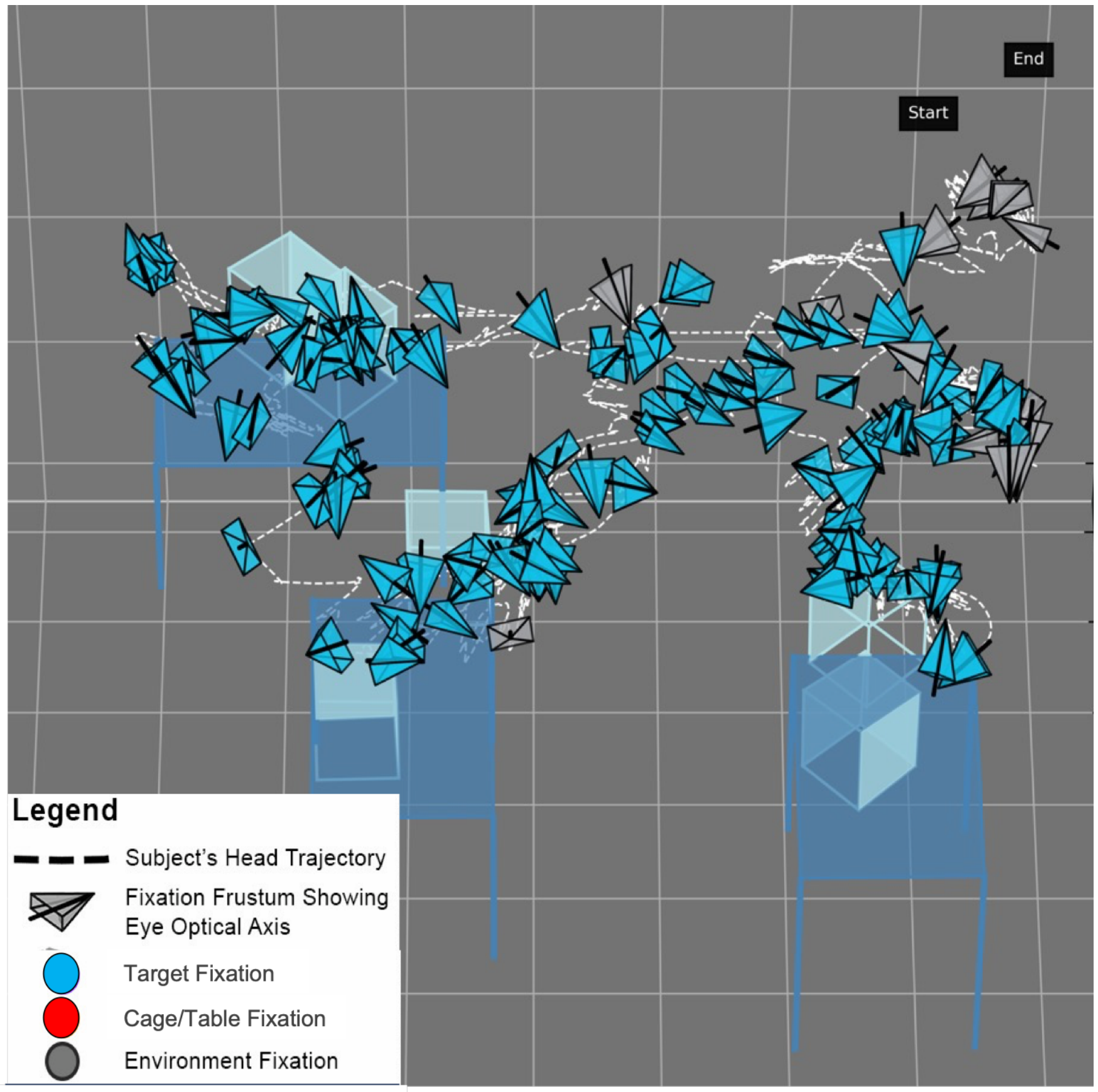

End
Start
Legend
Subject's Head Trajectory
Fixation Frustum Showing Eye Optical Axis
Target Fixation
Cage/Table Fixation
Environment Fixation

# Figure 1C

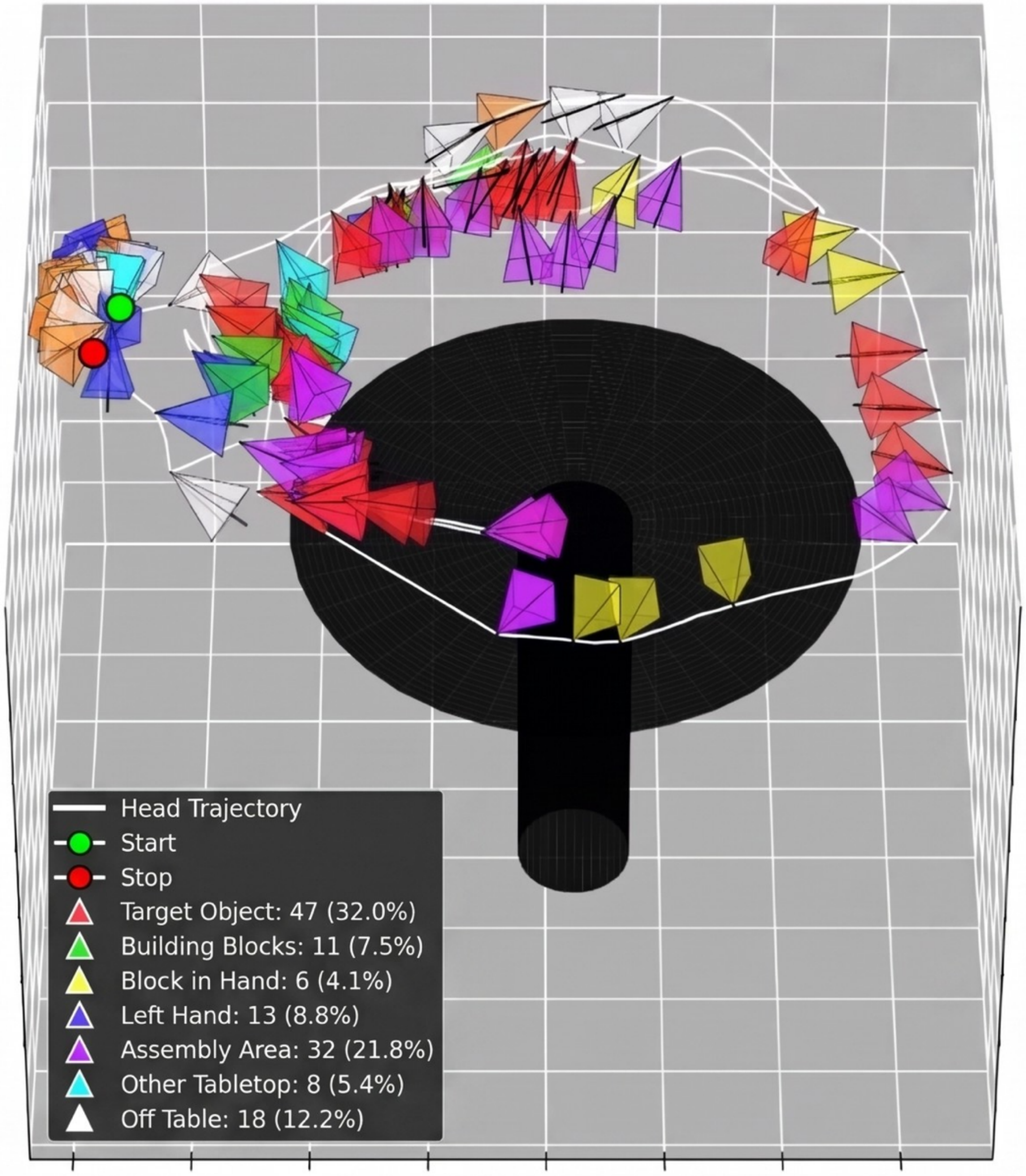

Head Trajectory
Start
Stop
Target Object: 47 (32.0%)
Building Blocks: 11 (7.5%)
Block in Hand: 6 (4.1%)
Left Hand: 13 (8.8%)
Assembly Area: 32 (21.8%)
Other Tabletop: 8 (5.4%)
Off Table: 18 (12.2%)

# Behavior GLB-1

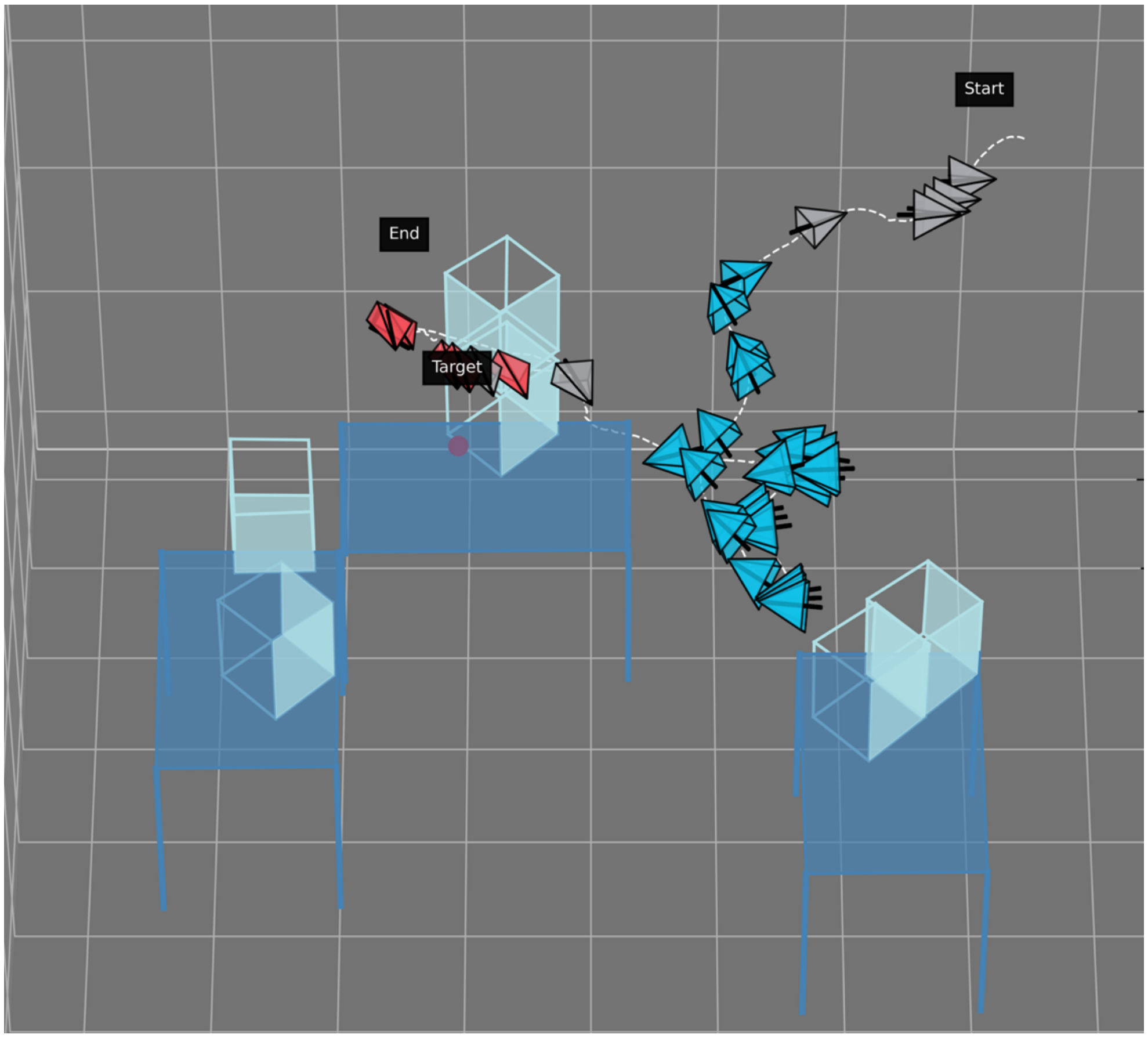

# Behavior GLB-2

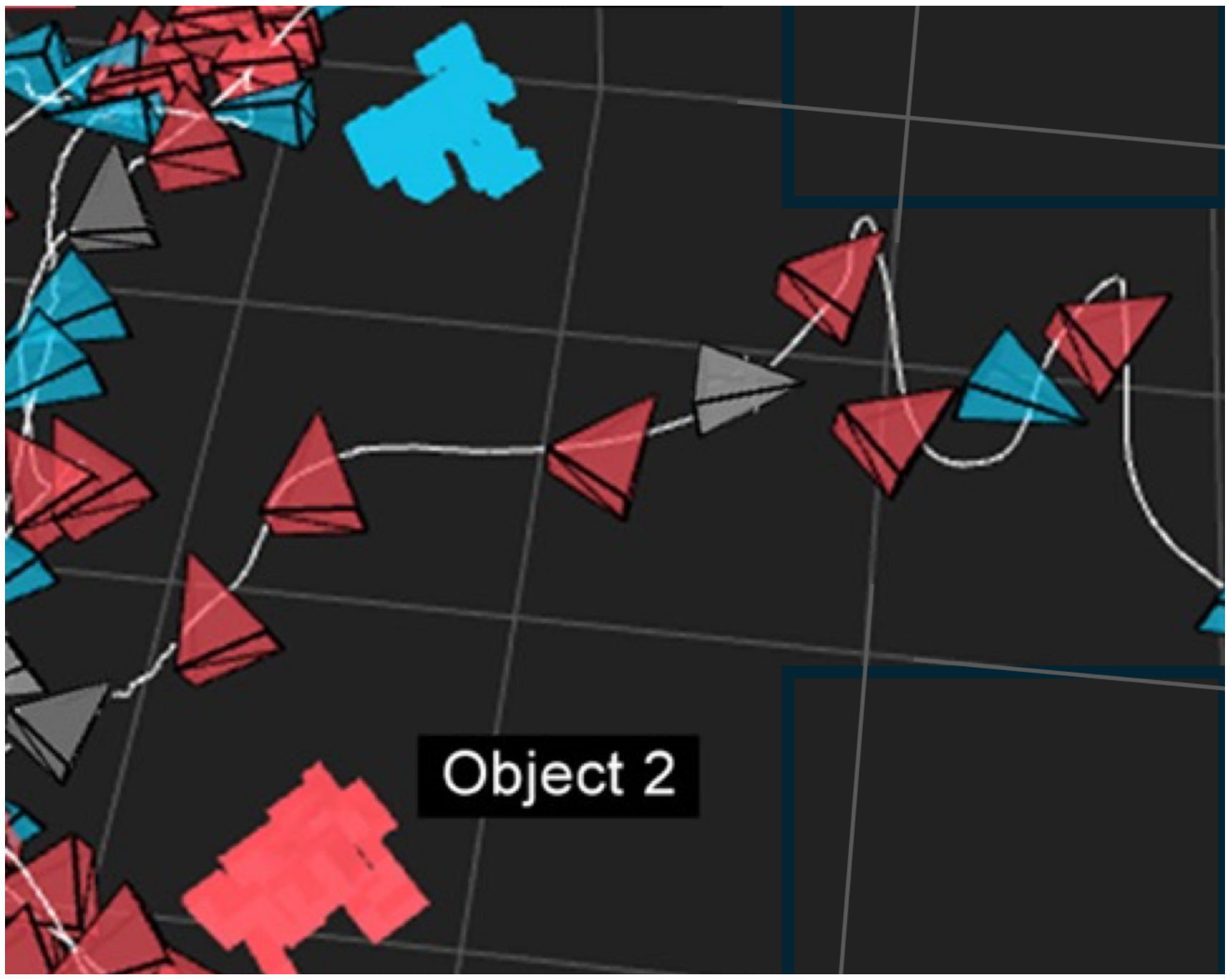

# Behavior GLB-3

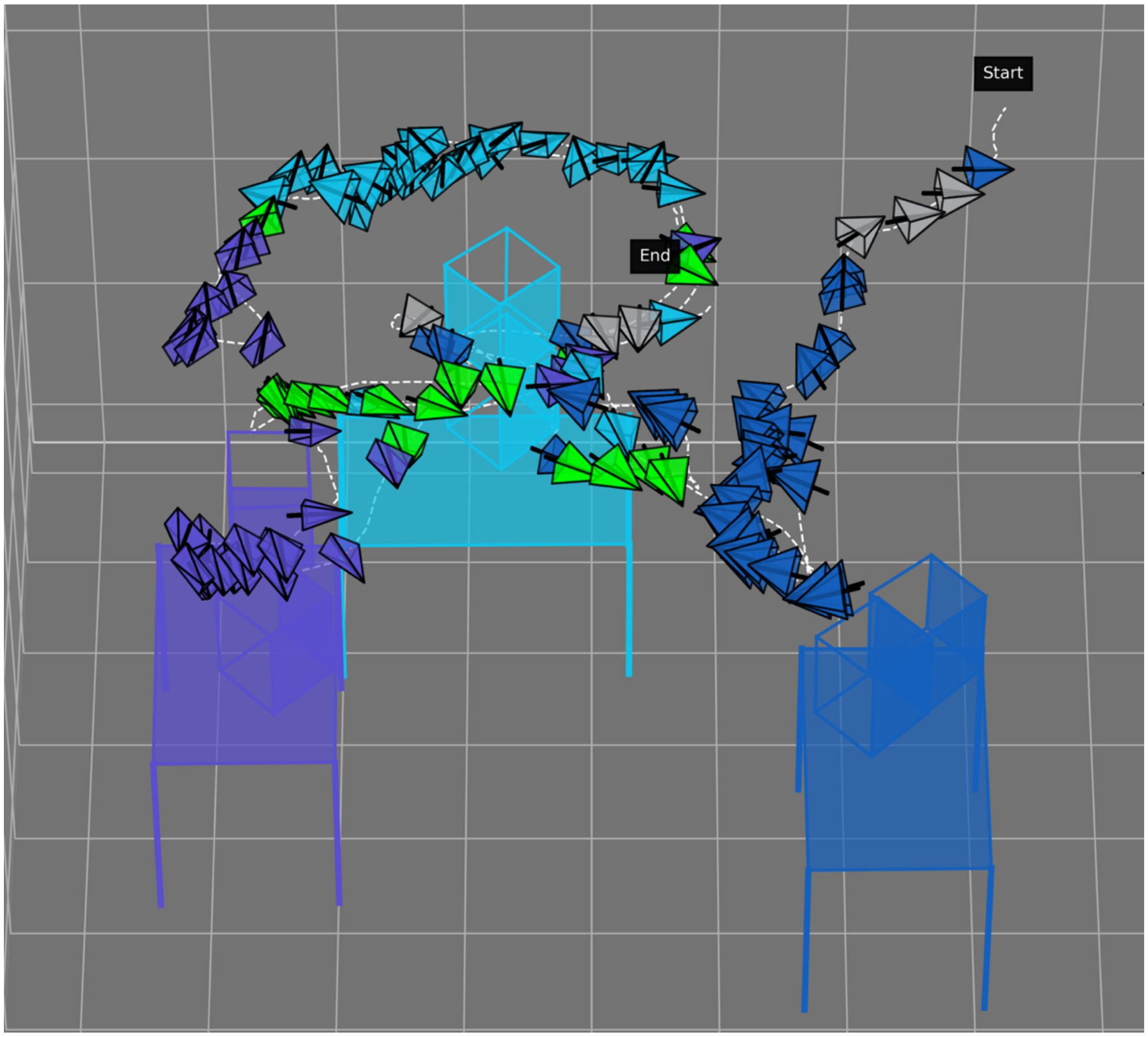

# Behavior GLB-4

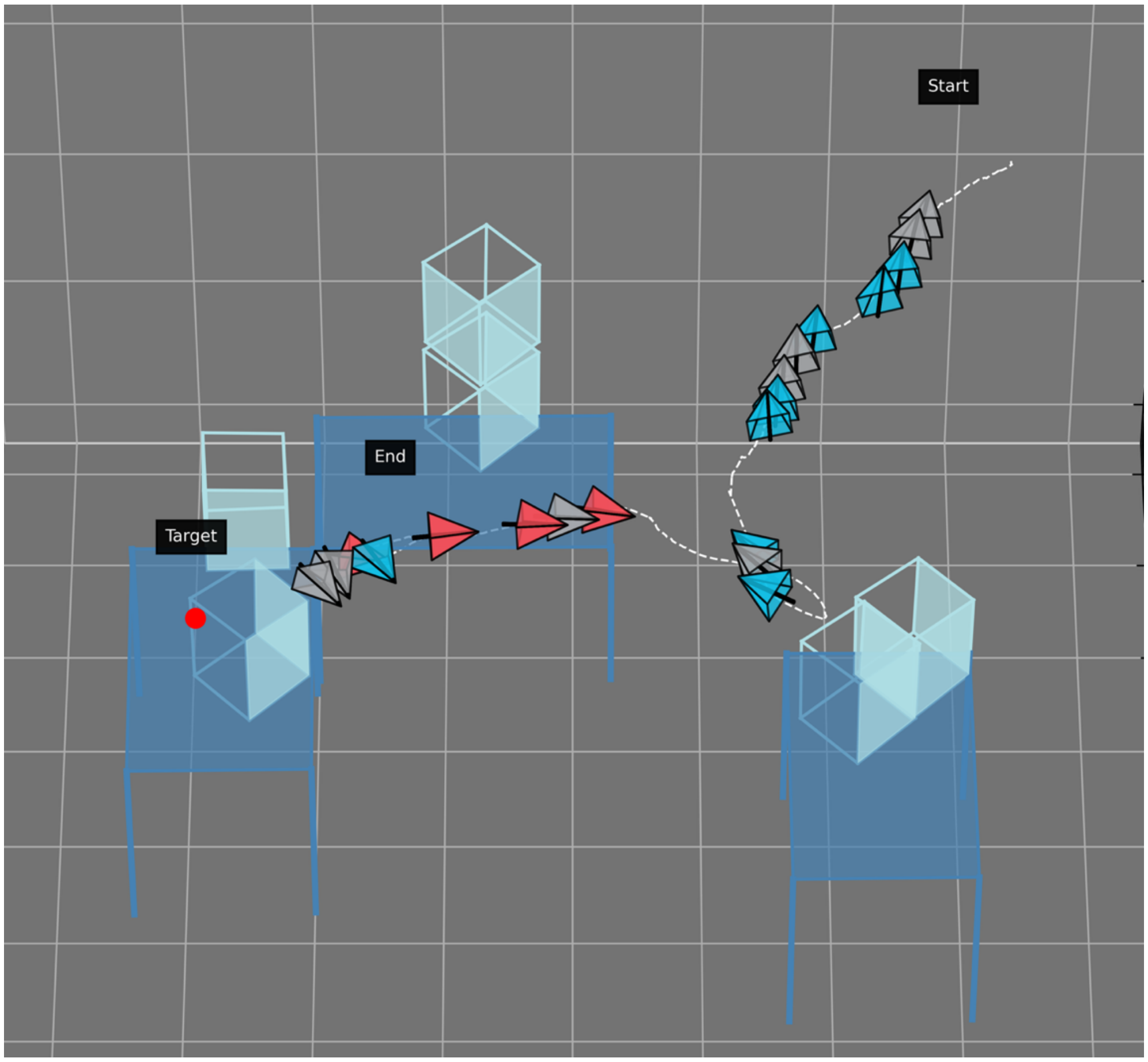

# Behavior GLB-5

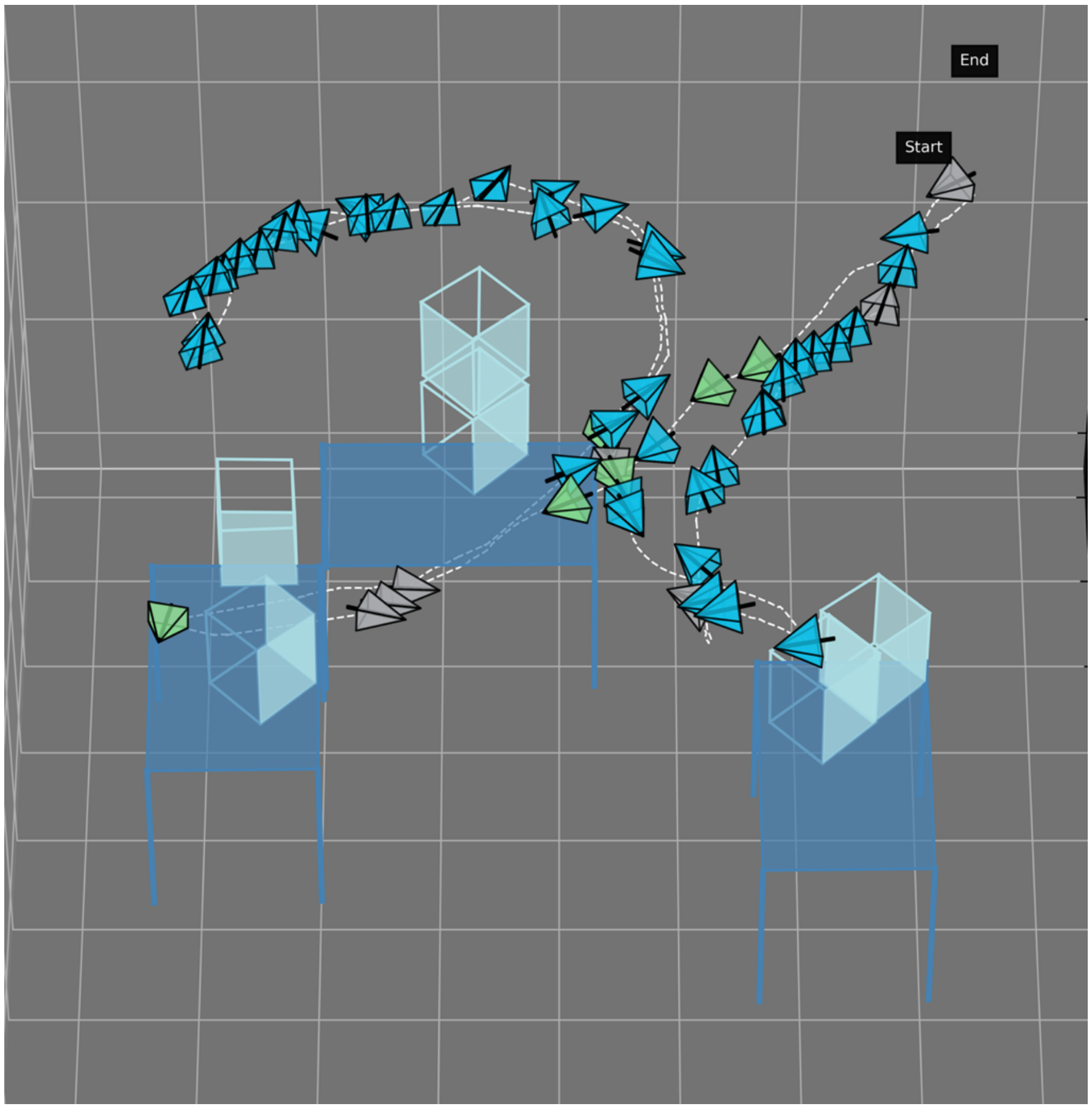

# Behavior GAB-3

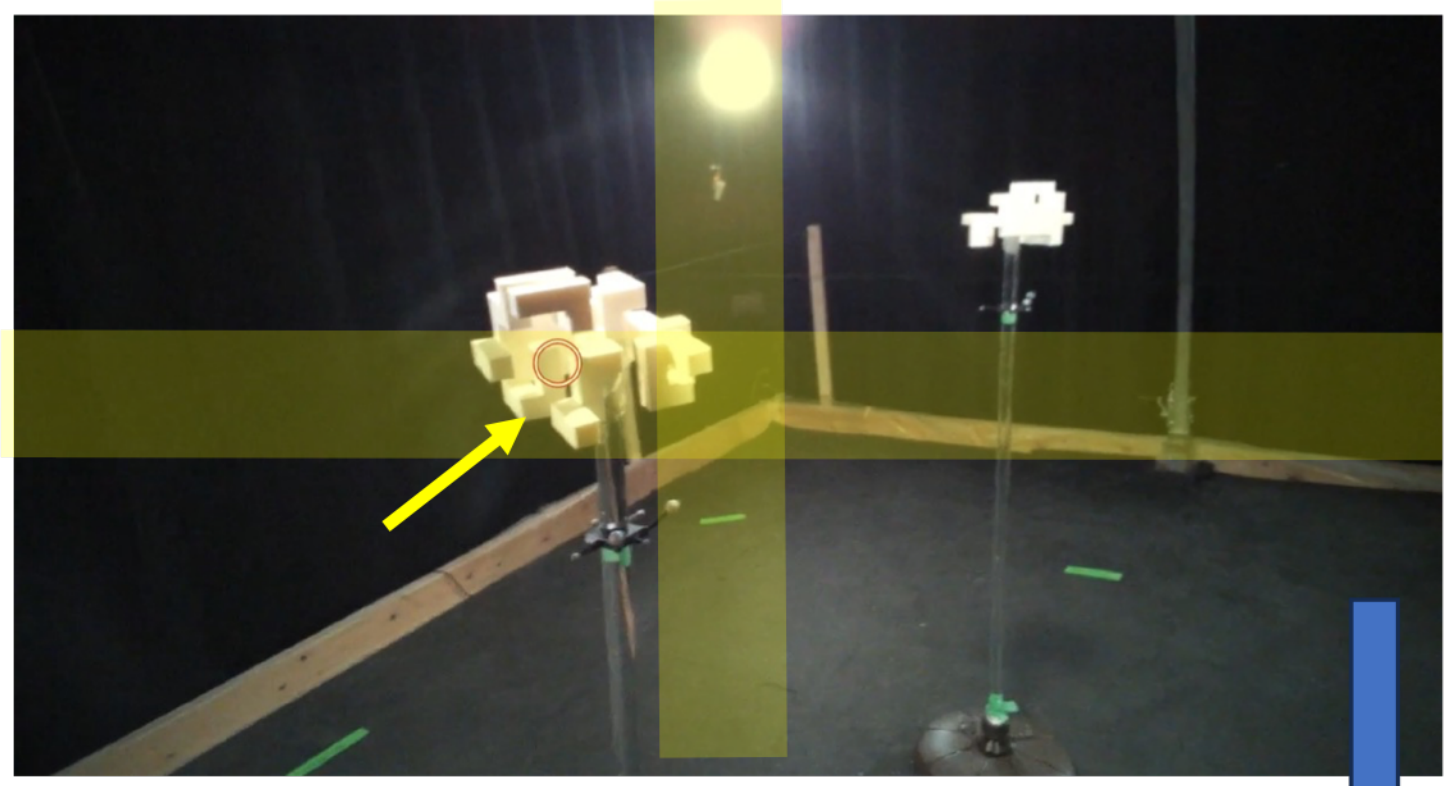

Fixation 13. On Horopter.

X: ~0cm
Y: ~0cm
Z: ~0cm
Roll: ~0°
Pitch: ~0°
Yaw: ~0°

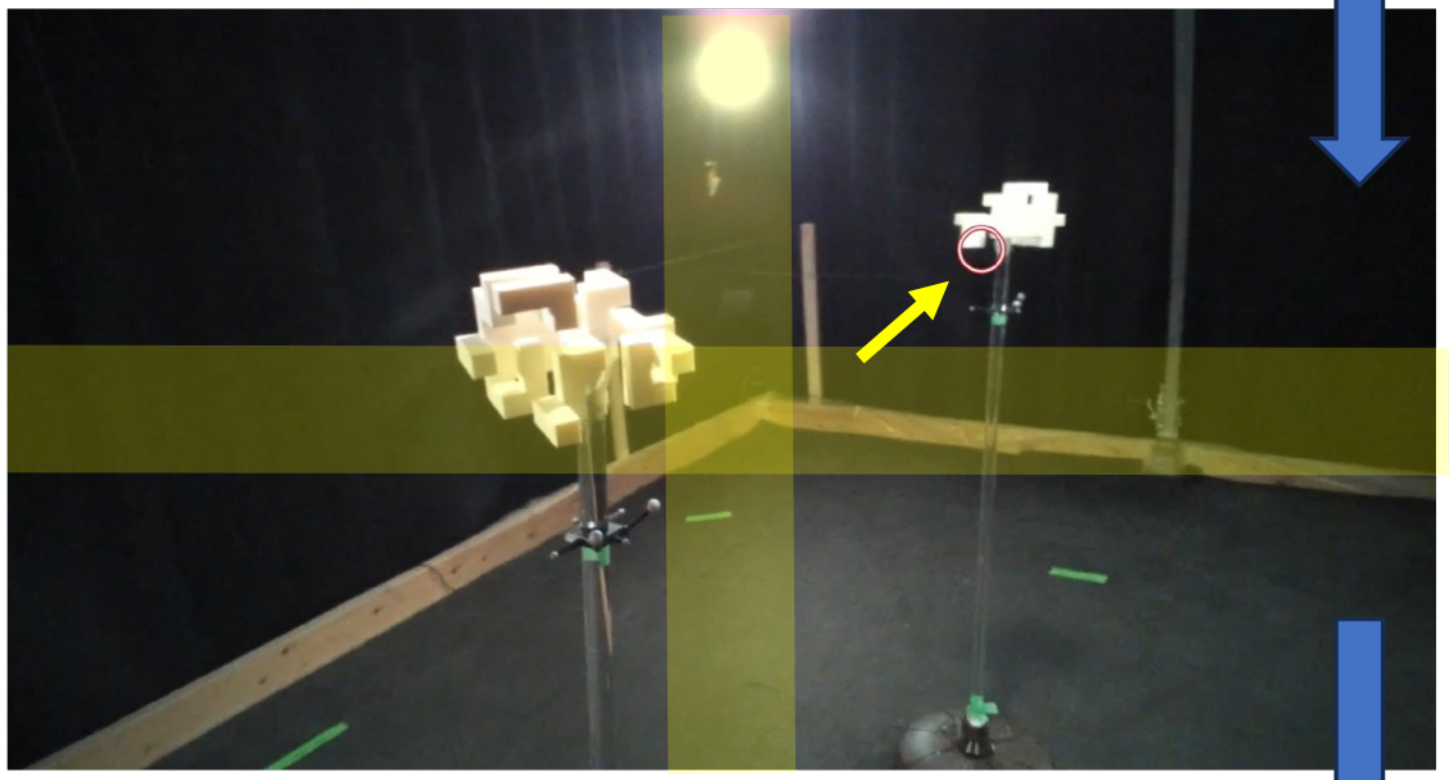

Fixation 14. Off Horopter.

X: 47.5cm
Y: 5.2cm
Z: 3.6cm
Roll: 6°
Pitch: 11°
Yaw: 8°

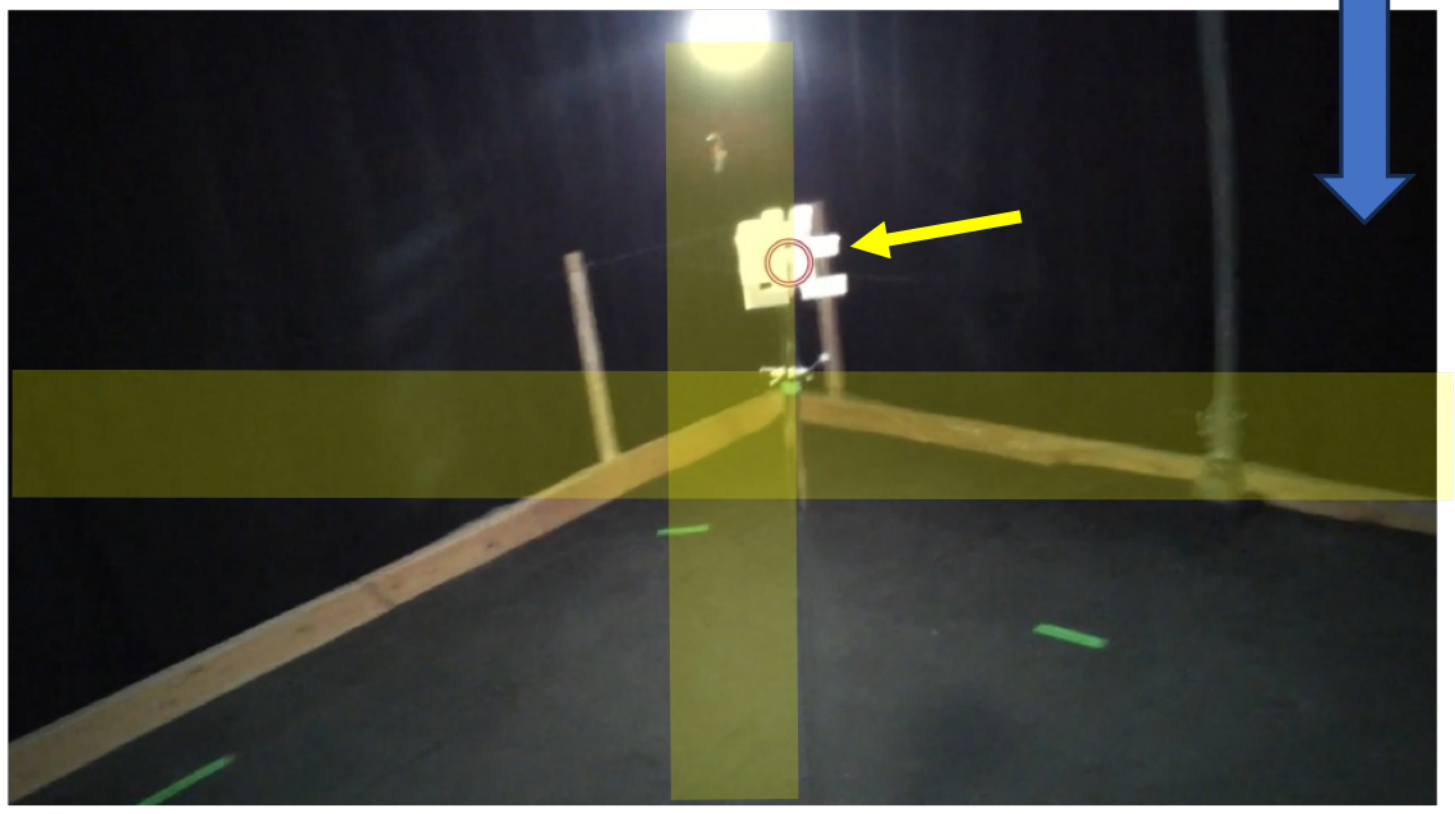

Fixation 15. On Horopter.

# Behavior GGB-3

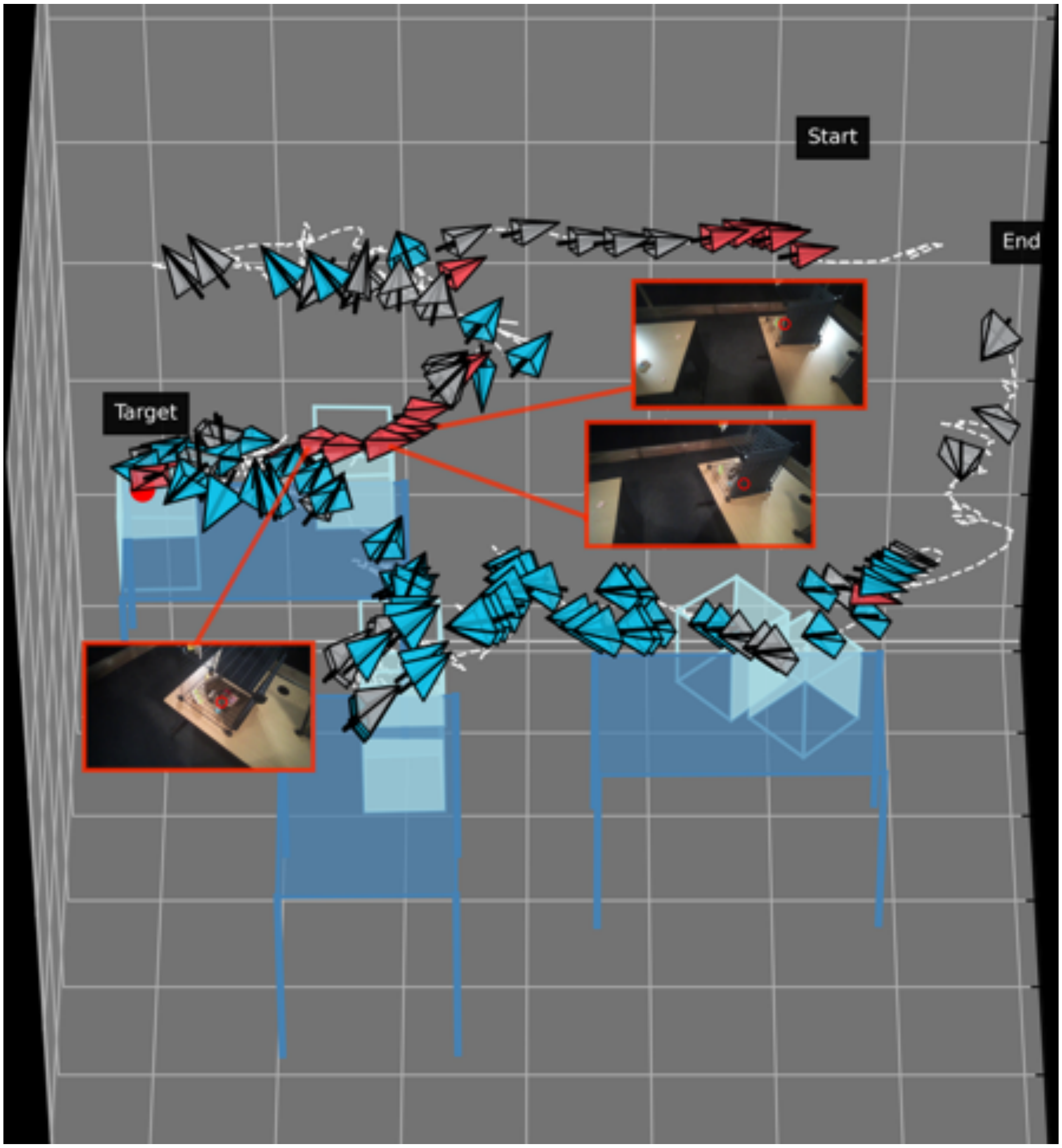

# Behavior GGB-4

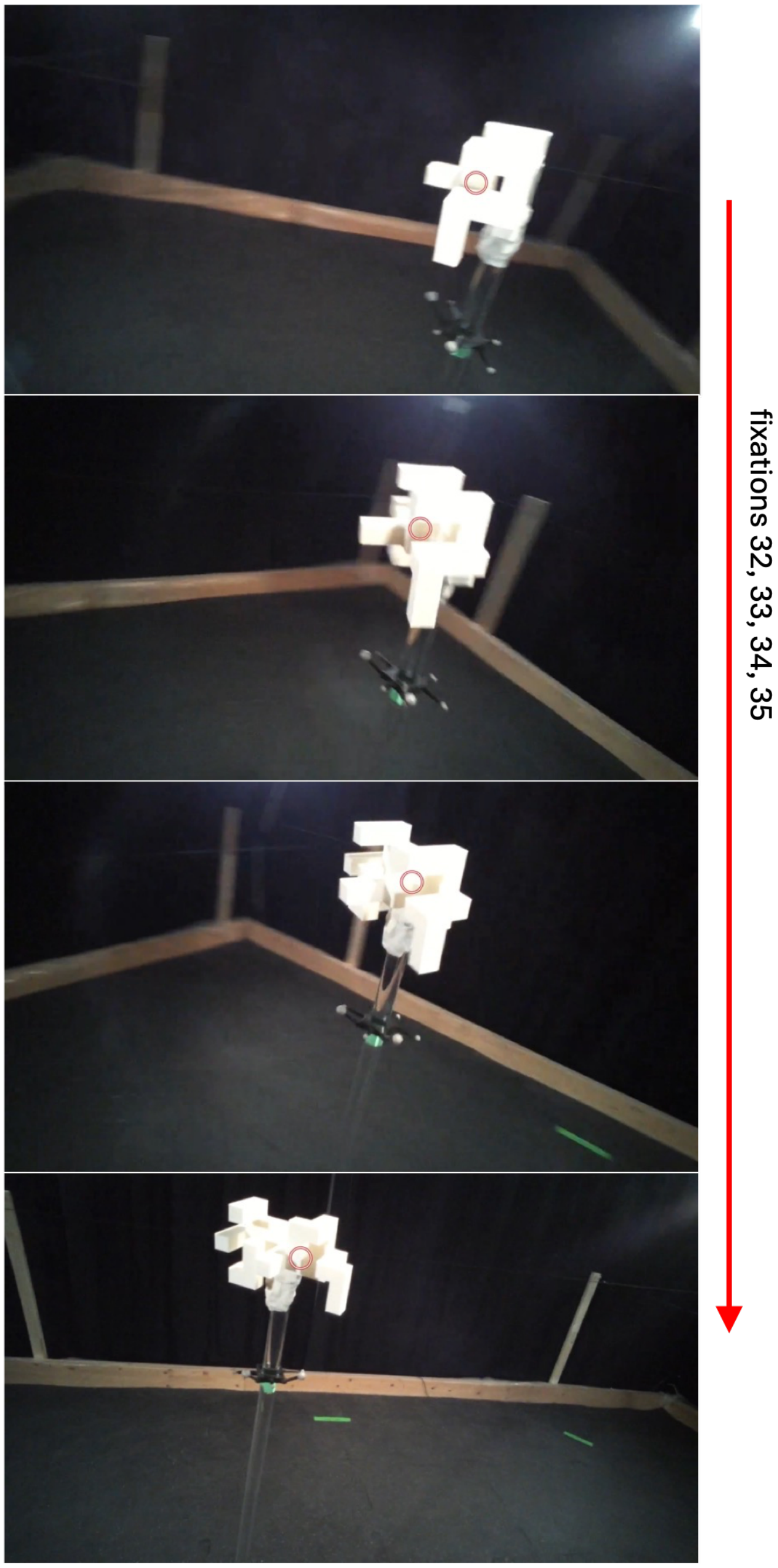

# Behavior GGB-5

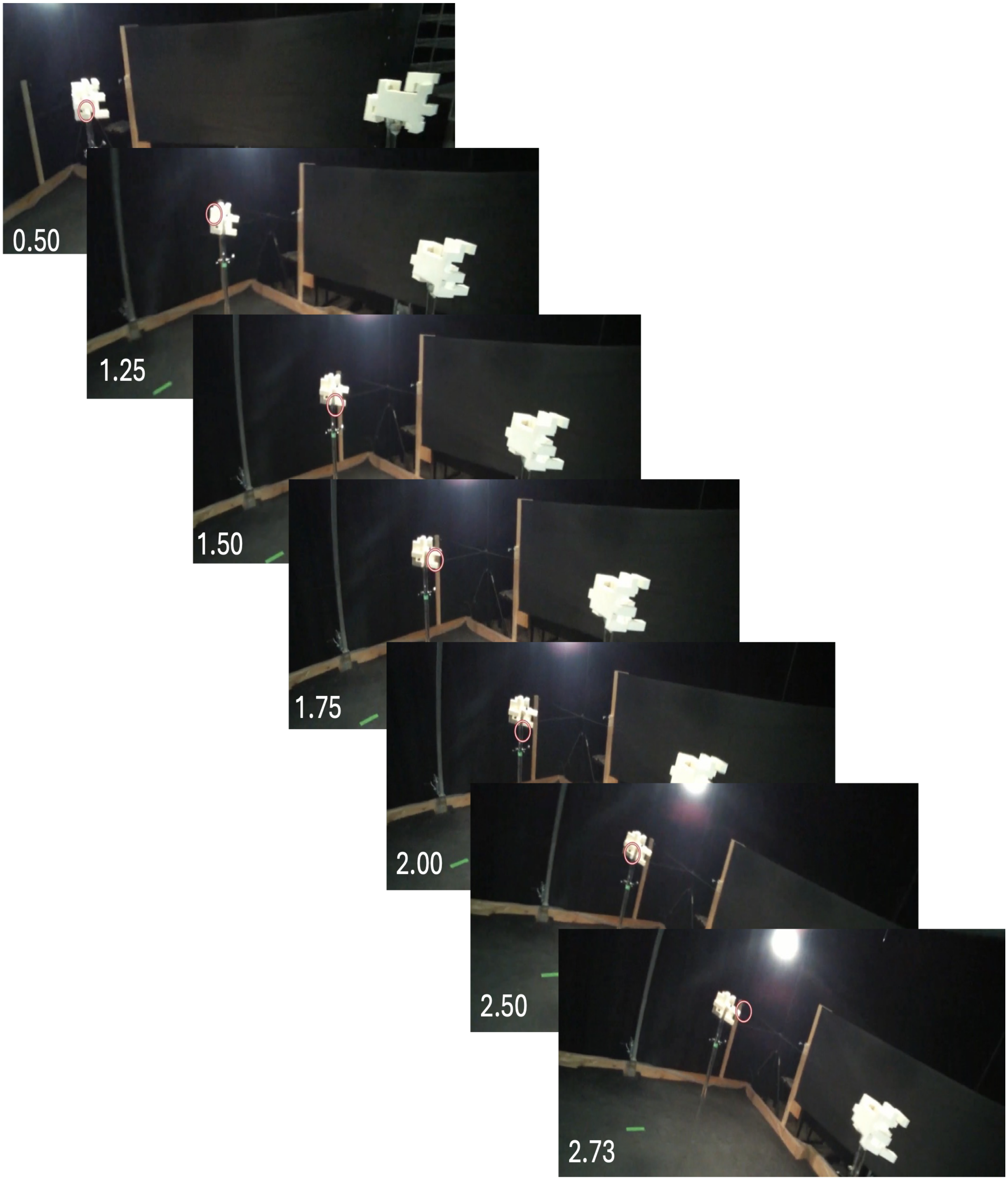

# Behavior GGB-6

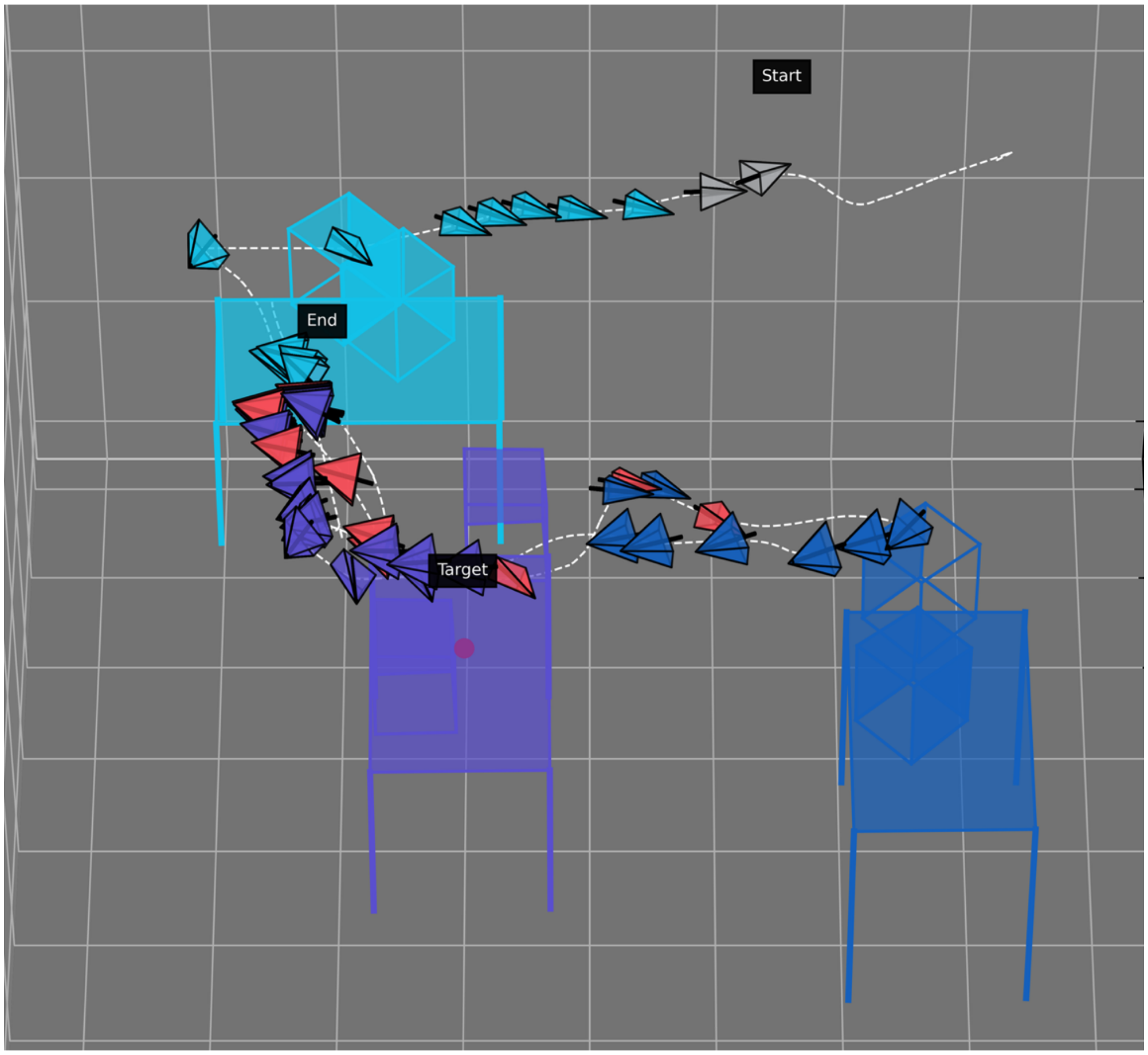

# Behavior GGB-5

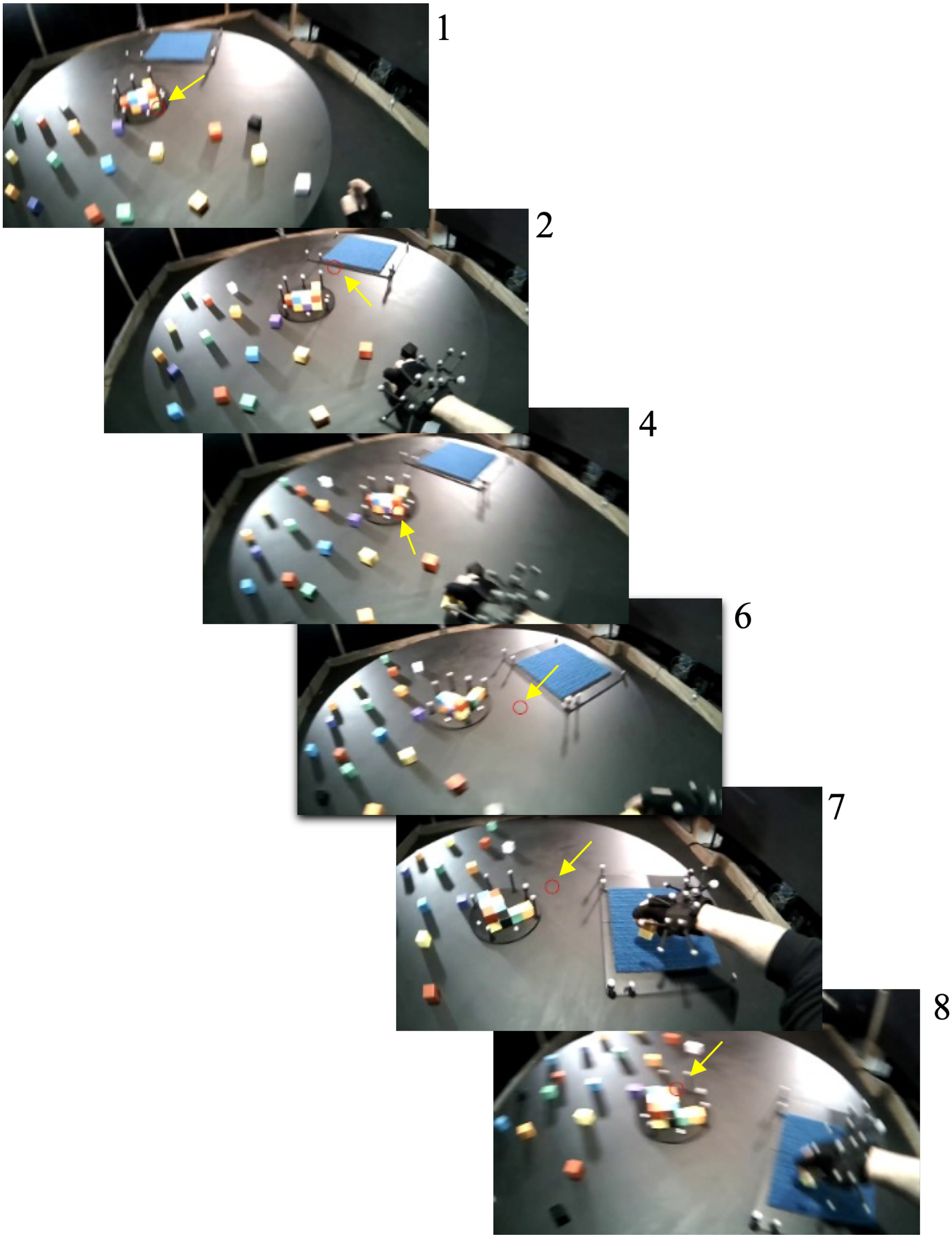

# Behavior GGB-5

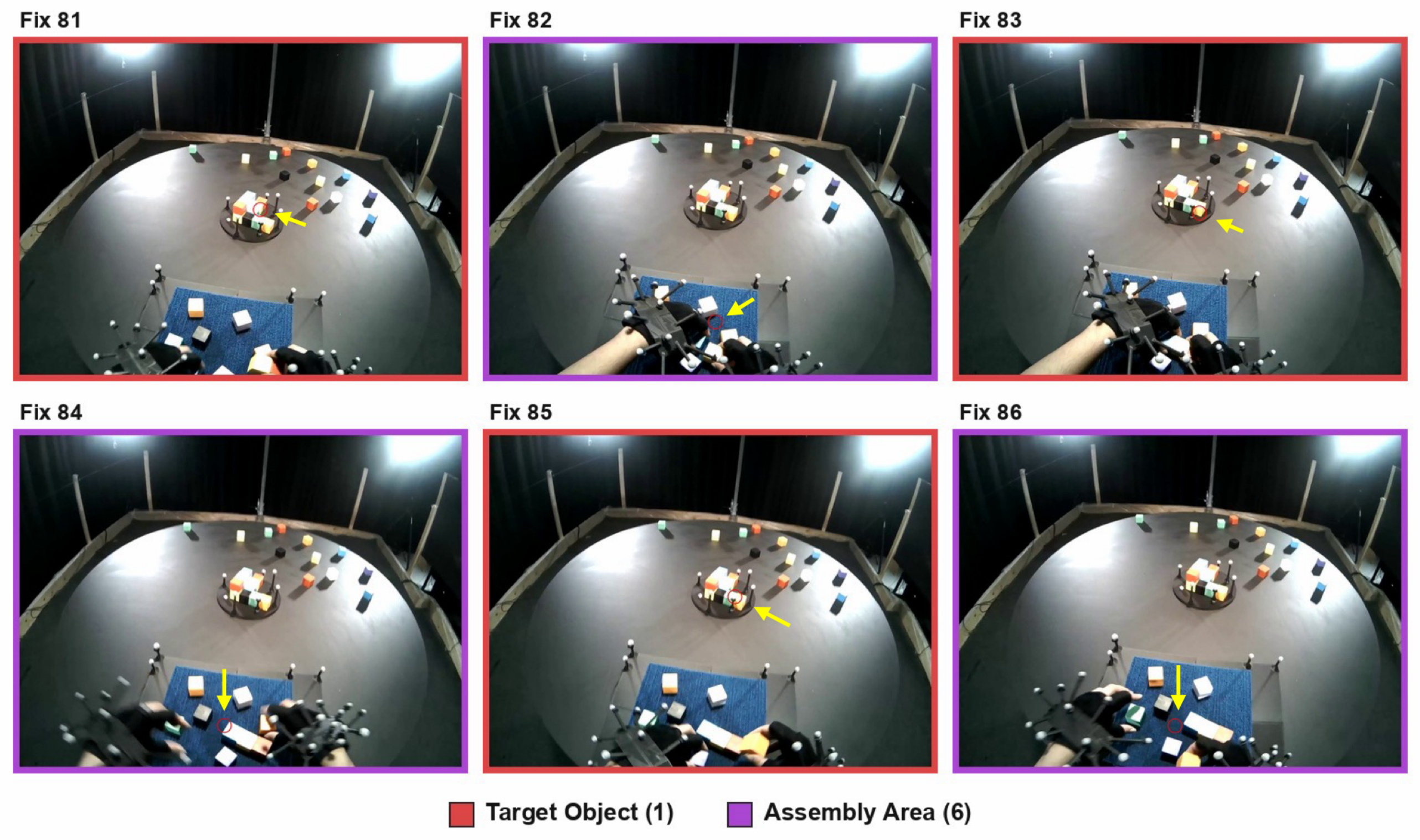